\ifdefined\pdfminorversion\pdfminorversion=7\relax\fi
\PassOptionsToPackage{table,dvipsnames}{xcolor}
\documentclass{cyclemlr}

\usepackage{amsmath,amssymb,bm,mathtools}
\usepackage{enumitem,float,wrapfig,adjustbox,tabularx}
\numberwithin{equation}{section}
\definecolor{trajrow}{RGB}{235,247,238}
\definecolor{dmrow}{RGB}{236,244,252}
\definecolor{hybridrow}{RGB}{244,238,250}

\usepackage{catchfile}

\hypersetup{
  pdftitle={Analyzing and Stabilizing Classifier Score Distillation for Text-to-Image Synthesis
},
  pdfauthor={Liangyu Yuan, Dongyang Liu, Zheng Xiong}
}
\title{}

\author[1,\protect\hyperlink{internship}{*}]{Liangyu Yuan}
\author[2]{Dongyang Liu}
\author[3]{Zheng Xiong}
\affiliation[1]{Shanghai Jiao Tong University}
\affiliation[2]{The Chinese University of Hong Kong}
\affiliation[3]{Shanghai Innovation Institute}

\abstract{Distribution Matching Distillation (DMD) accelerates diffusion and flow-matching models by compressing their iterative sampling process into a few steps.
Recent work shows that its gradient can be decomposed into a DM term and a CFG-augmentation (CA) term, with CA providing a particularly strong distillation signal in text-to-image generation.
Yet why CA is effective, and what constraints are needed to stabilize it, remain underexplored.
To analyze its effectiveness, we first conduct synthetic experiments illustrating that finer condition groupings yield more discriminative classifier-score directions.
We then probe the corresponding score-space mechanism in text-to-image models through interpolation, where retaining more fine-condition score information prolongs the effective distillation phase.
These findings further support repositioning classifier score as the central distillation signal,
motivating a reconsideration of stabilization within the classifier score distillation (CSD) framework.
Within this framing, we ask whether sustaining CA necessarily requires online estimation of the evolving student distribution.
We compare distribution matching, including fake and student side tracking strategies,
with transition anchoring, which instead constrains student transitions using frozen teacher dynamics without maintaining an online fake-score model.
We further equip transition-anchoring variants with a final-step perceptual loss to alleviate CA-induced oversaturation and local-detail degradation.
Empirical analysis across SD3.5-M/L and FLUX.2-Klein-4B/9B demonstrates that both families improve training stability, while revealing trade-offs among preference-oriented quality, teacher agreement, and computational cost.

}
\metadata[Code]{\protect\url{https://github.com/851695e35/ASCSD}}

\begin{document}

\begingroup
  \colorlet{bgcolor}{bgcolor!25!white}
  \maketitle
\endgroup
\begingroup
  \renewcommand{\thefootnote}{*}
  \footnotetext[1]{\hypertarget{internship}{Work done during Liangyu Yuan's internship at Shanghai Innovation Institute.}}
\endgroup

\section{Introduction}

Diffusion~\citep{ho2020denoising,songscore} and flow-matching models~\citep{lipmanflow,liuflow,albergo2023stochastic} achieve strong image-generation performance,
but their iterative sampling requires repeated network evaluations and incurs substantial inference cost.
Few-step distillation~\citep{yinimproved,yin2024one,song2023consistency,sauer2024adversarial} seeks to compress this process into a few sampling steps.
Among existing approaches, Distribution Matching Distillation (DMD)~\citep{luo2023diff,yinimproved,yin2024one} has become a widely used framework and has been scaled to modern text-conditioned generative models.
Its practical training, however,
remains sensitive to hyperparameter choices due to the coupling of student-fake optimization~\citep{wu2026sgmd}.

Recently, Decoupled DMD~\citep{liu2025decoupled} shows that the DMD gradient can be decomposed into a distribution-matching (DM) term and a CFG augmentation (CA) term.
In text-to-image generation, CA alone provides a strong distillation signal,
yet eventually collapses without additional regularization.
These observations raise two natural questions: why is classifier-score distillation particularly effective in text-to-image generation,
and can it be stabilized using lightweight regularization without maintaining or frequently updating an online fake-score model?

\begin{figure*}[t]
    \centering
    \includegraphics[width=\textwidth]{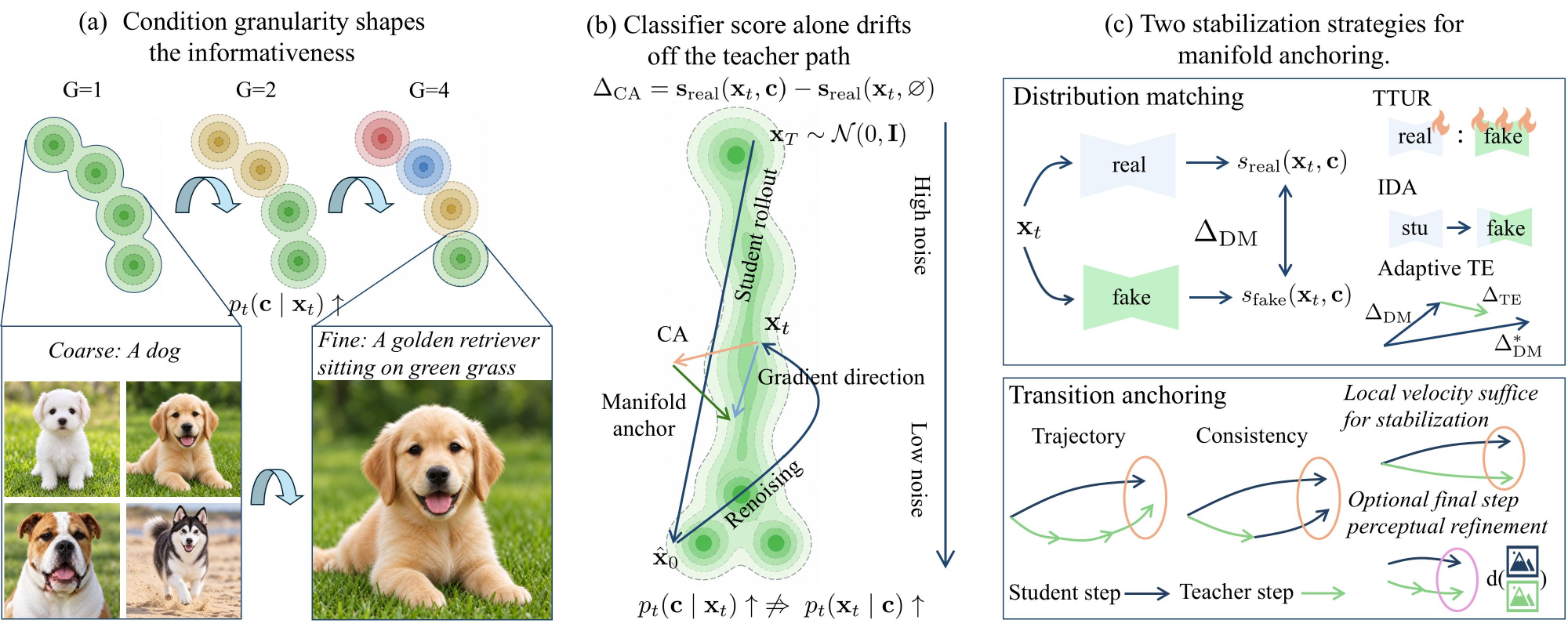}
    \caption{For analysis, we study how condition granularity affects the informativeness of classifier-score directions and probe the mechanism in text-to-image settings through score-space interpolation. For stabilization, we compare distribution matching with transition anchoring.}
    \label{fig:main_diagram}
\end{figure*}

In this work, we investigate these questions from mechanistic and optimization perspectives.
For the former, we study how condition granularity~\citep{yuan2026improving} affects the informativeness of classifier-score directions (\Cref{fig:main_diagram} (a)).
Intuitively, finer conditions narrow the set of compatible samples, making the classifier-score signal more discriminative among individual modes.
We first test this hypothesis in a controlled Gaussian-mixture setting that isolates condition granularity while keeping the underlying data distribution fixed.
We find that finer condition groupings produce more mode-discriminative classifier-score directions and improve the effectiveness of CA.
We then probe the corresponding score-space effect in practical text-to-image models by interpolating the fine-condition component of the classifier score.
Despite ultimate collapse, retaining more fine-condition score information consistently prolongs the effective optimization phase.
Together, these findings further support the central role of classifier score as a distillation signal and motivate reconsidering how it should be stabilized within the classifier score distillation (CSD) framework.

Within this framing, we ask whether sustaining CA necessarily requires online estimation of the evolving student distribution (\Cref{fig:main_diagram} (c)).
We first revisit distribution matching and examine how to improve score tracking through updates to the fake-score model and regularization of the student.
Both strategies still require an online estimate of the evolving student score.
We therefore investigate transition anchoring (TA), which constrains student transitions using frozen teacher dynamics.
TA can stabilize CA on its own, avoiding the cost of training a separate fake-score model.
It can also complement DM by reducing the need for frequent fake-score updates.
We further equip TA variants with a final-step perceptual loss to alleviate CA-induced oversaturation and local-detail degradation.

We systematically evaluate these objectives across SD3.5-{M,L}~\citep{esser2024scaling} and FLUX.2-Klein-4B/9B \citep{flux-2-2025}.
Empirically, both stabilizer families improve training stability while exhibiting trade-offs between preference-oriented quality and alignment with the teacher distribution.

Our contributions are summarized as follows:

\begin{itemize}
    \item We analyze how condition granularity affects classifier score as a distillation signal using controlled Gaussian mixtures and score interpolation in text-to-image models, showing that fine-condition score information improves distillation but does not prevent collapse.

    \item Motivated by the central role of the classifier-score signal, we compare teacher-based transition anchoring with distribution matching variants for stabilizing CA, and study final-step perceptual supervision to reduce oversaturation and preserve local details.

    \item We validate the stabilization framework across four text-conditioned models, demonstrating the competitive stabilization of transition anchoring variants to traditional DM.
\end{itemize}

\section{Related work}
\label{sec:related work}

\noindent\textbf{Trajectory distillation}. Early trajectory distillation methods compress multi-step diffusion sampling~\citep{salimansprogressive,ren2024hyper,song2023consistency}. Progressive distillation~\citep{salimansprogressive} halves sampling steps by training a student to reproduce two teacher steps. Consistency distillation~\citep{song2023consistency} maps points along a probability-flow ODE trajectory to a common endpoint. CTM~\citep{kim2024consistency} extends this to transitions between arbitrary times along the trajectory. Among rectified-flow approaches, InstaFlow~\citep{liu2024instaflow} straightens trajectories through reflow before one-step text-to-image distillation. SlimFlow~\citep{zhu2024slimflow} combines annealing reflow and flow-guided distillation to reduce both sampling steps and model size. Other flow-based approaches model average velocities over time intervals~\citep{geng2026mean} or learn flow maps between time points~\citep{boffi2024flow}.

\noindent\textbf{Distribution alignment distillation}. Distribution alignment matches the student to a teacher or data distribution~\citep{huang2026reinforcing}.
DreamFusion introduced score distillation sampling for text-to-3D~\citep{poole2023dreamfusion}, followed by variational score distillation~\citep{wang2023prolificdreamer} and NFSD's frozen-teacher domain correction~\citep{katzir2024nfsd}.
Diff-Instruct~\citep{luo2023diff} applies distribution alignment to image generators, and DMD and DMD2~\citep{yin2024one,yinimproved} demonstrate its effectiveness at scale. Adversarial approaches such as ADD~\citep{sauer2024adversarial} and LADD~\citep{sauer2024fast} introduce an additional discriminator to better align the student with the reference distribution, defined by the teacher or the data. Other distribution-matching variants have also been proposed to improve training stability~\citep{huang2024flow,zhou2024score}, and overall performance~\citep{liu2025decoupled,wu2026diversity,ge2025senseflow,fan2025phased,li20261,luo2025learning,chadebec2025flash,liu2026highfidelitytwostepimagegeneration}. More recently, hybrid methods have started to combine trajectory-based and distribution-based distillation~\citep{zheng2025large}.

\noindent\textbf{Classifier-Free Guidance}.
Initial approaches to conditional diffusion generation employed an auxiliary classifier to an unconditional diffusion model~\citep{songscore}. By Bayes' rule, the conditional score can be decomposed as
$\nabla_{\mathbf{x}_t}\log p(\mathbf{x}_t\mid \mathbf{c})
=
\nabla_{\mathbf{x}_t}\log p(\mathbf{c}\mid\mathbf{x}_t)
+
\nabla_{\mathbf{x}_t}\log p(\mathbf{x}_t)$,
where $\nabla_{\mathbf{x}_t}\log p(\mathbf{c}\mid\mathbf{x}_t)$ serves as the classifier score.
With an optimal conditional score model and exact numerical integration, sampling recovers the target conditional distribution $p(\mathbf{x}_0\mid \mathbf{c})$ after the multi-step sampling process~\citep{gumemorization}. However, due to training errors~\citep{gumemorization} and the mismatch between the MSE objective and final image in the perceptual space~\citep{lin2026continuous,gladstone2026explorativemodelingunlockingpretraining},
unguided conditional generation can lead to perceptually unsatisfactory results. Introducing a scaling factor $w>1$ in front of the classifier score gradient improves sample quality~\citep{dhariwal2021diffusion},
$w\cdot\nabla_{\mathbf{x}_t}\log p(\mathbf{c}\mid\mathbf{x}_t)$,
which also gives room for the Bayes-rule decomposition behind Classifier-Free Guidance (CFG)~\citep{ho2021classifier}. Specifically, CFG replaces the explicit classifier score by the difference between conditional and unconditional diffusion scores:
$\nabla_{\mathbf{x}_t}\log p_w(\mathbf{x}_t\mid\mathbf{c})
=
w\cdot
\left(
\nabla_{\mathbf{x}_t}\log p(\mathbf{x}_t\mid\mathbf{c})
-
\nabla_{\mathbf{x}_t}\log p(\mathbf{x}_t)
\right)
+
\nabla_{\mathbf{x}_t}\log p(\mathbf{x}_t)$.
Analyses in simple settings characterize the effects of CFG on sampling~\citep{wu2024theoretical,chidambaram2024guidance}.
The role of guidance becomes particularly pronounced in large text-conditioned~\citep{esser2024scaling,flux-2-2025} models, where unguided conditional sampling often underperforms unless additional post-training~\citep{zheng2025diffusionnft} is applied.

\section{Preliminaries}
\label{sec:Preliminaries}

For diffusion models~\citep{songscore,ho2020denoising,sohl2015deep}, given a clean sample $\mathbf{x}_0$ and condition $\mathbf{c}$, the forward perturbation process defines a Gaussian probability path
\begin{equation}
    p_t(\mathbf{x}_t \mid \mathbf{x}_0)
    =
    \mathcal{N}\!\left(
        \mathbf{x}_t;
        \alpha_t \mathbf{x}_0,\,
        \sigma_t^2 \mathbf{I}
    \right),
    \qquad
    \mathbf{x}_t = \alpha_t \mathbf{x}_0 + \sigma_t \boldsymbol{\epsilon},
    \quad
    \boldsymbol{\epsilon} \sim \mathcal{N}(\mathbf{0}, \mathbf{I}),
\end{equation}
and the model learns a function $\mathbf{s}(\mathbf{x}_t,t,\mathbf{c})$ that approximates the conditional score $\nabla_{\mathbf{x}_t} \log p_t(\mathbf{x}_t \mid \mathbf{c})$. In practice, it is trained with a denoising score matching objective $\mathbb{E}_{t,\mathbf{x}_0,\mathbf{c},\boldsymbol{\epsilon}}\!\left[w(t)\left\|\mathbf{s}(\mathbf{x}_t,t,\mathbf{c})+\boldsymbol{\epsilon}/\sigma_t\right\|_2^2\right]$.
Alternative parameterizations, such as data or velocity prediction, can be converted to the corresponding score representation.~\citep{gao2025diffusionmeetsflow,kingma2023understanding}. For example, given the flow matching OT~\citep{liuflow} transport path \(\alpha_t=1-t, \sigma_t = t\), the equivalence between the score prediction and the velocity prediction is
\begin{equation}
    \mathbf{v}(\mathbf{x}_t,t,\mathbf{c})
    =
    -\frac{\mathbf{x}_t+t\cdot\mathbf{s}(\mathbf{x}_t,t,\mathbf{c})}{1-t}. \qquad t\in [0,1)
\end{equation}

In Distribution Matching Distillation (DMD)~\citep{yin2024one,yinimproved}, the generator $G_{\theta}$ is updated through the score discrepancy between the pretrained real score model and the auxiliary fake score model, derived from a reverse KL divergence objective along the probability path:
\begin{equation}
\begin{aligned}
\nabla_{\theta}\mathcal{L}_{\mathrm{DMD}}
=
\mathbb{E}\left[
-
\left(
\mathbf{s}_{\mathrm{real}}(\mathbf{x}_t,\varnothing)
+
\alpha
\big(
\mathbf{s}_{\mathrm{real}}(\mathbf{x}_t,\mathbf{c})
-
\mathbf{s}_{\mathrm{real}}(\mathbf{x}_t,\varnothing)
\big)
-
\mathbf{s}_{\mathrm{fake}}(\mathbf{x}_t,\mathbf{c})
\right)
\frac{\partial G_{\theta}(\mathbf{z})}{\partial \theta}
\right].
\end{aligned}
\end{equation}

With the rearrangement in decoupled-DMD~\citep{liu2025decoupled}, the objective can be decomposed into a distribution-matching term and a CFG augmentation term:

\begin{equation}
\mathbb{E}\left[
-
\left(
\underbrace{
\big(
\mathbf{s}_{\mathrm{real}}(\mathbf{x}_t,\mathbf{c})
-
\mathbf{s}_{\mathrm{fake}}(\mathbf{x}_t,\mathbf{c})
\big)
}_{\mathrm{DM}}
+
(\alpha-1)
\underbrace{
\big(
\mathbf{s}_{\mathrm{real}}(\mathbf{x}_t,\mathbf{c})
-
\mathbf{s}_{\mathrm{real}}(\mathbf{x}_t,\varnothing)
\big)
}_{\mathrm{CA}}
\right)
\frac{\partial G_{\theta}(\mathbf{z})}{\partial \theta}
\right].
\end{equation}

Here, \(\alpha\) denotes the original CFG~\citep{ho2021classifier} scale, which is usually set to \(8.0\) for SDXL~\citep{yinimproved,rombach2022high}, and \(4.0\) for SD3/3.5-medium~\citep{ge2025senseflow,esser2024scaling}.
Because the CA term enjoys the same classifier-score form as Classifier Score Distillation (CSD)~\citep{yutext},
here we use CSD as the naming for the general distillation framework built upon CA throughout the paper.

\section{Analyzing classifier score distillation}
\label{sec:Analyzing CSD}

\subsection{On the effectiveness of CA}

Recent work~\citep{liu2025decoupled} suggests that the classifier-score component (CA) of DMD plays an increasingly prominent role when scaling to text-conditioned generation.
In particular, the CA term introduces a condition-aligned driving force related to
$
-\nabla_{\mathbf{x}_t}\log p(\mathbf{c}\mid\mathbf{x}_t).
$
While \citet{liu2025decoupled} explains its effectiveness through an analogy to CFG from the perspective of large language models, we investigate a complementary factor: \emph{condition granularity}~\citep{yuan2026improving}.
We hypothesize that finer conditions induce more specific classifier-score directions, whose increased informativeness strengthens CA.

\begin{figure}[t]
    \centering
    \includegraphics[width=0.98\linewidth]{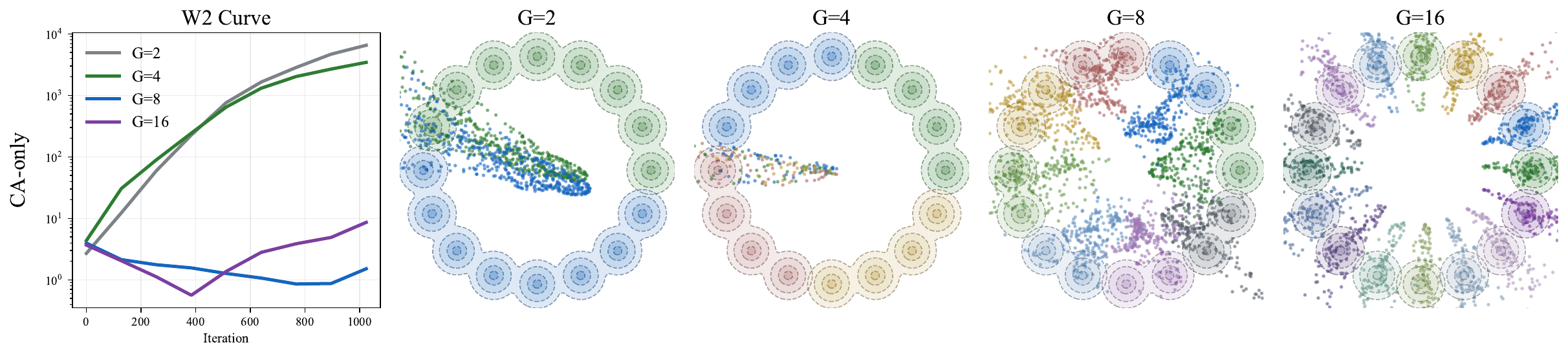}
    \caption{
    \textbf{Experiments on synthetic Gaussian mixtures}.
    CA-only distillation with varying condition grouping $G\in\{2,4,8,16\}$. Full teacher and CA+DM comparison is provided in \Cref{fig:toy_full}.
    }
    \label{fig:toy_main}
\end{figure}

\noindent\textbf{Toy example.}
We begin with a 16-mode ring Gaussian mixture to illustrate the proposed intuition.
We keep the marginal data distribution fixed while varying how the same modes are grouped into conditions, with $G\in\{2,4,8,16\}$.
For each $G$, we train a conditional diffusion teacher and use its conditional--unconditional score gap for CA-only distillation.
Owing to the simplicity of the task, the multi-step teachers reliably recover the target distribution across all condition groupings.
Full settings and additional comparisons are provided in \Cref{subsec:appendix_toy}.

As shown in \Cref{fig:toy_main}, CA-only distillation is highly sensitive to the condition grouping.
Under coarse conditions, the conditional--unconditional score gap provides broad group-level guidance and fails to preserve individual modes.
As $G$ increases, each condition identifies a narrower subset of outcomes, yielding more mode-specific CA directions and better recovery of the target structure.
Such result offers intuition for why CA may be particularly effective in text-to-image generation.
Class labels in datasets such as CIFAR-10~\citep{krizhevsky2009learning} and ImageNet-1K~\citep{russakovsky2015ImageNet} group many visually diverse samples under a shared condition, whereas text prompts can impose substantially finer semantic constraints and thereby narrow the set of compatible modes.

\begin{figure}
    \centering
    \includegraphics[width=0.98\linewidth]{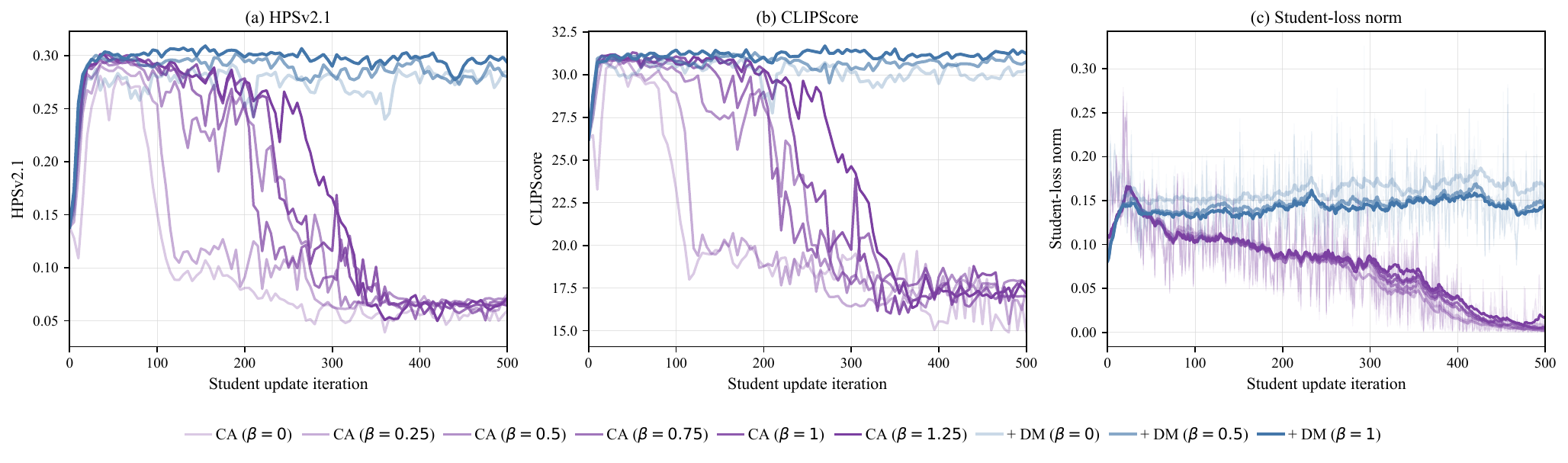}
    \caption{
    Score interpolation experiments on FLUX.2 Klein 4B for CA-only and CA+DM (TTUR=5). As $\beta$ increases,
    retaining more fine-grained score information prolongs the effective distillation phase,
    although CA-only training still collapses without stabilization.
    }
    \label{fig:t2i_prompt_granular}
\end{figure}

\noindent\textbf{Score interpolation in text-to-image setting.}
Directly isolating condition granularity is challenging in T2I, as the effective conditioning signal is entangled with prompt semantics, text-encoder behavior, and model-specific conditioning mechanisms~\citep{xiaofeng2025intricate,chen2026lens}.
Building on the toy observation that finer conditions induce more discriminative classifier-score directions,
we next directly probe this score-space mechanism in practical T2I models.
Specifically, for each prompt $P$ in a JourneyDB subset~\citep{sun2023journeydb}, we use Qwen3.8-27B~\citep{qwen38} to construct a coarsened version $P_c$ whose semantic information is contained within $P$, \emph{i.e.}, $I(P_c)\subseteq I(P)$.
We then interpolate between the coarse and fine conditioned teacher scores, and test extrapolation beyond the fine-conditioned score, while keeping the underlying student generation task fixed. Specifically,
\begin{equation}
\mathbf{g}_{\mathrm{CA}}^{(\beta)}
=
-\big(
\underbrace{\mathbf{s}_{\mathrm{real}}(\mathbf{x}_t,t,P_c)-\mathbf{s}_{\mathrm{real}}(\mathbf{x}_t,t,\varnothing)}_{\text{coarse-condition component}}
+
\beta
\underbrace{\left(\mathbf{s}_{\mathrm{real}}(\mathbf{x}_t,t,P)-\mathbf{s}_{\mathrm{real}}(\mathbf{x}_t,t,P_c)\right)}_{\text{fine-condition component}}
\big),
\end{equation}
We also match the magnitude of the interpolated $\mathbf{g}_{\mathrm{CA}}^{(\beta)}$ to the original signal $\mathbf{g}_{\mathrm{CA}}^{(1)}$ to exclude the effect of signal strength.
Thus, increasing $\beta$ increases the contribution of the fine-condition score component.
As shown in \Cref{fig:t2i_prompt_granular}, CA-only training is sensitive to this score-space intervention: increasing $\beta$ generally prolongs the effective optimization phase, while all CA-only variants eventually deteriorate.
When combined with DM, the distillation process is stabilized, and the influence of score interpolation persists.

\noindent\textbf{Does the benefit persist with increasing prompt specificity?}
The score-space intervention above shows that retaining additional fine-condition score information benefits CA.
A natural follow-up question is whether this benefit can be realized simply by increasing prompt specificity in natural language.
Through empirical investigation, we find the answer to be negative. The benefit eventually saturates or reverses.
Moreover, textual specificity alone does not provide a direct measure of condition granularity,
as additional content may be redundant, stylistic, or insufficiently represented by the teacher~\citep{chen2026scaling}.
We discuss both aspects in~\Cref{app:t2i_condition_granularity}.

\subsection{On the limitations of CA}
\label{subsec:failure_ca}

Without proper stabilization, all CA-only runs eventually collapse (\Cref{fig:toy_main,fig:t2i_prompt_granular}).
Such instability is rooted in the CA objective itself, which promotes states that are increasingly discriminative of the condition.
A high conditional posterior, however, does not necessarily imply high likelihood under the teacher distribution (\Cref{fig:main_diagram} (b)).
Such mismatch can manifest as over-guidance artifacts in high-dimensional image spaces, including oversaturation and simplified local structure~\citep{sadat2024eliminating}.
Consequently, optimizing CA alone can increase the discriminability $p(\mathbf{c}\mid\mathbf{x}_t)$ without necessarily preserving alignment with the teacher conditional probability path $p_t(\mathbf{x}_t\mid\mathbf{c})$.

\section{Stabilizing classifier score distillation}

Despite being unstable,
the prominent role of CA term~\citep{liu2025decoupled} in text to image setting motivates reconsidering how the stabilization burden is allocated within the distillation system.
We keep the CA objective, and investigate two families of stabilizing constraints.
We first re-examine existing fake-side tracking strategies alongside a student-side regularizer,
which we find to improve efficiency with sample-level adaptation under the reverse-KL formulation.
As a step further beyond the DMD framework, we investigate frozen teacher dynamics as a lightweight stabilizing anchor,
by studying a suite of transition-anchoring objectives based on trajectory, velocity, and consistency matching,
and a perceptual supervision strategy in the final step.

\subsection{Distribution matching}

A central challenge in DM is keeping the online fake-score model aligned with the evolving student distribution.
Let $\mathbf{s}_p$ denote the teacher score and $\mathbf{s}_q$ the exact score of the noisy student distribution.
Because $\mathbf{s}_q$ is generally intractable, DM approximates it with an online fake-score model $\mathbf{s}_\psi$.
Up to a time-dependent factor, the DM gradient decomposes as
\begin{equation}
\nabla_\theta\mathcal{L}_{\mathrm{DM}}
=
-\mathbb{E}\!\left[
(\mathbf{s}_p-\mathbf{s}_\psi)\frac{\partial G_\theta(\mathbf{z})}{\partial\theta}
\right]
=
\underbrace{
-\mathbb{E}\!\left[
(\mathbf{s}_p-\mathbf{s}_q)\frac{\partial G_\theta(\mathbf{z})}{\partial\theta}
\right]
}_{\text{ideal reverse-KL gradient}}
+
\underbrace{
\mathbb{E}\!\left[
(\mathbf{s}_\psi-\mathbf{s}_q)\frac{\partial G_\theta(\mathbf{z})}{\partial\theta}
\right]
}_{\text{fake-score tracking discrepancy}}.
\label{eq:dm_tracking_error}
\end{equation}

This decomposition reveals two complementary interventions: improving fake-score estimation or seeking to compensate for its error in the student update.
On the fake-model side, prevalent TTUR~\citep{yinimproved} performs multiple fake-model updates per student update, allocating additional computation to tracking the evolving student distribution.
IDA~\citep{ge2025senseflow} couples the fake-model parameters to the student through an EMA update,
$\psi \leftarrow (1-\mu)\psi+\mu\theta$.

On the student side, drawing on score identities~\citep{zhou2024score},
we incorporate the negative-residual in SGMD's Fisher-divergence formulation~\citep{wu2026sgmd} as a regularizer.
In an initial fixed-weight ablation, direct incorporation fails to stabilize at $\mathrm{TTUR}=1$.
We then analyze the NR gradient under~\Cref{eq:dm_tracking_error} formulation,
which reveals the mismatch between the global coefficient against state-dependent behavior,
thus leading to a natural sample-level adaptation.

Specifically, let
$\widehat{\boldsymbol{\delta}}
=
\operatorname{sg}[
\widetilde{\mathbf{s}}_{t|0}-\mathbf{s}_\psi]$
and
$\widehat{\mathbf{u}}
=
\widehat{\boldsymbol{\delta}}(I+t^2J_\psi)$,
where $J_\psi=\frac{\partial\mathbf{s}_\psi}{\partial\mathbf{x}_t}$ and
$\widetilde{\mathbf{s}}_{t|0}$ is the sampled perturbation score.
Here, $\widehat{\boldsymbol{\delta}}$ is a sampled proxy for the compensating
direction $\mathbf{s}_q-\mathbf{s}_\psi$.
For each sample, we fit $\frac{2\lambda}{t^2}\widehat{\mathbf{u}}$ to $\widehat{\boldsymbol{\delta}}$ using a regularized least-squares criterion.
We refer to the resulting sample-wise calibration as \emph{Adaptive Tracking Error (TE)}:
\begin{equation}
\widehat{\lambda}_{\mathrm{TE}}
=
\operatorname{sg}\!\left[
\frac{t^2}{2}
\frac{
\max\!\left(
\langle\widehat{\mathbf{u}},\widehat{\boldsymbol{\delta}}\rangle,0
\right)
}{
\|\widehat{\mathbf{u}}\|_2^2+\varepsilon
}
\right],
\qquad
\widehat{\lambda}_{\mathrm{TE}}\ell_{\mathrm{TE}}
=
-\widehat{\lambda}_{\mathrm{TE}}
\left\|
\widetilde{\mathbf{s}}_{t|0}-\mathbf{s}_\psi
\right\|_2^2.
\label{eq:adaptive_te_loss}
\end{equation}
Details are provided in~\Cref{app:te_derivation}.
Although it does not guarantee full recovery of the ideal marginal DM gradient,
we observe sustained distillation at $\mathrm{TTUR}=1$.
Together,
these improvements on both sides nevertheless retain an online estimate of the evolving student score.
For a fixed class-conditional dataset, the score of its perturbed empirical distribution can be evaluated explicitly from its samples~\citep{gumemorization}.
Here, however, DM requires the score of the current student distribution under various text conditions, which a fixed reference dataset does not directly provide.

\subsection{Transition anchoring}

The effectiveness of CA motivates asking whether its stabilization requires
an online estimate of the student distribution.
We investigate an alternative that directly anchors student transitions
to the frozen dynamics of the pretrained teacher.
Rather than estimating a teacher--student score discrepancy, these objectives
penalize deviations from teacher-induced transitions at states visited
by the student.
We refer to this family as \emph{transition anchoring} and study finite-interval
trajectory matching, its single-step velocity form, and a compositional
consistency variant.

Building on the interval formulation of TDM~\citep{luo2025learning}, we replace online distribution matching within each interval with deterministic teacher ODEs.
Let $G_{\theta}^{t\rightarrow s}$ denote the student transition from the discretized steps $t,s\in \{t_i\}^{S}$ and $\Phi_{\phi,K}^{t\rightarrow s}$ a frozen teacher trajectory computed using $K$ ODE steps, where $t>s$. Given a state $\mathbf{x}_{t}$ sampled from the student trajectory, we define
\begin{equation}
\mathcal{L}_{\mathrm{ODE}}^{(K)}
=
\mathbb{E}_{t,\mathbf{x}_{t}}
\left[
\left\|
G_{\theta}^{t\rightarrow s}
\left(
\mathbf{x}_{t}
\right)
-
\operatorname{sg}
\left[
\Phi_{\phi,K}^{t\rightarrow s}
\left(
\mathbf{x}_{t}
\right)
\right]
\right\|_2^2
\right].
\label{eq:ode_rollout_loss}
\end{equation}
To examine how much teacher integration is necessary for stabilization,
we reduce the teacher solver to a single Euler step. Let $h=t-s>0$ be the step size, which gives the single-step velocity variant
\begin{equation}
\mathcal{L}_{\mathrm{ODE}}^{(1)}
=
\mathbb{E}_{t,\mathbf{x}_{t}}
\left[
h^2
\left\|
\mathbf{v}_{\theta}
\left(
\mathbf{x}_{t},t
\right)
-
\mathbf{v}_{\phi}
\left(
\mathbf{x}_{t},t
\right)
\right\|_2^2
\right]
\propto
\mathcal{L}_{\mathrm{vel}}.
\label{eq:velocity_regularization}
\end{equation}
Although this local constraint does not guarantee agreement with the teacher's full trajectories, we find it sufficient for stabilization in our experiments.
This admits an interpretation analogous to methods such as Flow-GRPO~\citep{liu2026flow}, except that the reward is provided internally by the teacher conditional posterior, whose gradient corresponds to the classifier score.
\begin{equation}
\max_{\theta}\ \mathbb{E}\!\left[r_{\phi}(\mathbf{x}_t,\mathbf{c})\right]
-\beta\left\|\mathbf{v}_{\theta}-\mathbf{v}_{\phi}\right\|_2^2,
\qquad
r_{\phi}(\mathbf{x}_t,\mathbf{c})=\log p_{\phi}(\mathbf{c}\mid\mathbf{x}_t).
\label{eq:velocity_reward}
\end{equation}

The same principle can be applied to consistency variants.
Following CTM~\citep{kim2024consistency} and ISG in SenseFlow~\citep{ge2025senseflow}, we also include the consistency trajectory loss (Cons).
For $t>u>s$,
\begin{equation}
\mathcal{L}_{\mathrm{Cons}}
=
\mathbb{E}_{t,\mathbf{x}_t}
\left[
\left\|
G_{\theta}^{t\rightarrow s}(\mathbf{x}_t)
-
\operatorname{sg}\!\left[
G_{\theta}^{u\rightarrow s}
\circ
\Phi_{\phi,K}^{t\rightarrow u}(\mathbf{x}_t)
\right]
\right\|_2^2
\right].
\label{eq:consistency_trajectory}
\end{equation}

\noindent\textbf{Final-step perceptual loss.}
During distillation driven by CA, we find oversaturation and simplified local details resembling over-guidance behaviors~\citep{sadat2024eliminating} in some cases.
Such local-detail degradation can persist along vanilla distribution matching or MSE-based transition anchoring.
Perceptual losses~\citep{zhao2026perceptual,song2023consistency} provide a feature-space objective that better reflects perceptual similarity than vanilla MSE.
We therefore provide an option to apply perceptual supervision at the final student step in image space, where the teacher endpoint supports a reliable perceptual reference.
Intermediate steps retain the original MSE anchoring objective to preserve stable transition. (Design details are in~\Cref{app:loss_ablations})

\section{Experiments}

\noindent\textbf{Setup.}
We evaluate SD3.5-{M,L}~\citep{esser2024scaling}, and FLUX.2-klein-base-{4B,9B}~\citep{flux-2-2025}.
All students use four sampling steps, following~\citep{luo2025learning,ge2025senseflow}.
We compare transition anchoring (Traj, Vel, Cons), distribution matching (DM, DM+IDA~\citep{ge2025senseflow}, DM+TE), and hybrid regularization (DM+Vel).
We use TDM~\citep{luo2025learning} as the distribution-matching backbone and denote it by DM for brevity.
For stabilization experiments, transition anchoring uses MSE as the endpoint loss by default.
We evaluate on 10K MSCOCO prompts (COCO10K)~\citep{lin2014microsoft}. For evaluation metrics, we include Aesthetic Score (Aes.)~\citep{schuhmann2022aesthetics}, HPSv2.1~\citep{wu2023human}, CLIPScore~\citep{hessel2021clipscore}, PickScore (Pick)~\citep{kirstain2023pickapic}, ImageReward (IR)~\citep{xu2023imagereward},
and FID against teacher-generated samples (FID-T)~\citep{heusel2017gans}.
Implementation details are provided in Appendix~\ref{sec:exp_setup}.

\begin{figure*}[t]
    \centering
    \includegraphics[width=\textwidth]{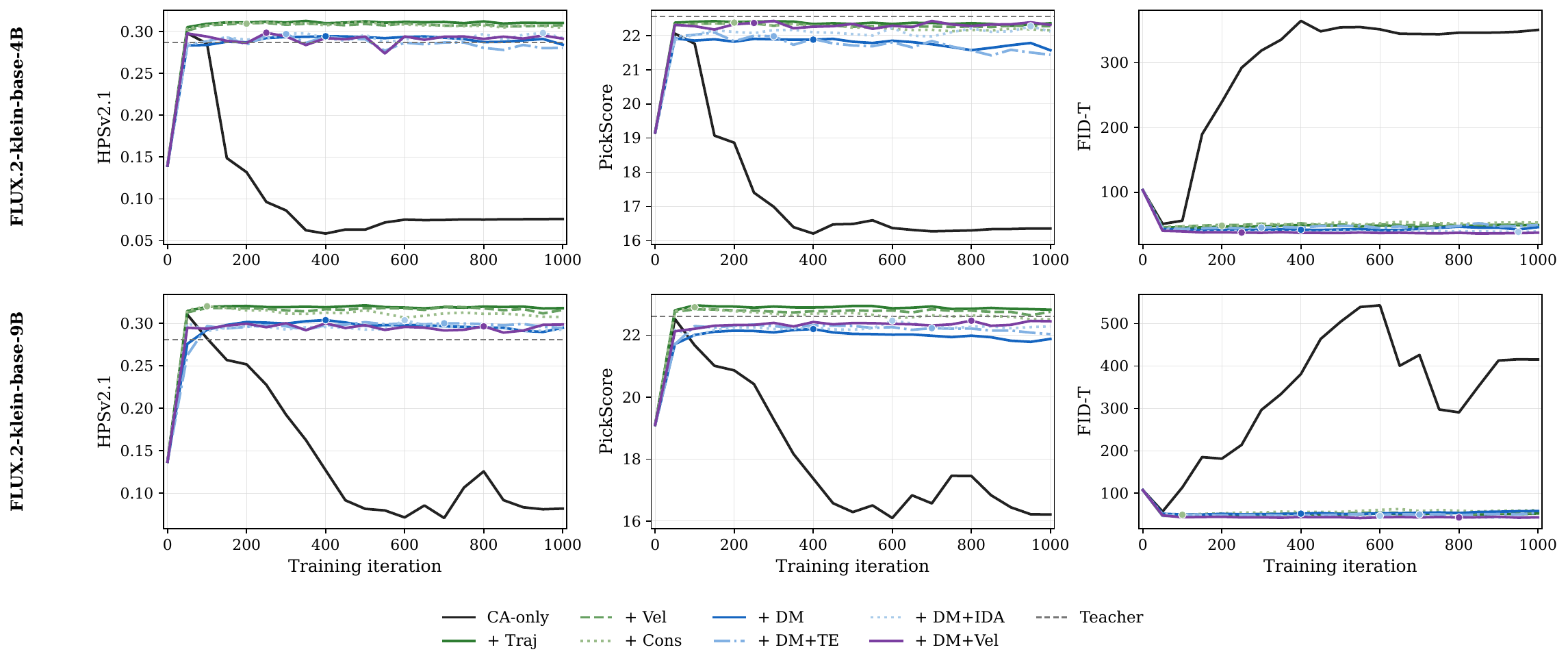}
    \caption{
    Training curves for FLUX.2-klein-base-4B and FLUX.2-klein-base-9B. Evaluation is conducted on 1K MSCOCO prompts. Gray dashed lines indicate teacher performance.
    }
    \label{fig:flux_regmain_trends}
\end{figure*}

\noindent\textbf{Main comparison.}
\Cref{fig:flux_regmain_trends} examines whether regularization sustains the initial benefits of CA-only distillation.
CA-only initially improves but rapidly deteriorates, whereas both transition anchoring and distribution-matching variants stabilize CA in the evaluated interval.

\begin{table*}[t]
\centering
\small
\setlength{\tabcolsep}{3.6pt}
\renewcommand{\arraystretch}{1.12}
\resizebox{\textwidth}{!}{
\begin{tabular}{lccc@{\hspace{7pt}}ccc@{\hspace{7pt}}ccc@{\hspace{7pt}}ccc}
\toprule
\multirow{2}{*}{Method}
& \multicolumn{3}{c}{SD3.5-M}
& \multicolumn{3}{c}{SD3.5-L}
& \multicolumn{3}{c}{FLUX.2-klein-base-4B}
& \multicolumn{3}{c}{FLUX.2-klein-base-9B} \\
\cmidrule(lr){2-4}\cmidrule(lr){5-7}\cmidrule(lr){8-10}\cmidrule(lr){11-13}
& HPS$\uparrow$ & Pick$\uparrow$ & FID-T$\downarrow$
& HPS$\uparrow$ & Pick$\uparrow$ & FID-T$\downarrow$
& HPS$\uparrow$ & Pick$\uparrow$ & FID-T$\downarrow$
& HPS$\uparrow$ & Pick$\uparrow$ & FID-T$\downarrow$ \\
\midrule
Teacher
& 0.2809 & 22.37 & --
& 0.2950 & 22.78 & --
& 0.2870 & \textbf{22.55} & --
& 0.2806 & 22.60 & -- \\
\midrule
\multicolumn{13}{l}{\textit{Stabilizers used during Classifier Score Distillation}} \\[-2pt]
\rowcolor{dmrow}
+ DM
& 0.3025 & 22.70 & 8.79
& 0.2885 & 22.66 & 13.95
& 0.2932 & 21.85 & 13.97
& 0.3006 & 22.11 & 23.37 \\
\rowcolor{dmrow}
+ DM+IDA
& 0.2984 & 22.68 & 11.98
& 0.2999 & 22.89 & 8.44
& 0.2963 & 22.22 & 10.76
& 0.3009 & 22.38 & 17.34 \\
\rowcolor{dmrow}
+ DM+TE
& 0.2889 & 22.37 & 7.87
& 0.2869 & 22.71 & 11.09
& 0.2954 & 21.95 & 16.74
& 0.2977 & 22.17 & 21.91 \\
\rowcolor{trajrow}
+ Traj
& 0.3102 & \textbf{22.75} & 11.18
& 0.3141 & 22.87 & 9.97
& \textbf{0.3101} & 22.30 & 20.37
& \textbf{0.3200} & \textbf{22.89} & 21.12 \\
\rowcolor{trajrow}
+ Vel
& 0.3099 & 22.67 & 12.96
& 0.3104 & 22.64 & 15.04
& 0.3085 & 22.29 & 22.65
& 0.3185 & 22.79 & 24.49 \\
\rowcolor{trajrow}
+ Cons
& \textbf{0.3174} & 22.57 & 19.19
& \textbf{0.3179} & 22.57 & 15.29
& 0.3084 & 22.33 & 21.18
& 0.3182 & 22.84 & 21.12 \\
\rowcolor{hybridrow}
+ DM+Vel
& 0.2999 & 22.68 & \textbf{7.09}
& 0.3068 & \textbf{23.03} & \textbf{7.69}
& 0.2964 & 22.30 & \textbf{9.76}
& 0.2944 & 22.39 & \textbf{13.15} \\
\bottomrule
\end{tabular}
}
\caption{
Main COCO10K results across four models; full six-metric results are in \Cref{tab:sd_main_results,tab:flux_main_results}.
\colorbox{trajrow}{Transition anchoring}, \colorbox{dmrow}{distribution matching}, and \colorbox{hybridrow}{hybrid} denote the method families.
}
\label{tab:main_results}
\end{table*}

\begin{figure*}[!t]
    \centering
    \includegraphics[width=\textwidth]{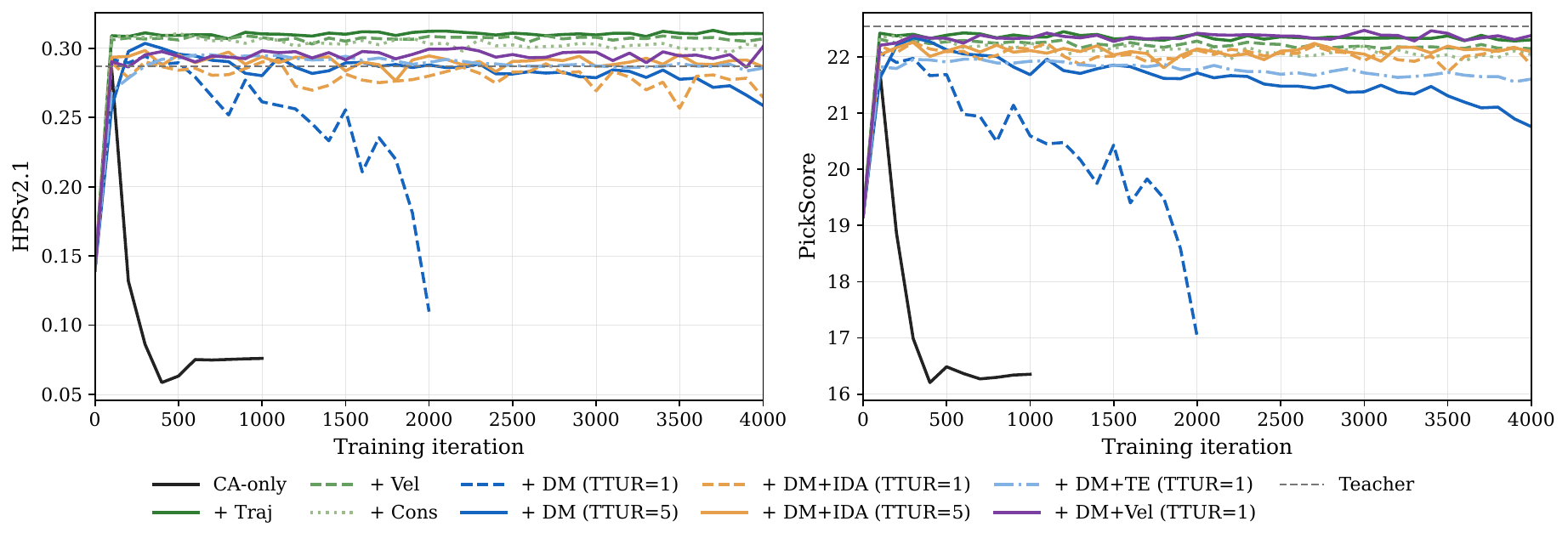}
    \caption{Long-horizon stability test on FLUX.2-klein-base-4B.}
    \label{fig:flux4b_stability_4k}
\end{figure*}
\begin{figure*}[!b]
    \centering
    \includegraphics[width=\textwidth]{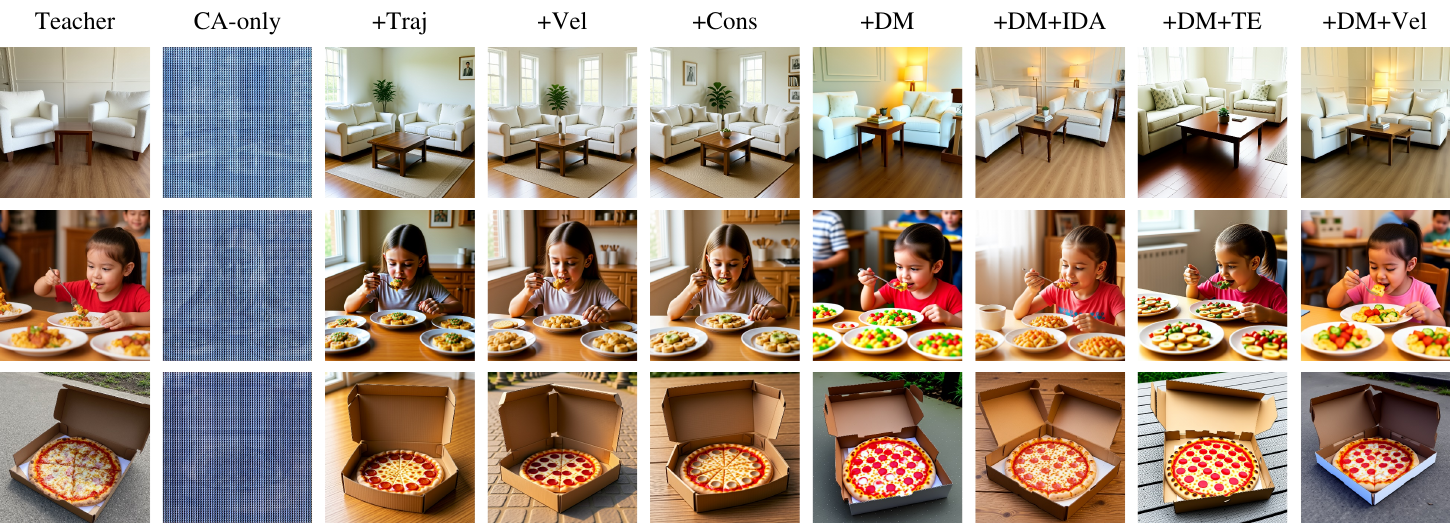}
    \caption{Qualitative comparison on FLUX.2-klein-base-4B across transition anchoring, distribution matching, and hybrid regularization.}
    \label{fig:qualitative_main}
\end{figure*}

\Cref{tab:main_results} shows that TA generally achieves higher HPS, while combining velocity anchoring with DM yields the lowest FID-T on all four models.
On FLUX.2-klein-base-4B, Vel achieves HPS $0.3085$ and FID-T $22.65$, compared with $0.2964$ and $9.76$ for DM+Vel.
Their PickScores are nearly identical ($22.29$ and $22.30$).
\Cref{fig:qualitative_main} complements these metrics with qualitative comparisons.
Full six-metric results (\Cref{tab:sd_main_results,tab:flux_main_results}) and training curves are in Appendix~\ref{app:reg_main_full}.

\begin{table*}[t]
    \centering
    \small
    \setlength{\tabcolsep}{3.4pt}
    \renewcommand{\arraystretch}{1.16}
    \resizebox{\textwidth}{!}{%
    \begin{tabular}{lcccccccc}
        \toprule
        \textbf{Model}
        & \textbf{CA-only}
        & \textbf{+ Traj}
        & \textbf{+ Vel}
        & \textbf{+ Cons}
        & \textbf{+ DM@5}
        & \textbf{+ DM+TE@1}
        & \textbf{+ DM+IDA@5}
        & \textbf{+ DM+Vel@1} \\
        \midrule
        FLUX.2-klein-base-4B
        & 16.5
        & 29.0~\colorbox{dmrow}{\strut$\times\,1.75$}
        & 19.7~\colorbox{dmrow}{\strut$\times\,1.19$}
        & 21.4~\colorbox{dmrow}{\strut$\times\,1.29$}
        & 77.5~\colorbox{dmrow}{\strut$\times\,4.69$}
        & 30.5~\colorbox{dmrow}{\strut$\times\,1.85$}
        & 78.7~\colorbox{dmrow}{\strut$\times\,4.76$}
        & 28.0~\colorbox{dmrow}{\strut$\times\,1.70$} \\
        FLUX.2-klein-base-9B
        & 16.3
        & 28.6~\colorbox{dmrow}{\strut$\times\,1.75$}
        & 19.4~\colorbox{dmrow}{\strut$\times\,1.19$}
        & 21.0~\colorbox{dmrow}{\strut$\times\,1.29$}
        & 77.3~\colorbox{dmrow}{\strut$\times\,4.74$}
        & 30.2~\colorbox{dmrow}{\strut$\times\,1.85$}
        & 78.2~\colorbox{dmrow}{\strut$\times\,4.79$}
        & 27.5~\colorbox{dmrow}{\strut$\times\,1.69$} \\
        \bottomrule
    \end{tabular}%
    }
    \caption{Mean seconds per student update. Multipliers are relative to CA-only. @$k$ denotes $k$ fake-score updates per student update.}
    \label{tab:wall_clock_time}
\end{table*}

\noindent\textbf{Update cost and long-horizon stability.}
\Cref{tab:wall_clock_time} reports time per student update on four H200 GPUs.
TA avoids training a fake-score model, but its cost depends on the teacher rollout.
On FLUX.2-klein-base-4B, Vel takes $19.7$ seconds per update and Traj takes $29.0$, compared with $28.0$ for DM+Vel at TTUR$=1$.
A controlled comparison shows that Vel stabilizes DM at TTUR$=1$ (Appendix~\ref{app:dm_vel_control}).

\Cref{fig:flux4b_stability_4k} shows how velocity anchoring complements DM.
CA-only collapses within 1K updates, and vanilla DM at TTUR$=1$ deteriorates by 2K. The decline occurs later in the TTUR$=5$ run.
With velocity anchoring, DM maintains stable preference scores through 4K updates with one fake-score update per student update.
TA alone, DM+IDA, and Adaptive TE (DM+TE) also sustain CA over this horizon.

\begin{wraptable}{r}{0.5\textwidth}
\centering
\small
\setlength{\tabcolsep}{3pt}
\begin{adjustbox}{max width=\linewidth}
\begin{tabular}{@{}lcccccc@{}}
\toprule
\multirow{2}{*}{Loss} & \multicolumn{3}{c}{FLUX-4B} & \multicolumn{3}{c}{FLUX-9B} \\
\cmidrule(lr){2-4}\cmidrule(lr){5-7}
& HPS$\uparrow$ & Pick$\uparrow$ & FID-T$\downarrow$
& HPS$\uparrow$ & Pick$\uparrow$ & FID-T$\downarrow$ \\
\midrule
\rowcolor{trajrow}
Traj + MSE & 0.3101 & 22.30 & 20.37 & 0.3200 & 22.89 & 21.12 \\
\rowcolor{hybridrow}
Traj + Perc. (final) & 0.3042 & 22.51 & 14.12 & 0.3204 & 22.97 & 16.22 \\
\midrule
\rowcolor{trajrow}
Cons + MSE & 0.3084 & 22.33 & 21.18 & 0.3182 & 22.84 & 21.12 \\
\rowcolor{hybridrow}
Cons + Perc. (final) & 0.3012 & 22.50 & 13.76 & 0.3203 & 23.07 & 14.58 \\
\bottomrule
\end{tabular}
\end{adjustbox}
\caption{Final-step perceptual loss on COCO10K.}
\label{tab:perceptual_main}
\end{wraptable}

\begin{figure*}[!htbp]
    \centering
    \includegraphics[width=\textwidth]{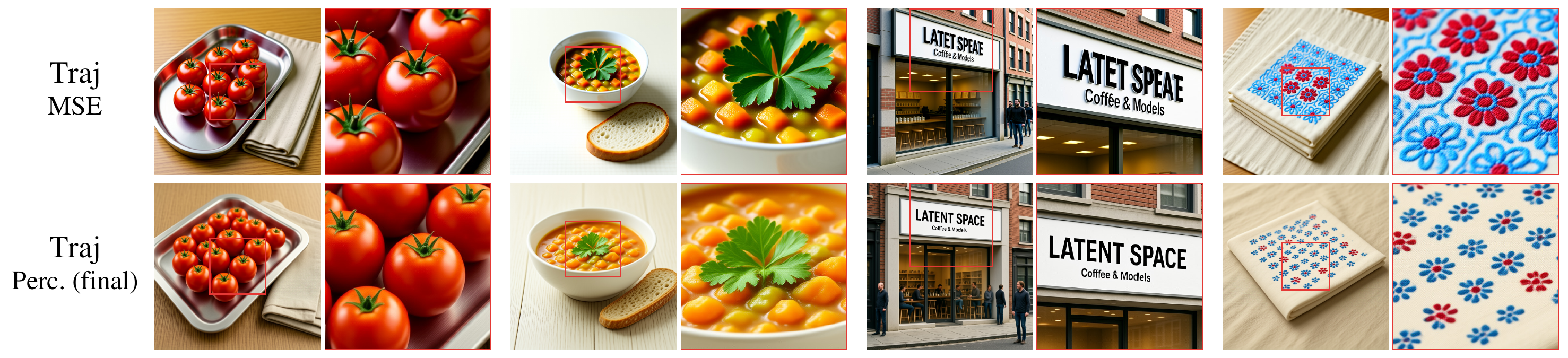}
    \caption{Trajectory anchoring with MSE (top) and final perceptual loss (bottom) on FLUX.2-klein-base-4B. Each example pairs the full image (left) with the enlarged region marked in red (right).}
    \label{fig:qualitative_perceptual_main}
\end{figure*}

\noindent\textbf{Perceptual refinement.}
As illustrated in~\Cref{fig:qualitative_main}, the compared stabilizers stabilize optimization but can still inherit CA-related oversaturation and simplified local details.
We alleviate these artifacts through final-step perceptual supervision: intermediate steps retain MSE anchoring, and perceptual loss is applied only at the final student step.
\Cref{tab:perceptual_main,fig:qualitative_perceptual_main} compare this refinement with MSE-based transition anchoring.
Final-step perceptual supervision improves local-detail preservation and reduces oversaturation while maintaining comparable preference performance.
Full perceptual-loss ablations are provided in Appendix~\ref{app:loss_ablations}.

\section{Conclusion}
In this work, we investigate the mechanism and stabilization of classifier score distillation in text-to-image generation.
Mechanistically, controlled Gaussian-mixture experiments show that finer condition groupings yield more mode-discriminative classifier-score directions and improve CA-only distillation.
Score-space interpolation in text-to-image models further shows that retaining more fine-condition score information prolongs the effective optimization phase, but does not prevent collapse.
For stabilization, we first examine fake-side tracking strategies and student-side regularization within DM.
Despite these improvements, such approaches still require an online estimate of the evolving student score.
We therefore move beyond the reverse KL formulation and study transition anchoring, which constrains student transitions using frozen teacher dynamics.
We further study final-step perceptual supervision to alleviate CA-associated oversaturation and local-detail degradation.
Across four models, transition anchoring sustains CA with competitive preference scores while avoiding the cost of training an online fake-score model.
Velocity anchoring also reduces the need for frequent fake-score updates in DM. With one such update per student update, the hybrid yields the lowest FID-T among the tested stabilizers.

\clearpage
\bibliographystyle{ieeenat_fullname}
\bibliography{main}

@inproceedings{karras2024guiding,
  title={Guiding a diffusion model with a bad version of itself},
  author={Karras, Tero and Aittala, Miika and Kynk{\"a}{\"a}nniemi, Tuomas and Lehtinen, Jaakko and Aila, Timo and Laine, Samuli},
  booktitle={Proc. NeurIPS},
  year={2024}
}

@inproceedings{ho2020denoising,
  title={Denoising diffusion probabilistic models},
  author={Ho, Jonathan and Jain, Ajay and Abbeel, Pieter},
  booktitle={Proc. NeurIPS},
  year={2020}
}

@inproceedings{sohl2015deep,
  title={Deep unsupervised learning using nonequilibrium thermodynamics},
  author={Sohl-Dickstein, Jascha and Weiss, Eric and Maheswaranathan, Niru and Ganguli, Surya},
  booktitle={Proc. ICML},
  year={2015}
}

@inproceedings{songscore,
  title={Score-Based Generative Modeling through Stochastic Differential Equations},
  author={Song, Yang and Sohl-Dickstein, Jascha and Kingma, Diederik P and Kumar, Abhishek and Ermon, Stefano and Poole, Ben},
  booktitle={Proc. ICLR},
  year={2021}
}

@inproceedings{lipmanflow,
  title={Flow Matching for Generative Modeling},
  author={Lipman, Yaron and Chen, Ricky TQ and Ben-Hamu, Heli and Nickel, Maximilian and Le, Matthew},
  booktitle={Proc. ICLR},
  year={2023}
}

@inproceedings{liuflow,
  title     = {Flow Straight and Fast: Learning to Generate and Transfer Data with Rectified Flow},
  author    = {Liu, Xingchao and Gong, Chengyue and Liu, Qiang},
  booktitle = {Proc. ICLR},
  year      = {2023}
}

@article{albergo2023stochastic,
  title   = {Stochastic Interpolants: A Unifying Framework for Flows and Diffusions},
  author  = {Albergo, Michael S. and Boffi, Nicholas M. and Vanden-Eijnden, Eric},
  journal = {JMLR},
  year    = {2025}
}

@article{cai2025z,
  title={Z-image: An efficient image generation foundation model with single-stream diffusion transformer},
  author={Cai, Huanqia and Cao, Sihan and Du, Ruoyi and Gao, Peng and Hoi, Steven and Hou, Zhaohui and Huang, Shijie and Jiang, Dengyang and Jin, Xin and Li, Liangchen and others},
  journal={arXiv preprint arXiv:2511.22699},
  year={2025}
}

@inproceedings{yinimproved,
  title={Improved Distribution Matching Distillation for Fast Image Synthesis},
  author={Yin, Tianwei and Gharbi, Micha{\"e}l and Park, Taesung and Zhang, Richard and Shechtman, Eli and Durand, Fredo and Freeman, William T},
  booktitle={Proc. NeurIPS},
  year={2024}
}

@inproceedings{song2023consistency,
  title={Consistency models},
  author={Song, Yang and Dhariwal, Prafulla and Chen, Mark and Sutskever, Ilya},
  booktitle={Proc. ICML},
  year={2023}
}

@inproceedings{salimansprogressive,
  title={Progressive Distillation for Fast Sampling of Diffusion Models},
  author={Salimans, Tim and Ho, Jonathan},
  booktitle={Proc. ICLR},
  year={2022},
}

@inproceedings{sauer2024adversarial,
  title={Adversarial Diffusion Distillation},
  author={Sauer, Axel and Lorenz, Dominik and Blattmann, Andreas and Rombach, Robin},
  booktitle={Proc. ECCV},
  year={2024}
}

@inproceedings{luo2023diff,
  title={Diff-instruct: A universal approach for transferring knowledge from pre-trained diffusion models},
  author={Luo, Weijian and Hu, Tianyang and Zhang, Shifeng and Sun, Jiacheng and Li, Zhenguo and Zhang, Zhihua},
  booktitle={Proc. NeurIPS},
  year={2023}
}

@inproceedings{wang2023prolificdreamer,
  title={Prolificdreamer: High-fidelity and diverse text-to-3d generation with variational score distillation},
  author={Wang, Zhengyi and Lu, Cheng and Wang, Yikai and Bao, Fan and Li, Chongxuan and Su, Hang and Zhu, Jun},
  booktitle={Proc. NeurIPS},
  year={2023}
}

@inproceedings{ge2025senseflow,
  title={SenseFlow: Scaling Distribution Matching for Flow-based Text-to-Image Distillation},
  author={Ge, Xingtong and Zhang, Xin and Xu, Tongda and Zhang, Yi and Zhang, Xinjie and Wang, Yan and Zhang, Jun},
  booktitle={Proc. ICLR},
  year={2026}
}

@inproceedings{liu2025decoupled,
  title={Decoupled DMD: CFG Augmentation as the Spear, Distribution Matching as the Shield},
  author={Liu, Dongyang and Gao, Peng and Liu, David and Du, Ruoyi and Li, Zhen and Wu, Qilong and Jin, Xin and Cao, Sihan and Zhang, Shifeng and Li, Hongsheng and others},
  booktitle={Proc. ICLR},
  year={2026}
}

@inproceedings{yutext,
  title={Text-to-3D with Classifier Score Distillation},
  author={Yu, Xin and Guo, Yuan-Chen and Li, Yangguang and Liang, Ding and Zhang, Song-Hai and QI, XIAOJUAN},
  booktitle={Proc. ICLR},
  year={2024}
}

@inproceedings{ren2024hyper,
  title={Hyper-sd: Trajectory segmented consistency model for efficient image synthesis},
  author={Ren, Yuxi and Xia, Xin and Lu, Yanzuo and Zhang, Jiacheng and Wu, Jie and Xie, Pan and Wang, Xing and Xiao, Xuefeng},
  booktitle={Proc. NeurIPS},
  year={2024}
}

@inproceedings{sauer2024fast,
  title={Fast high-resolution image synthesis with latent adversarial diffusion distillation},
  author={Sauer, Axel and Boesel, Frederic and Dockhorn, Tim and Blattmann, Andreas and Esser, Patrick and Rombach, Robin},
  booktitle={Proc. SIGGRAPH Asia},
  year={2024}
}

@inproceedings{yin2024one,
  title={One-step diffusion with distribution matching distillation},
  author={Yin, Tianwei and Gharbi, Micha{\"e}l and Zhang, Richard and Shechtman, Eli and Durand, Fredo and Freeman, William T and Park, Taesung},
  booktitle={Proc. CVPR},
  year={2024}
}

@inproceedings{zhou2024score,
  title={Score identity distillation: Exponentially fast distillation of pretrained diffusion models for one-step generation},
  author={Zhou, Mingyuan and Zheng, Huangjie and Wang, Zhendong and Yin, Mingzhang and Huang, Hai},
  booktitle={Proc. ICML},
  year={2024}
}

@article{huang2024flow,
  title={Flow generator matching},
  author={Huang, Zemin and Geng, Zhengyang and Luo, Weijian and Qi, Guo-jun},
  journal={arXiv preprint arXiv:2410.19310},
  year={2024}
}

@inproceedings{zheng2025large,
  title={Large scale diffusion distillation via score-regularized continuous-time consistency},
  author={Zheng, Kaiwen and Wang, Yuji and Ma, Qianli and Chen, Huayu and Zhang, Jintao and Balaji, Yogesh and Chen, Jianfei and Liu, Ming-Yu and Zhu, Jun and Zhang, Qinsheng},
  booktitle={Proc. ICLR},
  year={2026}
}

@inproceedings{kingma2023understanding,
  title={Understanding diffusion objectives as the elbo with simple data augmentation},
  author={Kingma, Diederik and Gao, Ruiqi},
  booktitle={Proc. NeurIPS},
  year={2023}
}

@misc{gao2025diffusionmeetsflow,
  author = {Gao, Ruiqi and Hoogeboom, Emiel and Heek, Jonathan and Bortoli, Valentin De and Murphy, Kevin P. and Salimans, Tim},
  title = {Diffusion Meets Flow Matching: Two Sides of the Same Coin},
  year = {2024},
  url  = {https://diffusionflow.github.io/}
}

@inproceedings{ho2021classifier,
  title={Classifier-Free Diffusion Guidance},
  author={Ho, Jonathan and Salimans, Tim},
  booktitle={Proc. NeurIPS Workshop},
  year={2021}
}

@inproceedings{esser2024scaling,
  title={Scaling rectified flow transformers for high-resolution image synthesis},
  author={Esser, Patrick and Kulal, Sumith and Blattmann, Andreas and Entezari, Rahim and M{\"u}ller, Jonas and Saini, Harry and Levi, Yam and Lorenz, Dominik and Sauer, Axel and Boesel, Frederic and others},
  booktitle={Proc. ICML},
  year={2024}
}

@inproceedings{rombach2022high,
  title={High-resolution image synthesis with latent diffusion models},
  author={Rombach, Robin and Blattmann, Andreas and Lorenz, Dominik and Esser, Patrick and Ommer, Bj{\"o}rn},
  booktitle={Proc. CVPR},
  year={2022}
}

@InProceedings{yuan2026improving,
    author    = {Yuan, Liangyu and Huang, Yufei and Lei, Mingkun and Zhao, Tong and Wang, Ruoyu and Chi, Changxi and Wang, Yiwei and Zhang, Chi},
    title     = {Improving Diffusion Generalization with Weak-to-Strong Segmented Guidance},
    booktitle = {Proc. CVPR},
    year      = {2026},
}

@article{wu2026diversity,
  title={Diversity-Preserved Distribution Matching Distillation for Fast Visual Synthesis},
  author={Wu, Tianhe and Li, Ruibin and Zhang, Lei and Ma, Kede},
  journal={arXiv preprint arXiv:2602.03139},
  year={2026}
}

@inproceedings{fan2025phased,
  title={Phased DMD: Few-step Distribution Matching Distillation via Score Matching within Subintervals},
  author={Fan, Xiangyu and Qiu, Zesong and Wu, Zhuguanyu and Wang, Fanzhou and Lin, Zhiqian and Ren, Tianxiang and Lin, Dahua and Gong, Ruihao and Yang, Lei},
  booktitle={Proc. CVPR},
  year={2026}
}

@article{li20261,
  title={1. x-Distill: Breaking the Diversity, Quality, and Efficiency Barrier in Distribution Matching Distillation},
  author={Li, Haoyu and Wen, Tingyan and Qi, Lin and Wu, Zhe and Chen, Yihuang and Zhou, Xing and Zhu, Lifei and Wang, Xueqian and Zhang, Kai},
  journal={arXiv preprint arXiv:2604.04018},
  year={2026}
}

@inproceedings{luo2025learning,
  title={Learning few-step diffusion models by trajectory distribution matching},
  author={Luo, Yihong and Hu, Tianyang and Sun, Jiacheng and Cai, Yujun and Tang, Jing},
  booktitle={Proc. ICCV},
  year={2025}
}

@inproceedings{chadebec2025flash,
	title={Flash Diffusion: Accelerating Any Conditional Diffusion Model for Few Steps Image Generation},
	author={Clement Chadebec and Onur Tasar and Eyal Benaroche and Benjamin Aubin},
	booktitle={Proc. AAAI},
	year={2025}
}

@article{wu2023human,
  title={Human preference score v2: A solid benchmark for evaluating human preferences of text-to-image synthesis},
  author={Wu, Xiaoshi and Hao, Yiming and Sun, Keqiang and Chen, Yixiong and Zhu, Feng and Zhao, Rui and Li, Hongsheng},
  journal={arXiv preprint arXiv:2306.09341},
  year={2023}
}

@misc{schuhmann2022aesthetics,
    author={Christoph Schuhmann},
    title={LAION-Aesthetics},
    year={2022},
    howpublished={\url{https://laion.ai/blog/laion-aesthetics/}},
}

@inproceedings{hessel2021clipscore,
  title={Clipscore: A reference-free evaluation metric for image captioning},
  author={Hessel, Jack and Holtzman, Ari and Forbes, Maxwell and Le Bras, Ronan and Choi, Yejin},
  booktitle={Proc. EMNLP},
  year={2021}
}

@article{liu2026highfidelitytwostepimagegeneration,
      title={High-Fidelity Two-Step Image Generation via Teacher-Aligned End-to-End Distillation}, 
      author={Dongyang Liu and Ruoyi Du and David Liu and Dengyang Jiang and Liangchen Li and Qilong Wu and Zhen Li and Steven C. H. Hoi and Hongsheng Li and Peng Gao},
      year={2026},
      journal={arXiv preprint arXiv:2606.12575}
}

@inproceedings{geng2026mean,
  title={Mean flows for one-step generative modeling},
  author={Geng, Zhengyang and Deng, Mingyang and Bai, Xingjian and Kolter, Zico and He, Kaiming},
  booktitle={Proc. NeurIPS},
  year={2025}
}

@article{boffi2024flow,
  title={Flow map matching with stochastic interpolants: A mathematical framework for consistency models},
  author={Boffi, Nicholas M and Albergo, Michael S and Vanden-Eijnden, Eric},
  journal={arXiv preprint arXiv:2406.07507},
  year={2024}
}

@article{gumemorization,
  title={On Memorization in Diffusion Models},
  author={Gu, Xiangming and Du, Chao and Pang, Tianyu and Li, Chongxuan and Lin, Min and Wang, Ye},
  journal={TMLR},
  year={2025}
}

@article{lin2026continuous,
  title={Continuous Adversarial Flow Models},
  author={Lin, Shanchuan and Yang, Ceyuan and Lin, Zhijie and Chen, Hao and Fan, Haoqi},
  journal={arXiv preprint arXiv:2604.11521},
  year={2026}
}

@inproceedings{zheng2025diffusionnft,
  title={Diffusionnft: Online diffusion reinforcement with forward process},
  author={Zheng, Kaiwen and Chen, Huayu and Ye, Haotian and Wang, Haoxiang and Zhang, Qinsheng and Jiang, Kai and Su, Hang and Ermon, Stefano and Zhu, Jun and Liu, Ming-Yu},
  booktitle={Proc. ICLR},
  year={2026}
}

@inproceedings{dhariwal2021diffusion,
  title={Diffusion models beat gans on image synthesis},
  author={Dhariwal, Prafulla and Nichol, Alexander},
  booktitle={Proc. NeurIPS},
  year={2021}
}

@article{xiaofeng2025intricate,
  title={The intricate dance of prompt complexity, quality, diversity, and consistency in t2i models},
  author={Xiaofeng, Zhang and Courville, Aaron and Drozdzal, Michal and Romero-Soriano, Adriana},
  journal={arXiv preprint arXiv:2510.19557},
  year={2025}
}

@article{chen2026lens,
  title={Lens: Rethinking Training Efficiency for Foundational Text-to-Image Models},
  author={Chen, Dong and Wei, Fangyun and Wan, Ziyu and Chen, Dongdong and Zhang, Jiawei and Zhao, Jinjing and Zhang, Sirui and Yue, Yang and Liang, Zhiyang and Guo, Baining and others},
  journal={arXiv preprint arXiv:2605.21573},
  year={2026}
}

@inproceedings{huang2023t2icompbench,
title = {{T2I-CompBench}: A Comprehensive Benchmark for Open-world Compositional Text-to-image Generation},
author = {Huang, Kaiyi and Sun, Kaiyue and Xie, Enze and Li, Zhenguo and Liu, Xihui},
booktitle = {Proc. NeurIPS},
year = {2023}
}

@article{hu2024ella,
title         = {{ELLA}: Equip Diffusion Models with {LLM} for Enhanced Semantic Alignment},
author        = {Hu, Xiwei and Wang, Rui and Fang, Yixiao and Fu, Bin and Cheng, Pei and Yu, Gang},
journal       = {arXiv preprint arXiv:2403.05135},
year          = {2024}
}

@inproceedings{sun2023journeydb,
title     = {{JourneyDB}: A Benchmark for Generative Image Understanding},
author    = {Sun, Keqiang and Pan, Junting and Ge, Yuying and Li, Hao and Duan, Haodong and Wu, Xiaoshi and Zhang, Renrui and Zhou, Aojun and Qin, Zipeng and Wang, Yi and others},
booktitle = {Proc. NeurIPS},
year      = {2023}
}

@inproceedings{heusel2017gans,
  title     = {{GANs} Trained by a Two Time-Scale Update Rule Converge to a Local Nash Equilibrium},
  author    = {Heusel, Martin and Ramsauer, Hubert and Unterthiner, Thomas and Nessler, Bernhard and Hochreiter, Sepp},
  booktitle = {Proc. NeurIPS},
  year      = {2017}
}

@inproceedings{lin2014microsoft,
  title     = {Microsoft {COCO}: Common Objects in Context},
  author    = {Lin, Tsung-Yi and Maire, Michael and Belongie, Serge and Hays, James and Perona, Pietro and Ramanan, Deva and Doll{\'a}r, Piotr and Zitnick, C. Lawrence},
  booktitle = {Proc. ECCV},
  year      = {2014}
}

@inproceedings{kirstain2023pickapic,
  title     = {Pick-a-Pic: An Open Dataset of User Preferences for Text-to-Image Generation},
  author    = {Kirstain, Yuval and Polyak, Adam and Singer, Uriel and Matiana, Shahbuland and Penna, Joe and Levy, Omer},
  booktitle = {Proc. NeurIPS},
  year      = {2023}
}

@inproceedings{mehrabi-etal-2023-resolving,
    title = "Resolving Ambiguities in Text-to-Image Generative Models",
    author = "Mehrabi, Ninareh  and
      Goyal, Palash  and
      Verma, Apurv  and
      Dhamala, Jwala  and
      Kumar, Varun  and
      Hu, Qian  and
      Chang, Kai-Wei  and
      Zemel, Richard  and
      Galstyan, Aram  and
      Gupta, Rahul",
    year = "2023",
    booktitle={Proc. ACL},
    
}

@inproceedings{xu2023imagereward,
  title={Imagereward: Learning and evaluating human preferences for text-to-image generation},
  author={Xu, Jiazheng and Liu, Xiao and Wu, Yuchen and Tong, Yuxuan and Li, Qinkai and Ding, Ming and Tang, Jie and Dong, Yuxiao},
  booktitle={Proc. NeurIPS},
  year={2023}
}

@inproceedings{wu2026sgmd,
  title={SGMD: Score Gradient Matching Distillation for Few-Step Video Diffusion Distillation},
  author={Wu, Zhuguanyu and Gong, Ruihao and Yong, Yang and Huang, Yushi and Fan, Xiangyu and Yang, Lei and Lin, Dahua and Liu, Xianglong},
  booktitle={Proc. ICML},
  year={2026}
}

@inproceedings{kim2024consistency,
  title={Consistency Trajectory Models: Learning Probability Flow {ODE} Trajectory of Diffusion},
  author={Kim, Dongjun and Lai, Chieh-Hsin and Liao, WeiHsiang and Murata, Naoki and Takida, Yuhta and Uesaka, Toshimitsu and He, Yutong and Mitsufuji, Yuki and Ermon, Stefano},
  booktitle={Proc. ICLR},
  year={2024},
  url={https://proceedings.iclr.cc/paper_files/paper/2024/file/c204d12afa0175285e5aac65188808b4-Paper-Conference.pdf}
}

@inproceedings{liu2024instaflow,
  title={{InstaFlow}: One Step is Enough for High-Quality Diffusion-Based Text-to-Image Generation},
  author={Liu, Xingchao and Zhang, Xiwen and Ma, Jianzhu and Peng, Jian and Liu, Qiang},
  booktitle={Proc. ICLR},
  year={2024},
  url={https://proceedings.iclr.cc/paper_files/paper/2024/file/4dc37a7bc61057252ce043fa3b83aac2-Paper-Conference.pdf}
}

@inproceedings{zhu2024slimflow,
  title={{SlimFlow}: Training Smaller One-Step Diffusion Models with Rectified Flow},
  author={Zhu, Yuanzhi and Liu, Xingchao and Liu, Qiang},
  booktitle={Proc. ECCV},
  year={2024},
  pages={342--359},
  doi={10.1007/978-3-031-73007-8_20},
  url={https://www.ecva.net/papers/eccv_2024/papers_ECCV/papers/10822.pdf}
}

@misc{flux-2-2025,
    author={Black Forest Labs},
    title={{FLUX.2: Frontier Visual Intelligence}},
    year={2025},
    howpublished={\url{https://bfl.ai/blog/flux-2}},
}

@misc{gladstone2026explorativemodelingunlockingpretraining,
      title={Explorative Modeling: Unlocking a Third Pretraining Axis and End-to-End Generation},
      author={Alexi Gladstone and Heng Ji and Yilun Du},
      year={2026},
      eprint={2607.27372},
      archivePrefix={arXiv},
      primaryClass={cs.LG},
      url={https://arxiv.org/abs/2607.27372},
}

@article{chen2026scaling,
  title={Scaling Properties of Text Conditioning in Visual Generation},
  author={Chen, Zilong and Deng, Chaorui and Li, Kunchang and Yuan, Hongyi and Fan, Haoqi},
  journal={arXiv preprint arXiv:2607.29679},
  year={2026}
}

@article{russakovsky2015ImageNet,
	author    = {Olga Russakovsky and
	Jia Deng and
	Hao Su and
	Jonathan Krause and
	Sanjeev Satheesh and
	Sean Ma and
	Zhiheng Huang and
	Andrej Karpathy and
	Aditya Khosla and
	Michael S. Bernstein and
	Alexander C. Berg and
	Fei{-}Fei Li},
	title     = {ImageNet Large Scale Visual Recognition Challenge},
	journal   = {IJCV},
	year      = {2015},
}

@techreport{krizhevsky2009learning,
  title       = {Learning Multiple Layers of Features from Tiny Images},
  author      = {Krizhevsky, Alex},
  institution = {University of Toronto},
  year        = {2009}
}

@misc{qwen38,
    title = {{Qwen3.8-Max}: A New Bar for Coding and Cowork},
    url = {https://qwen.ai/blog?id=qwen3.8},
    author = {{Qwen Team}},
    month = {August},
    year = {2026}
}

@inproceedings{liu2026flow,
  title={Flow-grpo: Training flow matching models via online rl},
  author={Liu, Jie and Liu, Gongye and Liang, Jiajun and Li, Yangguang and Liu, Jiaheng and Wang, Xintao and Wan, Pengfei and Zhang, Di and Ouyang, Wanli},
  booktitle={Proc. NeurIPS},
  year={2025}
}

@article{zhao2026perceptual,
  title={Perceptual Flow Matching for Few-Step Generative Modeling},
  author={Zhao, Chuyang and Song, Yifei and Wang, Hongfa and Yuan, Jianlong and Zhang, Yuan and Fu, Siming and Chen, Zhineng and Deng, Huilin and Huang, Haoyang and Duan, Nan},
  journal={arXiv preprint arXiv:2607.03524},
  year={2026}
}

@inproceedings{liu2022convnet,
  author  = {Zhuang Liu and Hanzi Mao and Chao-Yuan Wu and Christoph Feichtenhofer and Trevor Darrell and Saining Xie},
  title   = {A ConvNet for the 2020s},
  booktitle={Proc. CVPR},
  year    = {2022},
}

@inproceedings{sadat2024eliminating,
  title={Eliminating oversaturation and artifacts of high guidance scales in diffusion models},
  author={Sadat, Seyedmorteza and Hilliges, Otmar and Weber, Romann M},
  booktitle={Proc. ICLR},
  year={2025}
}

@inproceedings{huang2026steinsgate,
title={SteinsGate: Adding Causality to Diffusions for Long Video Generation via Path Integral},
author={Yufei Huang and Liangyu Yuan and Changxi Chi and Yunfan Liu and Cheng Tan and Siyuan Li and Jingbo Zhou and Haitao Lin and Chang Yu and Stan Z. Li},
booktitle={Proc. ICLR},
year={2026},
}

@article{wang2026exploring,
  title={Exploring the Design Space of Reward Backpropagation for Flow Matching},
  author={Wang, Ruoyu and Niu, Boye and Zhou, Xiangxin and Huang, Yushi and Liu, Tongliang and Zhang, Chi},
  journal={arXiv preprint arXiv:2606.11075},
  year={2026}
}

@article{yin2026alaya,
  title={Alaya-EVOKE: From Linear-Scaling Supervision to Endless World},
  author={Yin, Yuanyang and Wang, Gongxuan and Zhan, Yifan and Li, Chuanhao and Zhang, Kaipeng and Zhao, Feng},
  journal={arXiv preprint arXiv:2608.13546},
  year={2026}
}

@article{huang2026reinforcing,
  title={Reinforcing Few-step Generators via Reward-Tilted Distribution Matching},
  author={Huang, Yushi and Zhou, Xiangxin and Wang, Ruoyu and Zhang, Chi and Zhang, Jun and Pang, Tianyu},
  journal={arXiv preprint arXiv:2605.26108},
  year={2026}
}

@inproceedings{zheng2026diffusion,
  title={Diffusion transformers with representation autoencoders},
  author={Zheng, Boyang and Ma, Nanye and Tong, Shengbang and Xie, Saining},
  booktitle={Proc. ICLR},
  year={2026}
}

@inproceedings{poole2023dreamfusion,
  title={{DreamFusion}: Text-to-{3D} using {2D} Diffusion},
  author={Poole, Ben and Jain, Ajay and Barron, Jonathan T. and Mildenhall, Ben},
  booktitle={Proc. ICLR},
  year={2023}
}

@inproceedings{katzir2024nfsd,
  title={Noise-Free Score Distillation},
  author={Katzir, Oren and Patashnik, Or and Cohen-Or, Daniel and Lischinski, Dani},
  booktitle={Proc. ICLR},
  year={2024}
}

@inproceedings{wu2024theoretical,
  title={Theoretical Insights for Diffusion Guidance: A Case Study for {Gaussian} Mixture Models},
  author={Wu, Yuchen and Chen, Minshuo and Li, Zihao and Wang, Mengdi and Wei, Yuting},
  booktitle={Proc. ICML},
  year={2024}
}

@inproceedings{chidambaram2024guidance,
  title={What Does Guidance Do? A Fine-Grained Analysis in a Simple Setting},
  author={Chidambaram, Muthu and Gatmiry, Khashayar and Chen, Sitan and Lee, Holden and Lu, Jianfeng},
  booktitle={Proc. NeurIPS},
  year={2024}
}

\appendix
\newpage
\section*{Appendix}

\begingroup
\newcommand{\AppendixContentsGroup}[1]{%
    \hyperref[#1]{\textbf{\ref*{#1}\quad\nameref*{#1}}}\dotfill
    & \hyperref[#1]{\pageref*{#1}} \\
}
\newcommand{\AppendixContentsEntry}[1]{%
    \quad\hyperref[#1]{\ref*{#1}\quad\nameref*{#1}}\dotfill
    & \hyperref[#1]{\pageref*{#1}} \\
}
\noindent\textbf{Contents}\par
\noindent\begin{tabularx}{\linewidth}{@{}Xr@{}}
\AppendixContentsGroup{app:analyzing_csd}
\AppendixContentsEntry{subsec:appendix_toy}
\AppendixContentsEntry{app:t2i_condition_granularity}
\AppendixContentsGroup{app:stabilize_csd}
\AppendixContentsEntry{app:te_derivation}
\AppendixContentsEntry{app:loss_ablations}
\AppendixContentsEntry{app:limitation_future}
\AppendixContentsGroup{app:experiments}
\AppendixContentsEntry{sec:exp_setup}
\AppendixContentsEntry{app:reg_main_full}
\AppendixContentsEntry{app:sd35l_dm_lr}
\AppendixContentsEntry{app:dm_vel_control}
\AppendixContentsEntry{app:trajectory_ablations}
\AppendixContentsEntry{app:additional_experiments}
\AppendixContentsEntry{app:qualitative_results}
\end{tabularx}
\par
\endgroup

\section{Analyzing Classifier Score Distillation}
\label{app:analyzing_csd}

\subsection{Toy settings}
\label{subsec:appendix_toy}

\noindent\textbf{Synthetic 2d toy design.}
To study how condition granularity affects CA in the synthetic toy setting, we use a 2d Gaussian mixture across all toy experiments. Following AutoGuidance~\citep{karras2024guiding}, we adopt its Gaussian-mixture implementation and score-network design. The data distribution consists of $16$ equally weighted isotropic Gaussian components uniformly arranged on a circle of radius $2.5$, each with standard deviation $0.15$. We define $G\in\{2,4,8,16\}$ condition groups by partitioning adjacent components, such that each group contains $16/G$ modes.
Increasing $G$ therefore yields finer-grained conditions, while the component geometry, covariance, mixture weights, and marginal data distribution remain fixed.

For a group $c$, let $\mathcal I_c$ denote its associated component indices. The corresponding conditional distribution is
\begin{equation}
p_{\mathrm{data}}(\mathbf{x}\mid c)
=
\frac{1}{|\mathcal I_c|}
\sum_{k\in\mathcal I_c}
\mathcal N
\left(
\mathbf{x};
\boldsymbol{\mu}_k,
\sigma_{\mathrm{data}}^2\mathbf I
\right),
\end{equation}
where $\sigma_{\mathrm{data}}=0.15$. The unconditional distribution is obtained by uniformly mixing all $16$ components. This construction allows us to vary the information provided by the condition while keeping the component geometry, covariance, mixture weights, and marginal data distribution fixed.

For the distillation setting. the student is a one-step conditional generator
\begin{equation}
\mathbf{x}_0^\theta
=
G_\theta(\mathbf{z},c),
\qquad
\mathbf{z}\sim\mathcal N(\mathbf 0,5^2\mathbf I),
\end{equation}
with four magnitude-preserving hidden blocks of width $64$ and an $8$-dimensional condition embedding. We sample $t\sim\mathcal U(0,1)$, set
$\sigma_t=t/(1-t)$, and construct
\begin{equation}
\mathbf{x}_t
=
\operatorname{sg}\left[
\mathbf{x}_0^\theta+\sigma_t\boldsymbol{\epsilon}
\right].
\end{equation}
The CA direction is
\begin{equation}
\boldsymbol{\Delta}_{\mathrm{CA}}
=
\mathbf{s}_c(\mathbf{x}_t,\sigma_t,c)
-
\mathbf{s}_u(\mathbf{x}_t,\sigma_t),
\end{equation}
The student is optimized with the following objective:
\begin{equation}
\mathcal L_{\mathrm{CA}}
=
\left\|
\mathbf{x}_0^\theta
-
\operatorname{sg}\left[
\mathbf{x}_0^\theta+\boldsymbol{\Delta}_{\mathrm{CA}}
\right]
\right\|_2^2.
\end{equation}

For CA+DM, we set TTUR~\citep{yinimproved} = 5 for better fake score approximation.

\begin{figure}[htbp]
    \centering
    \includegraphics[width=0.98\linewidth]{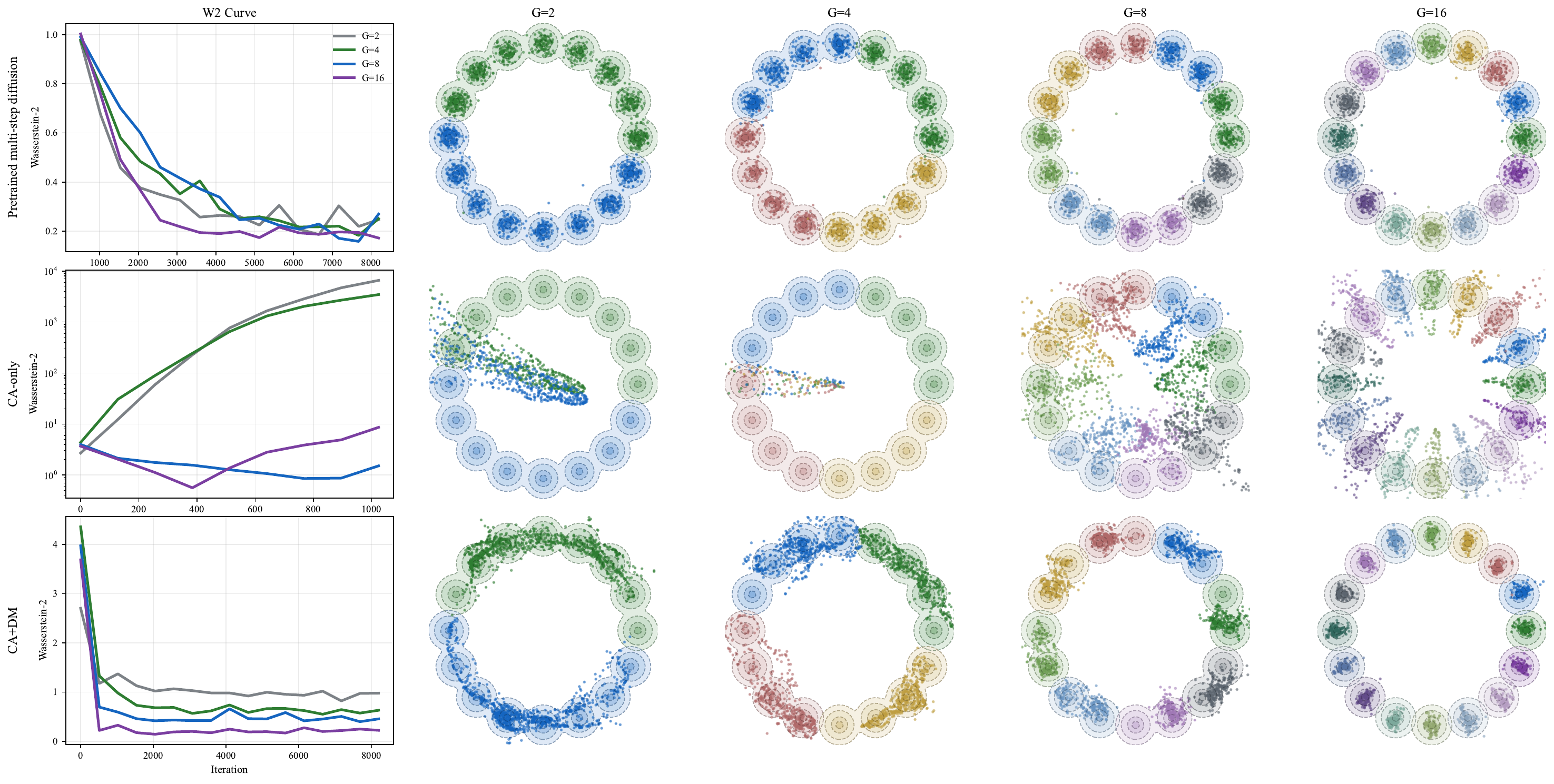}
    \caption{Controlled experiments on a 16-mode ring Gaussian mixture using learned teacher scores. Rows show the pretrained multi-step teacher, CA-only, and CA+DM. Finer conditions improve CA-only distillation, while DM stabilizes training under coarse conditions.}
    \label{fig:toy_full}
\end{figure}

\noindent\textbf{Full comparison across teacher, CA and CA+DM}
\Cref{fig:toy_full} extends the CA-only results in \Cref{fig:toy_main} with the pretrained multi-step teacher and CA+DM. The teacher recovers the target distribution across condition groupings, whereas CA-only distillation is sensitive to granularity. Adding DM reduces this sensitivity and improves mode recovery under coarse conditions.

\FloatBarrier
\noindent\textbf{Condition granularity and teacher rollout depth.}
On the same 16-mode mixture, we compare CA+DM with CA+Traj using $K\in\{1,2,4\}$ teacher steps (\Cref{tab:toy_ta_rollout_depth}). We train these configurations for 5,000 student updates. Wasserstein-2 distance decreases with finer grouping at each rollout depth. The gap between one and four teacher steps narrows as grouping becomes finer, and the two are comparable at $G=16$.
We interpret this to mean that as condition granularity increases, the need for multi-step trajectory distillation decreases and its role gradually shifts from distillation to stabilization, with $K=1$ achieving a distance of $0.196$, comparable to $0.203$ for $K=4$ in the $G=16$ setting.

\begin{table}[!htbp]
    \centering
    \small
    \begin{tabular}{lcccc}
        \toprule
        & & \multicolumn{3}{c}{\cellcolor{trajrow}CA+Traj} \\
        \cmidrule(lr){3-5}
        Granularity & \cellcolor{dmrow}CA+DM & $K=1$ & $K=2$ & $K=4$ \\
        \midrule
        $G=2$  & 1.125 & 1.451 & 1.150 & 0.614 \\
        $G=4$  & 0.648 & 0.883 & 0.653 & 0.469 \\
        $G=8$  & 0.529 & 0.442 & 0.397 & 0.324 \\
        $G=16$ & 0.188 & 0.196 & 0.191 & 0.203 \\
        \bottomrule
    \end{tabular}
    \caption{Wasserstein-2 distance ($\downarrow$) on the 16-mode ring Gaussian mixture across condition groupings and teacher rollout depths.}
    \label{tab:toy_ta_rollout_depth}
\end{table}

\FloatBarrier
\noindent\begin{minipage}{\linewidth}
The gradient directions in \Cref{fig:toy_gradient_direction} exhibit the same trend. Coarse condition grouping produces ambiguous group-level directions, whereas finer conditions yield more mode-specific guidance. Incorporating DM reduces sensitivity to condition grouping, demonstrating the need for additional regularization even when the CSD direction is informative.

\begin{figure}[H]
    \centering
    \includegraphics[width=0.3\linewidth]{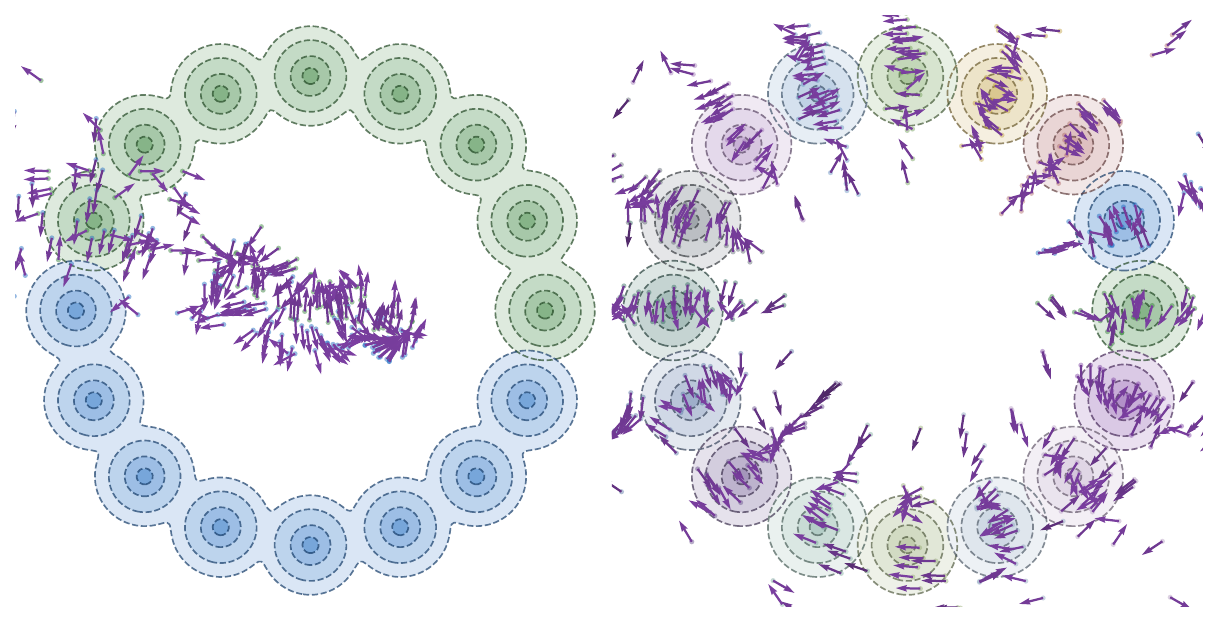}
    \caption{
    Visualization of classifier-score directions under coarse and fine condition granularity.
    Coarse grouping produces ambiguous group-level directions, while fine-grained conditions provide more mode-discriminative CA signals.
    }
    \label{fig:toy_gradient_direction}
\end{figure}
\end{minipage}

\FloatBarrier
\noindent\textbf{Condition granularity across learned and analytical scores.}
To further explore whether score-estimation error obscures the effect of condition granularity, we compare CA-only distillation using learned teacher scores and exact analytical scores.
For the analytical score, under the Gaussian perturbation
\begin{equation}
\mathbf{x}_t
=
\mathbf{x}_0+\sigma_t\boldsymbol{\epsilon},
\qquad
\boldsymbol{\epsilon}\sim\mathcal N(\mathbf 0,\mathbf I),
\end{equation}
each component remains isotropic with variance
$\tau_t^2=\sigma_{\mathrm{data}}^2+\sigma_t^2$.
The conditional and unconditional posterior are
\begin{equation}
\begin{aligned}
r_k^{(c)}(\mathbf{x}_t,\sigma_t)
&=
\frac{
\exp\left(
-\frac{\|\mathbf{x}_t-\boldsymbol{\mu}_k\|_2^2}{2\tau_t^2}
\right)
}{
\sum_{j\in\mathcal I_c}
\exp\left(
-\frac{\|\mathbf{x}_t-\boldsymbol{\mu}_j\|_2^2}{2\tau_t^2}
\right)
},
\quad k\in\mathcal I_c,
&
r_k^{(u)}(\mathbf{x}_t,\sigma_t)
&=
\frac{
\exp\left(
-\frac{\|\mathbf{x}_t-\boldsymbol{\mu}_k\|_2^2}{2\tau_t^2}
\right)
}{
\sum
\exp\left(
-\frac{\|\mathbf{x}_t-\boldsymbol{\mu}_j\|_2^2}{2\tau_t^2}
\right)
},
\end{aligned}
\end{equation}
The corresponding analytical scores~\citep{gumemorization} are thus:
\begin{equation}
\begin{aligned}
\mathbf{s}_c^{*}(\mathbf{x}_t,\sigma_t)
&=
\sum_{k\in\mathcal I_c}
r_k^{(c)}(\mathbf{x}_t,\sigma_t)
\frac{\boldsymbol{\mu}_k-\mathbf{x}_t}{\tau_t^2},
&
\mathbf{s}_u^{*}(\mathbf{x}_t,\sigma_t)
&=
\sum_{k=1}^{16}
r_k^{(u)}(\mathbf{x}_t,\sigma_t)
\frac{\boldsymbol{\mu}_k-\mathbf{x}_t}{\tau_t^2}.
\end{aligned}
\end{equation}
These closed-form scores remove neural score-estimation error from the CA signal.

\begin{figure*}[htbp]
    \centering
    \includegraphics[width=\textwidth]{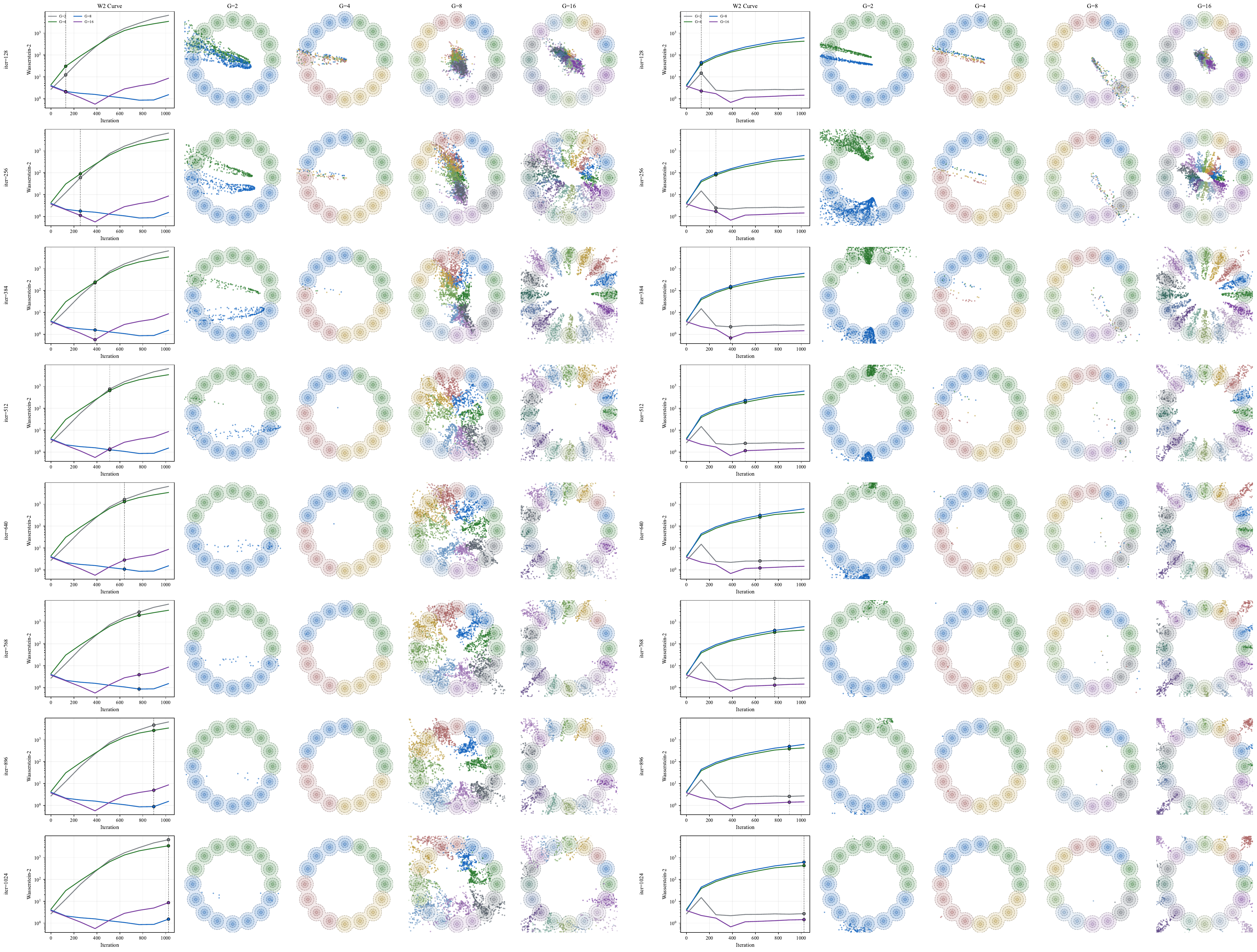}
    \par
    \begin{minipage}[t]{0.49\textwidth}
        \centering
        \centerline{\small (a) Learned teacher scores}
    \end{minipage}
    \hfill
    \begin{minipage}[t]{0.49\textwidth}
        \centering
        \centerline{\small (b) Analytical scores}
    \end{minipage}
    \caption{
        CA-only distillation across condition granularities using learned teacher
scores and analytical scores. The finest-grained setting $G=16$ consistently
achieves the best intermediate performance, while all settings eventually
deteriorate without additional regularization.
    }
    \label{fig:toy_ca_score_sources}
\end{figure*}

As shown in \Cref{fig:toy_ca_score_sources}, the finest-grained setting, $G=16$, consistently achieves the lowest Wasserstein-2 distance and the most accurate mode recovery under both (learned and analytical) score sources.
This agreement indicates that the benefit of fine-grained conditions is not merely an artifact of teacher approximation error.
In practice, exact scores are generally unavailable, particularly for high-dimensional text-to-image models.
To better resemble practical setting and given the agreement of trends on both cases, we thus keep learned score analysis as our default setting.
Nevertheless, CA-only training remains unstable, with performance deteriorating after the optimal intermediate checkpoint.
Finer conditions therefore strengthen CSD, but do not eliminate the need for additional regularization.

\noindent\textbf{Motivation behind the controlled setting.}
Condition granularity differs substantially across generative settings. Class labels in standard image datasets each cover thousands of diverse images, whereas an exact caption in a large-scale text-to-image dataset~\citep{cai2025z,chen2026lens,esser2024scaling,flux-2-2025} typically corresponds to only one or a few images. As summarized in \Cref{tab:dataset_condition_granularity}, textual conditions therefore tend to specify a much narrower set of compatible modes than class labels.
In an attempt to isolate the effect from dataset-specific factors, our synthetic setting fixes the marginal data distribution and varies the number of modes associated with each condition.

\begin{table}[H]
    \centering
    \scriptsize
    \setlength{\tabcolsep}{5pt}
    \begin{tabular*}{0.8\linewidth}{@{\extracolsep{\fill}}ccc@{}}
        \toprule
        \textbf{Setting} & \textbf{Condition} & \textbf{Approx. images/condition} \\
        \midrule
        CIFAR-10 & Class label & 5,000 \\
        ImageNet-1K & Class label & 1,281 \\
        Large-scale T2I datasets & Exact caption & Typically close to 1 \\
        \bottomrule
    \end{tabular*}
    \caption{Dataset-level illustration of condition granularity.}
    \label{tab:dataset_condition_granularity}
\end{table}

\FloatBarrier

\subsection{Score interpolation and natural-language specificity analysis}
\label{app:t2i_condition_granularity}

Here we provide a detailed setting of the score interpolation experiment along with the results of a complementary analysis that probes the effect of increasing textual specificity on CSD.

\noindent\textbf{Score interpolation setting.}
For each prompt $P$ in a JourneyDB subset~\citep{sun2023journeydb}, we use Qwen3.8-27B~\citep{qwen38} to construct a coarsened version $P_c$ whose semantic information is contained within $P$, \emph{i.e.}, $I(P_c)\subseteq I(P)$.
To exclude the effect of signal strength, we match the magnitude of the interpolated $\mathbf{g}_{\mathrm{CA}}^{(\beta)}$ to the original signal $\mathbf{g}_{\mathrm{CA}}^{(1)}$:
\begin{equation}
    \bar{\mathbf{g}}_{\mathrm{CA}}^{(\beta)}
    =
    \mathbf{g}_{\mathrm{CA}}^{(\beta)}
    \cdot
    \operatorname{sg}\!\left[
    \frac{\left\|\mathbf{g}_{\mathrm{CA}}^{(1)}\right\|_2}
    {\left\|\mathbf{g}_{\mathrm{CA}}^{(\beta)}\right\|_2+\epsilon}
    \right].
\end{equation}
We evaluate CA-only distillation with $\beta\in\{0,0.25,0.5,0.75,1,1.25\}$ and CA+DM with $\beta\in\{0,0.5,1\}$ (TTUR=5), tracking HPSv2.1~\citep{wu2023human} and CLIPScore~\citep{hessel2021clipscore} throughout training.
For the experiments in \Cref{fig:t2i_prompt_granular}, we use a total batch size of $2 \times 4 = 8$.

\noindent\textbf{Student and CA prompt alignment.}
To further reduce the potential influence of prompt mismatch in the text-to-image setting, we test all four combinations of the fine prompt $P$ and its coarsened version $P_c$ for student conditioning and CA supervision.
For efficiency, we use a total batch size of 4 for this control.
With the student conditioned on $P_c$, fine CA supervision improves retention nAUC and delays collapse, despite the prompt mismatch (\Cref{tab:student_ca_prompt_alignment}). Among the two matched pairs, the fine pair retains the most improvement.

\begin{table}[!htbp]
    \centering
    \small
    \begin{tabular}{llccc}
        \toprule
        Student prompt & CA prompt & \shortstack{HPS retention\\nAUC $\uparrow$} & \shortstack{Collapse\\update $\uparrow$} & \shortstack{HPS plateau\\$\uparrow$} \\
        \midrule
        $P$   & $P_c$ & 0.1324 & 105 & 0.2383 \\
        $P$   & $P$   & 0.4428 & 255 & 0.2969 \\
        $P_c$ & $P_c$ & 0.1748 & 105 & 0.2680 \\
        $P_c$ & $P$   & 0.3005 & 195 & 0.2690 \\
        \bottomrule
    \end{tabular}
    \caption{CA-only prompt alignment control on FLUX.2-klein-base-4B. The plateau is the mean HPSv2.1 over student updates 50--100.}
    \label{tab:student_ca_prompt_alignment}
\end{table}

The controlled score-space intervention shows that retaining more fine-condition information strengthens CSD while keeping the underlying generation task fixed.
A natural follow-up question is whether this benefit can be realized simply by making natural-language prompts increasingly specific.
Here we investigate this practical setting through progressively refined prompt variants.

\noindent\textbf{Does increasing prompt specificity continue to benefit CSD?}
We use textual specificity as an auxiliary proxy for condition granularity, since adding semantic constraints generally narrows the set of outcomes compatible with a prompt~\citep{mehrabi-etal-2023-resolving}.
Starting from each prompt in a JourneyDB subset~\citep{sun2023journeydb}, we use Qwen3.8-27B~\citep{qwen38} to construct six progressively refined variants $G_0$--$G_5$, with $G_2$ corresponding to the unchanged original prompt.
We enforce semantic nesting,
\begin{equation}
I(G_0)\subseteq I(G_1)\subseteq \cdots \subseteq I(G_5),
\end{equation}
such that each finer prompt preserves the visual information of its predecessor while introducing additional attributes, relations, scene context, actions, or compositional details~\citep{hu2024ella,huang2023t2icompbench}.
An example is shown below.

\begin{tcolorbox}[
enhanced,
colback=gray!8,
colframe=teal!55!black,
boxrule=0.8pt,
arc=3mm,
left=3mm,
right=3mm,
top=2mm,
bottom=2mm,
drop shadow={black!20!white},
]
\textbf{G0:} Cyberpunk urban warfare scene.

\textbf{G1:}  Cyberpunk urban warfare scene in a city ruin, daylight, dramatic lighting.

\textbf{G2:} Orange and black cyberpunk full body armor carrying a yellow ball in a gun fight action scene in an urban city ruin, daylight, warfare, dramatic lighting, photorealistic, reflections, smoke.

\textbf{G3:} An armored cyberpunk combatant in orange-and-black full-body armor carries a bright yellow ball while advancing through a gunfight in a ruined city street. Daylight filters through smoke, creating dramatic lighting, metallic reflections, and a photorealistic atmosphere of urban warfare.

\textbf{G4:} A lone cyberpunk combatant wearing scratched orange-and-black full-body armor runs through a shattered city boulevard, holding a bright yellow ball while exchanging gunfire with unseen opponents. Collapsed concrete buildings, abandoned vehicles, flying sparks, bullet impacts, and drifting smoke surround the figure. The full-body composition uses dramatic daylight, strong rim lighting, metallic reflections, and cinematic photorealism.

\textbf{G5:} A low-angle, full-body cinematic action photograph of a lone cyberpunk combatant in scratched, segmented orange-and-black armor sprinting from left to right through a devastated city boulevard. The figure secures a bright yellow ball beneath the left arm while firing a compact rifle with the right hand. Collapsed high-rises and burned vehicles frame the background, with concrete debris in the foreground and distant gunfire visible through dense gray smoke. Midday sunlight produces hard rim lighting, orange sparks, suspended dust, and crisp reflections across the armor. Shot with a 35 mm lens, shallow depth of field, realistic proportions, highly detailed materials, and photorealistic rendering.
\end{tcolorbox}

\begin{figure}[H]
    \centering
    \includegraphics[width=0.98\linewidth]{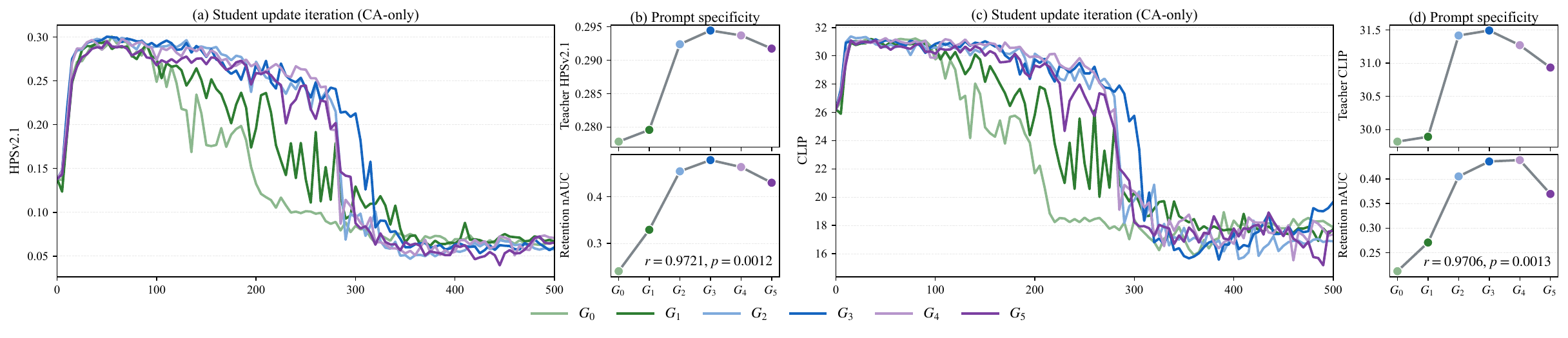}
    \caption{Prompt-specificity analysis on FLUX.2 Klein 4B. We compare CA-only training trajectories and retention nAUC across progressively refined prompts with the corresponding multistep-teacher performance.}
    \label{fig:t2i_prompt_granular_appendix}
\end{figure}

As shown in \Cref{fig:t2i_prompt_granular_appendix}, all CA-only runs initially improve and eventually collapse.
From $G_0$ to $G_3$, increasing prompt specificity generally prolongs the effective distillation phase.
This trend does not persist indefinitely: at $G_4$ and $G_5$, additional specificity provides no consistent gain, with collapse occurring earlier than or comparably to $G_3$.

We hypothesize that the saturation arises from the teacher's limited ability to represent increasingly specific prompts.
To examine this quantitatively, we measure the teacher performance by evaluating its multi-step ability to generate images for the same prompt groups.
Teacher performance follows a similar non-monotonic trend, generally improving with specificity before saturating or reversing at higher levels.
We further quantify the relationship between teacher performance and student distillation effectiveness using retention nAUC, defined as the normalized area under the student distillation curve.
For a prompt group $G_i$,
\begin{equation}
\operatorname{nAUC}(G_i)
=
\frac{1}{T}\int_{0}^{T}
\operatorname{clip}\!\left(
\frac{q_i(t)-q_i(0)}
{\max_{0\leq\tau\leq T} q_i(\tau)-q_i(0)},
0,1
\right)\mathrm{d}t,
\label{eq:retention_nauc_appendix}
\end{equation}
where $q_i(t)$ is the raw metric value at update $t$. For both \Cref{tab:student_ca_prompt_alignment} and \Cref{fig:t2i_prompt_granular_appendix}, we apply the trapezoidal rule to the clipped values at every fifth update from $0$ to $T=500$.
A larger nAUC indicates that the student retains a greater fraction of its best observed improvement throughout training.

Across the six prompt levels in \Cref{fig:t2i_prompt_granular_appendix}(b) and (d), teacher performance correlates positively with student retention for both HPSv2.1 ($r_{\mathrm{P}}=0.9721$, $p=0.0012$) and CLIPScore ($r_{\mathrm{P}}=0.9706$, $p=0.0013$).
These coupled trends are consistent with a teacher-supported regime: additional textual constraints benefit CSD only while they remain reliably represented by the pretrained teacher.

\noindent\textbf{Prompt specificity under transition anchoring.}
We repeat the $G_0$--$G_5$ comparison with CA+Vel on FLUX.2-klein-base-4B. After 500 student updates, HPSv2.1 peaks at $G_3$ and CLIPScore peaks at $G_4$ (\Cref{tab:prompt_specificity_vel}). Both metrics decline at $G_5$, matching the trend observed in CA-only experiments.

\begin{table}[!htbp]
    \centering
    \small
    \begin{tabular}{lcc}
        \toprule
        Prompt level & HPSv2.1 $\uparrow$ & CLIPScore $\uparrow$ \\
        \midrule
        $G_0$ & 0.2718 & 28.73 \\
        $G_1$ & 0.2805 & 29.59 \\
        $G_2$ & 0.2919 & 30.05 \\
        $G_3$ & 0.3069 & 30.54 \\
        $G_4$ & 0.3010 & 30.78 \\
        $G_5$ & 0.2928 & 29.97 \\
        \bottomrule
    \end{tabular}
    \caption{CA+Vel with progressively refined prompts on FLUX.2-klein-base-4B.}
    \label{tab:prompt_specificity_vel}
\end{table}

\noindent\textbf{Why is vanilla textual specificity an imperfect measure of condition granularity?}
Despite enforcing semantic containment between successive prompt levels, the construction above remains controlled only at the language level.
In particular, multiple layers of $I(G_i)\subseteq I(G_{i+1})$ does not imply a corresponding nested or monotonic relationship after tokenization and text encoding.
Additional details may alter the text representation nonlinearly, interact with existing tokens, or introduce information that is redundant, stylistic, or weakly represented by the teacher.
Consequently, multiple layers of progressively longer or more specific prompts do not provide a direct measure of condition granularity in the resulting teacher score field~\citep{chen2026scaling}.
For this reason, we treat textual specificity as an auxiliary natural-language probe rather than the controlled definition of condition granularity.

\FloatBarrier

\clearpage
\section{Stabilize Classifier Score Distillation}
\label{app:stabilize_csd}

\subsection{Adaptive TE for low-TTUR distribution matching}
\label{app:te_derivation}

We detail the sample-wise calibration used in Adaptive TE, a low-TTUR DM variant based on SGMD's negative-residual (NR) potential~\citep{wu2026sgmd}.
Consider the linear perturbation path
\begin{equation}
\mathbf{x}_0^\theta=G_\theta(\mathbf{z},\mathbf{c}),
\qquad
\mathbf{x}_t=(1-t)\mathbf{x}_0^\theta+t\boldsymbol{\epsilon},
\qquad
\boldsymbol{\epsilon}\sim\mathcal{N}(\mathbf{0},\mathbf{I}).
\label{eq:te_flow_path}
\end{equation}
Let $q_{\theta,t}(\cdot\mid\mathbf{c})$ denote the noisy student distribution, with score $\mathbf{s}_q=\nabla_{\mathbf{x}_t}\log q_{\theta,t}(\mathbf{x}_t\mid\mathbf{c})$.
We use $\mathbf{s}_p$ for the teacher score and $\mathbf{s}_\psi$ for the online fake score.
Throughout, $t\in(0,1)$, gradients are row vectors, and expectations are over $(t,\mathbf{z},\boldsymbol{\epsilon},\mathbf{c})$ unless conditioned otherwise.
Score arguments are omitted when clear.
We retain the path factor $1-t$ explicitly below; it is suppressed in the main-text notation of~\Cref{eq:dm_tracking_error}.

The denoising score identity~\citep{zhou2024score,wu2026sgmd} relates the sampled perturbation score to the marginal student score:
\begin{equation}
\widetilde{\mathbf{s}}_{t|0}
=
\frac{(1-t)\operatorname{sg}[\mathbf{x}_0^\theta]-\mathbf{x}_t}{t^2},
\qquad
\mathbb{E}\!\left[
\widetilde{\mathbf{s}}_{t|0}
\mid\mathbf{x}_t,t,\mathbf{c}
\right]
=
\mathbf{s}_q.
\label{eq:te_target_expectation}
\end{equation}
The stop-gradient operator preserves the forward value while blocking the direct dependence on $\mathbf{x}_0^\theta$ in the numerator; gradients through $\mathbf{x}_t$ remain active.
The NR potential is
\begin{equation}
\ell_{\mathrm{NR}}
=
-\left\|
\widetilde{\mathbf{s}}_{t|0}
-
\mathbf{s}_\psi(\mathbf{x}_t,t,\mathbf{c})
\right\|_2^2.
\label{eq:te_explicit_loss}
\end{equation}
During student updates, $\psi$ is fixed, but the fake-score network retains its input gradients.
Let $\mathbf{J}_G=\partial G_\theta(\mathbf{z},\mathbf{c})/\partial\theta$ and $\mathbf{J}_\psi=\partial\mathbf{s}_\psi(\mathbf{x}_t,t,\mathbf{c})/\partial\mathbf{x}_t$.
Under this stop-gradient convention, $\partial\widetilde{\mathbf{s}}_{t|0}/\partial\mathbf{x}_0^\theta=-(1-t)\mathbf{I}/t^2$, giving
\begin{equation}
\begin{aligned}
\nabla_{\mathbf{x}_0^\theta}\ell_{\mathrm{NR}}
&=
\frac{2(1-t)}{t^2}
\left(\widetilde{\mathbf{s}}_{t|0}-\mathbf{s}_\psi\right)
\left(\mathbf{I}+t^2\mathbf{J}_\psi\right),
\\
\nabla_\theta\ell_{\mathrm{NR}}
&=
\nabla_{\mathbf{x}_0^\theta}\ell_{\mathrm{NR}}\,\mathbf{J}_G.
\end{aligned}
\label{eq:te_x0_gradient}
\end{equation}
Evaluating this gradient requires a vector--Jacobian product through the input of the frozen fake-score network.

\begin{figure*}[htbp]
    \centering
    \begin{minipage}[c]{0.69\linewidth}
        \centering
        \includegraphics[width=\linewidth]
        {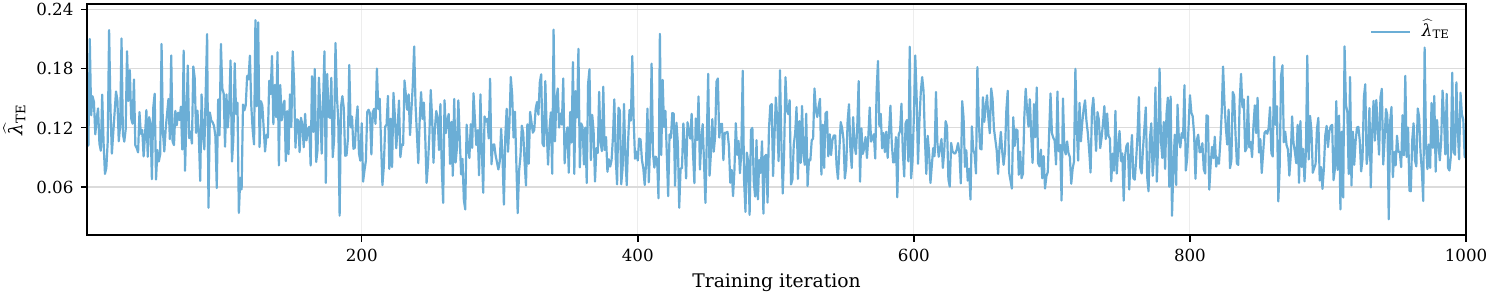}
    \end{minipage}\hfill
    \begin{minipage}[c]{0.29\linewidth}
        \centering
        \includegraphics[width=\linewidth]
        {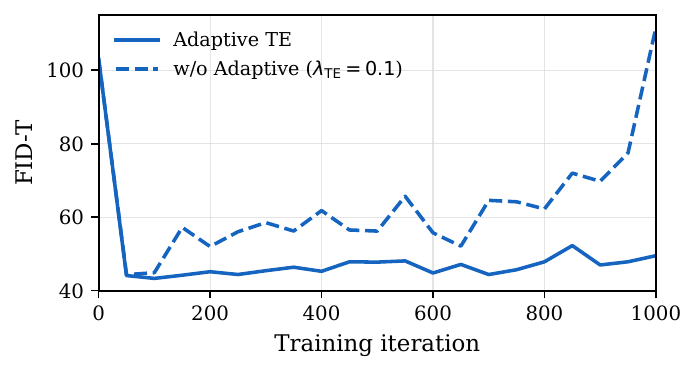}
    \end{minipage}
    \caption{
        Adaptive TE on FLUX.2-klein-base-4B.
        Left: evolution of the adaptive coefficient $\widehat{\lambda}_{\mathrm{TE}}$.
        Right: FID-T comparison between adaptive weighting and a fixed coefficient $\lambda=0.1$.
    }
    \label{fig:adaptive_te_lambda}
\end{figure*}

For the DM component, we use the detached surrogate
\begin{equation}
\mathcal{L}_{\mathrm{DM}}
=
\mathbb{E}\!\left[
(1-t)
\left\langle
\operatorname{sg}[\mathbf{s}_\psi-\mathbf{s}_p],
\mathbf{x}_0^\theta
\right\rangle
\right],
\label{eq:dm_surrogate_loss}
\end{equation}
which does not differentiate through either score network.
For a fixed sample-dependent coefficient $\lambda$, the NR-regularized objective is
\begin{equation}
\mathcal{L}_\theta
=
\mathcal{L}_{\mathrm{DM}}
+
\mathbb{E}\!\left[\lambda\ell_{\mathrm{NR}}\right].
\label{eq:student_dm_te_objective}
\end{equation}
Combining the DM and NR gradients and adding and subtracting $\mathbf{s}_q$ yields
\begin{equation}
\begin{aligned}
\nabla_\theta\mathcal{L}_\theta
&=
-\mathbb{E}\!\left[
(1-t)(\mathbf{s}_p-\mathbf{s}_q)\mathbf{J}_G
\right]
\\
&\quad+
\mathbb{E}\!\left[
(1-t)(\widetilde{\mathbf{s}}_{t|0}-\mathbf{s}_\psi)
\left[
\frac{2\lambda}{t^2}
\left(\mathbf{I}+t^2\mathbf{J}_\psi\right)
-\mathbf{I}
\right]
\mathbf{J}_G
\right]
\\
&\quad+
\mathbb{E}\!\left[
(1-t)(\widetilde{\mathbf{s}}_{t|0}-\mathbf{s}_q)\mathbf{J}_G
\right].
\end{aligned}
\label{eq:dm_te_combined_gradient}
\end{equation}
The first term is the ideal reverse-KL gradient.
The remaining terms separate a sampled calibration residual from a sample-to-marginal discrepancy.
Empirically, vanilla NR failed to stabilize the distillation with TTUR=1 (as illustrated in~\Cref{fig:adaptive_te_lambda}).

The NR-term gradient depends on both the timestep and the local fake-score Jacobian.
A scalar coefficient cannot generally invert this transformation, but its action can be fitted to the sampled residual.
We therefore calibrate a sample-level coefficient rather than using a single fixed weight.
Define
\begin{equation}
\widehat{\boldsymbol{\delta}}
=
\operatorname{sg}\!\left[
\widetilde{\mathbf{s}}_{t|0}-\mathbf{s}_\psi
\right],
\qquad
\widehat{\mathbf{u}}
=
\widehat{\boldsymbol{\delta}}
\left(\mathbf{I}+t^2\mathbf{J}_\psi\right).
\label{eq:te_sample_residual_direction}
\end{equation}

By~\Cref{eq:te_target_expectation}, the sampled residual satisfies
\begin{equation*}
\mathbb{E}\!\left[
\widehat{\boldsymbol{\delta}}
\mid\mathbf{x}_t,t,\mathbf{c}
\right]
=
\mathbf{s}_q-\mathbf{s}_\psi.
\end{equation*}
$\widehat{\boldsymbol{\delta}}$ provides a sampled target for compensating the fake-score mismatch,
we therefore refer to it as the TE term for sample-level tracking-error.
Before multiplication by $\mathbf{J}_G$, the sampled residual in the second term of~\Cref{eq:dm_te_combined_gradient} is proportional to $(2\lambda/t^2)\widehat{\mathbf{u}}-\widehat{\boldsymbol{\delta}}$.
For each sample independently, we solve the regularized local fit
\begin{equation}
\min_{\lambda\geq 0}
\left\{
\left\|
\frac{2\lambda}{t^2}\widehat{\mathbf{u}}
-
\widehat{\boldsymbol{\delta}}
\right\|_2^2
+
\varepsilon\left(\frac{2\lambda}{t^2}\right)^2
\right\},
\qquad
\varepsilon>0.
\label{eq:te_local_tracking_residual}
\end{equation}
All norms and inner products in this calibration are evaluated over the coordinates of a single sample.
Its detached solution and the resulting sample-wise TE regularizer are
\begin{equation}
\widehat{\lambda}_{\mathrm{TE}}
=
\operatorname{sg}\!\left[
\frac{t^2}{2}
\frac{
\max\!\left(
\left\langle\widehat{\mathbf{u}},\widehat{\boldsymbol{\delta}}\right\rangle,
0
\right)
}{
\|\widehat{\mathbf{u}}\|_2^2+\varepsilon
}
\right],
\widehat{\lambda}_{\mathrm{TE}}\ell_{\mathrm{TE}}
=-\widehat{\lambda}_{\mathrm{TE}}
\left\|\widetilde{\mathbf{s}}_{t|0}-\mathbf{s}_\psi(\mathbf{x}_t,t,\mathbf{c})\right\|_2^2.
\label{eq:te_adaptive_weight}
\end{equation}
We detach the adaptive coefficient during student updates.
\Cref{fig:adaptive_te_lambda} shows its evolution and the corresponding FID-T comparison.

\noindent\textbf{Limitation}. Despite its empirical effectiveness, the calibration minimizes the regularized sample-level objective, not the full parameter-space discrepancy in~\Cref{eq:dm_te_combined_gradient}.
Moreover, the sample-to-marginal term need not vanish: although $\widetilde{\mathbf{s}}_{t|0}-\mathbf{s}_q$ has zero conditional mean given $(\mathbf{x}_t,t,\mathbf{c})$, its product with $\mathbf{J}_G$ need not, because the generator Jacobian depends on the underlying latent sample.
Adaptive TE is therefore an empirical low-TTUR regularizer rather than an exact correction of the marginal DM gradient, and it retains the online fake-score model.

\FloatBarrier

\subsection{Loss ablations}
\label{app:loss_ablations}

CA is derived from the same conditional-unconditional score gap as CFG and can exhibit similar over-guidance behavior,
including brightness and saturation drift and loss of local detail~\citep{ho2021classifier}.

We investigate whether perceptual supervision can alleviate these issues within transition anchoring.
Following~\citep{zhao2026perceptual}, we use ConvNeXt~\citep{liu2022convnet} as the perceptual feature extractor and compare two variants against vanilla MSE on FLUX.2-klein-base-4B and FLUX.2-klein-base-9B:
(1) \emph{Perceptual (full)}, which applies perceptual matching at every student step after denoising the student and teacher states to image space; and
(2) \emph{Perceptual (final)}, which applies perceptual matching only at the final student step while retaining latent-space MSE for intermediate steps.

\begin{figure*}[htbp]
    \centering
    \includegraphics[width=\textwidth]{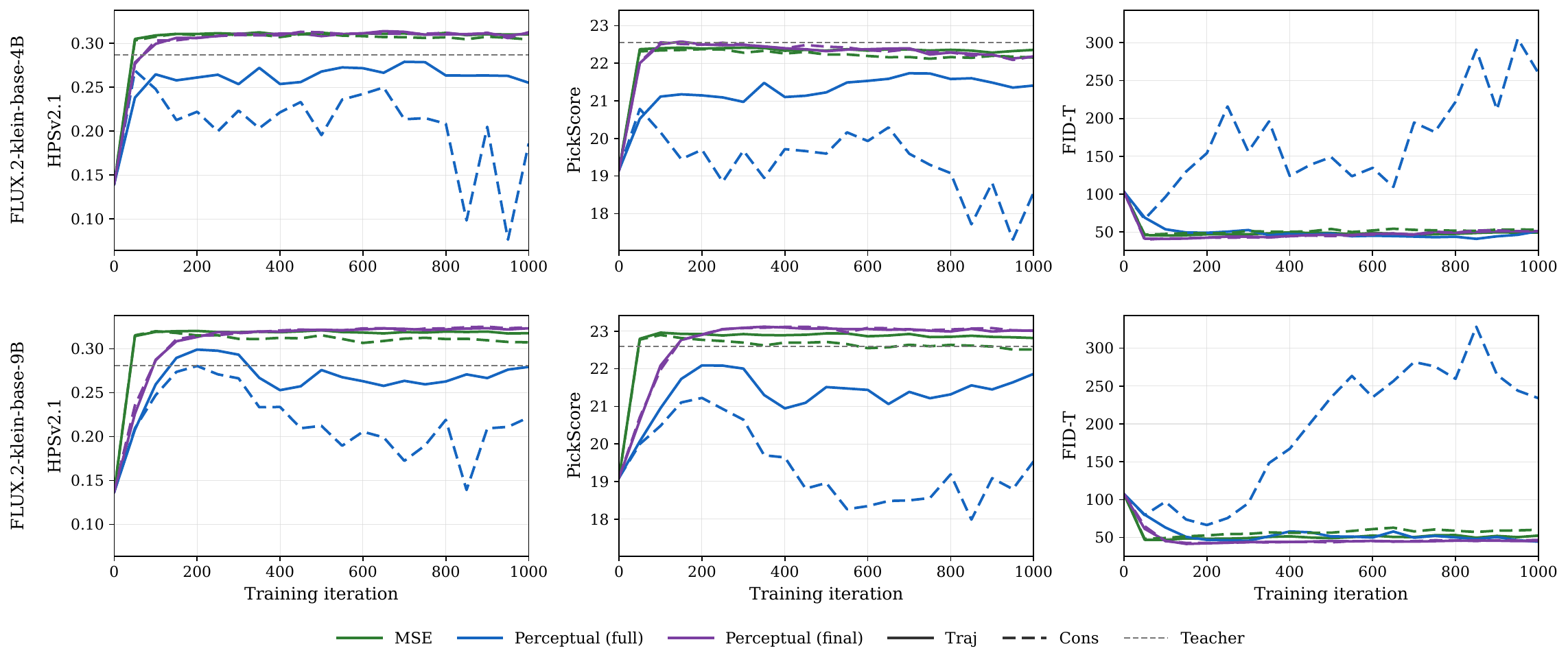}
    \caption{Loss-ablation training curves on FLUX.2-klein-base-4B (top) and FLUX.2-klein-base-9B (bottom). Gray dashed lines indicate teacher performance.}
    \label{fig:perceptual_loss_ablation}
\end{figure*}

As illustrated in~\Cref{tab:perceptual_loss_ablation} and~\Cref{fig:perceptual_loss_ablation},
full perceptual matching is not consistently beneficial and can introduce substantial degradation.
We attribute this to the role of intermediate teacher states: directly denoising to zero provides a reliable stabilizing anchor,
but the resulting images are not necessarily high-quality perceptual references.
Applying perceptual supervision to these intermediate predictions can therefore introduce misleading image-space constraints.
To preserve the anchoring effect of intermediate states while still benefiting from perceptual supervision, we apply perceptual matching only at the final student step, ensuring that the teacher rollout is reliable enough for perceptual supervision.

We also provide qualitative comparisons in~\Cref{fig:qualitative_perceptual_1,fig:qualitative_perceptual_2}.
Compared with the teacher, vanilla DM and MSE-based transition anchoring often produce sharper outputs,
but can also exhibit brightness drift, oversaturation,
or simplified local structure.
Applying perceptual supervision only at the final step alleviates oversaturation and preserves local details while maintaining comparable quantitative performance.

\begin{table}[htbp]
\centering
\small
\setlength{\tabcolsep}{3.0pt}
\renewcommand{\arraystretch}{1.12}
\resizebox{\textwidth}{!}{%
\begin{tabular}{llcccccc@{\hspace{9pt}}cccccc}
\toprule
\multirow{2}{*}{Method} & \multirow{2}{*}{Loss}
& \multicolumn{6}{c}{FLUX.2-klein-base-4B}
& \multicolumn{6}{c}{FLUX.2-klein-base-9B} \\
\cmidrule(lr){3-8}\cmidrule(lr){9-14}
& & Aes.$\uparrow$ & HPS$\uparrow$ & CLIP$\uparrow$ & Pick$\uparrow$ & IR$\uparrow$ & FID-T$\downarrow$
& Aes.$\uparrow$ & HPS$\uparrow$ & CLIP$\uparrow$ & Pick$\uparrow$ & IR$\uparrow$ & FID-T$\downarrow$ \\
\midrule
\multirow{3}{*}{Traj} & MSE & 5.752 & 0.3101 & 30.90 & 22.30 & 1.093 & 20.37 & 5.706 & 0.3200 & 31.37 & 22.89 & 1.287 & 21.12 \\
 & Perceptual (full) & 5.526 & 0.2760 & 30.50 & 21.64 & 0.646 & 16.53 & 5.560 & 0.2960 & 30.51 & 21.99 & 0.926 & 19.12 \\
 & Perceptual (final) & 5.783 & 0.3042 & 31.07 & 22.51 & 1.064 & 14.12 & 5.674 & 0.3204 & 31.39 & 22.97 & 1.274 & 16.22 \\
\midrule
\multirow{3}{*}{Cons} & MSE & 5.791 & 0.3084 & 30.79 & 22.33 & 1.080 & 21.18 & 5.799 & 0.3182 & 31.20 & 22.84 & 1.231 & 21.12 \\
 & Perceptual (full) & 5.556 & 0.2682 & 28.99 & 20.79 & 0.477 & 39.37 & 5.573 & 0.2792 & 29.65 & 21.20 & 0.634 & 37.93 \\
 & Perceptual (final) & 5.798 & 0.3012 & 31.02 & 22.50 & 1.057 & 13.76 & 5.709 & 0.3203 & 31.33 & 23.07 & 1.264 & 14.58 \\
\bottomrule
\end{tabular}%
}
\caption{Loss ablations on FLUX.2-klein-base-4B and FLUX.2-klein-base-9B, evaluated on COCO10K.}
\label{tab:perceptual_loss_ablation}
\end{table}

\noindent\textbf{Perceptual refinement evaluation.}
On FLUX.2-klein-base-4B, final-step perceptual supervision reduces saturation and FID-R relative to CA+Traj (\Cref{tab:perceptual_guidance_metrics}). Raters favored the refined variant over both CA+Traj and CA+DM for overall quality and photographic realism (\Cref{tab:perceptual_human_votes}).

\begin{table}[!htbp]
    \centering
    \small
    \begin{tabular}{lccc}
        \toprule
        Method & GenEval $\uparrow$ & FID-R $\downarrow$ & Mean HSV saturation \\
        \midrule
        Teacher & 0.782 & 23.63 & 0.3530 \\
        CA+DM & 0.759 & 30.81 & 0.4960 \\
        CA+Traj & 0.774 & 40.13 & 0.4933 \\
        CA+Traj+Perc. (final) & 0.761 & 31.70 & 0.4271 \\
        \bottomrule
    \end{tabular}
    \caption{GenEval, FID to real COCO images (FID-R), and mean image saturation on FLUX.2-klein-base-4B.}
    \label{tab:perceptual_guidance_metrics}
\end{table}

\begin{table}[!htbp]
    \centering
    \small
    \begin{tabular}{lcc}
        \toprule
        Comparison & Overall quality & Photographic realism \\
        \midrule
        CA+Traj vs.\ CA+DM & 51.1\% & 47.2\% \\
        CA+Traj+Perc.\ vs.\ CA+Traj & 55.8\% & 64.4\% \\
        CA+Traj+Perc.\ vs.\ CA+DM & 57.9\% & 60.1\% \\
        \bottomrule
    \end{tabular}
    \caption{Pairwise human preferences on FLUX.2-klein-base-4B. Each comparison comprises 233 judgments per criterion. Percentages indicate the proportion of judgments favoring the first-listed method.}
    \label{tab:perceptual_human_votes}
\end{table}

\FloatBarrier

\subsection{Limitations, discussion and future directions}

\label{app:limitation_future}

\noindent\textbf{Limitation}. Our empirical study is limited to text-to-image distillation on the Stable Diffusion~\citep{esser2024scaling} and FLUX~\citep{flux-2-2025} model families, and its conclusions may not directly generalize to other architectures, modalities, or scales.
Although final-step perceptual supervision alleviates oversaturation and simplified local structure in our tested transition anchoring setting, its effectiveness has not been systematically validated across all model scales.
Moreover, well-tuned distribution-matching methods, particularly when combined with complementary objectives such as adversarial training~\citep{yinimproved,ge2025senseflow} or reinforcement learning~\citep{zheng2025diffusionnft,wang2026exploring}, may retain a higher performance ceiling.
Our controlled comparison does not exhaustively investigate such compound training recipes.

\noindent\textbf{Discussion and future directions}. For potential future works, exploring alternative rollout constructions and combinations of transition anchoring with complementary few-step distillation techniques remains an important direction.
This analysis could further be extended to video and world-model distillation, particularly for long-horizon generation~\citep{yin2026alaya,huang2026steinsgate}, where the computational and optimization burden of online distribution matching may become increasingly significant.
More broadly, we hope this work contribute a step further towards raising the awareness of understanding CFG across different settings.
In ImageNet, CFG is effective on early diffusion based attempts, while AutoGuidance~\citep{karras2024guiding} surpasses it on EDM2, RAE~\citep{zheng2026diffusion} further reveals that it's even inferior to unguided generation.
In contrast, modern text-conditioned models still rely heavily on CFG if without additional post-training, and the same classifier-score signal can be strong enough to drive few-step distillation.

\FloatBarrier

\clearpage
\section{Experiments}
\label{app:experiments}

\subsection{Experimental setup}
\label{sec:exp_setup}

\noindent\textbf{Implementation details.}
\Cref{tab:reg_main_hparams} summarizes the hyperparameters used across four model configurations from two model families.
For the quantitative comparisons in \Cref{tab:sd_main_results,tab:flux_main_results}, we use online evaluations on 1,000 MSCOCO prompts (COCO1K) to select the best checkpoint from each 1,000-update training run.
Because the objectives induce different gradient scales and optimization dynamics, a single shared hyperparameter configuration can systematically favor some methods over others.
We therefore tune method-specific hyperparameters under a comparable search budget using the same validation protocol.
The prompt set used for distillation is a subset constructed from JourneyDB prompt set.
To isolate the contribution of each stabilizer, we do not combine the evaluated methods with auxiliary stabilization techniques beyond those explicitly included in our comparison~\citep{ge2025senseflow,yinimproved}.

\begin{table*}[htbp]
    \centering
    \scriptsize
    \setlength{\tabcolsep}{8.4pt}
    \renewcommand{\arraystretch}{0.98}
    \begin{tabular}{llcccccccc}
        \toprule
        \textbf{Model} & \textbf{Method} & \textbf{BS} & $\alpha_{\mathrm{CFG}}$ & $w_{\mathrm{DM}}$ & $w_{\mathrm{path}}$ & $K$ & \textbf{TTUR} & $\eta_{\mathrm{stu}}$ & $\eta_{\mathrm{fake}}$ \\
        \midrule
        & CA-only       & $32\!\times\!4$ & 4 & -- & --  & -- & -- & $5\!\times\!10^{-6}$ & -- \\
        \rowcolor{trajrow} & + Traj      & $32\!\times\!4$ & 4 & -- & 0.5 & 4  & -- & $5\!\times\!10^{-6}$ & -- \\
        \rowcolor{trajrow} & + Vel       & $32\!\times\!4$ & 4 & -- & 0.5 & 1  & -- & $5\!\times\!10^{-6}$ & -- \\
        \rowcolor{trajrow} & + Cons      & $32\!\times\!4$ & 4 & -- & 0.1 & 1  & -- & $5\!\times\!10^{-6}$ & -- \\
        \rowcolor{dmrow} & + DM          & $32\!\times\!4$ & 4 & 1 & -- & -- & 1  & $5\!\times\!10^{-6}$ & $4\!\times\!10^{-5}$ \\
        \rowcolor{dmrow} & + DM+IDA      & $32\!\times\!4$ & 4 & 1 & -- & -- & 1  & $5\!\times\!10^{-6}$ & $4\!\times\!10^{-5}$ \\
        \rowcolor{dmrow} & + DM+TE       & $32\!\times\!4$ & 4 & 1 & -- & -- & 1  & $1\!\times\!10^{-6}$ & $1\!\times\!10^{-6}$ \\
        \rowcolor{hybridrow} \multirow{-8}{*}{SD3.5-M} & + DM+Vel & $32\!\times\!4$ & 4 & 1 & 0.5 & 1 & 1 & $5\!\times\!10^{-6}$ & $4\!\times\!10^{-5}$ \\
        \midrule
        & CA-only       & $16\!\times\!4$ & 4 & -- & --  & -- & -- & $2\!\times\!10^{-6}$ & -- \\
        \rowcolor{trajrow} & + Traj      & $16\!\times\!4$ & 4 & -- & 0.5 & 4  & -- & $2\!\times\!10^{-6}$ & -- \\
        \rowcolor{trajrow} & + Vel       & $16\!\times\!4$ & 4 & -- & 0.5 & 1  & -- & $2\!\times\!10^{-6}$ & -- \\
        \rowcolor{trajrow} & + Cons      & $16\!\times\!4$ & 4 & -- & 0.1 & 1  & -- & $2\!\times\!10^{-6}$ & -- \\
        \rowcolor{dmrow} & + DM          & $16\!\times\!4$ & 4 & 1 & -- & -- & 5  & $1\!\times\!10^{-7}$ & $5\!\times\!10^{-7}$ \\
        \rowcolor{dmrow} & + DM+IDA      & $16\!\times\!4$ & 4 & 1 & -- & -- & 5  & $2\!\times\!10^{-7}$ & $5\!\times\!10^{-7}$ \\
        \rowcolor{dmrow} & + DM+TE       & $16\!\times\!4$ & 4 & 1 & -- & -- & 1  & $1\!\times\!10^{-7}$ & $5\!\times\!10^{-7}$ \\
        \rowcolor{hybridrow} \multirow{-8}{*}{SD3.5-L} & + DM+Vel & $16\!\times\!4$ & 4 & 1 & 0.5 & 1 & 1 & $2\!\times\!10^{-6}$ & $2\!\times\!10^{-5}$ \\
        \midrule
        & CA-only       & $16\!\times\!4$ & 4 & -- & --  & -- & -- & $1\!\times\!10^{-6}$ & -- \\
        \rowcolor{trajrow} & + Traj      & $16\!\times\!4$ & 4 & -- & 0.5 & 4  & -- & $1\!\times\!10^{-6}$ & -- \\
        \rowcolor{trajrow} & + Vel       & $16\!\times\!4$ & 4 & -- & 0.5 & 1  & -- & $1\!\times\!10^{-6}$ & -- \\
        \rowcolor{trajrow} & + Cons      & $16\!\times\!4$ & 4 & -- & 0.5 & 1  & -- & $1\!\times\!10^{-6}$ & -- \\
        \rowcolor{dmrow} & + DM          & $16\!\times\!4$ & 4 & 1 & -- & -- & 5  & $5\!\times\!10^{-7}$ & $5\!\times\!10^{-7}$ \\
        \rowcolor{dmrow} & + DM+IDA      & $16\!\times\!4$ & 4 & 1 & -- & -- & 5  & $1\!\times\!10^{-6}$ & $1\!\times\!10^{-6}$ \\
        \rowcolor{dmrow} & + DM+TE       & $16\!\times\!4$ & 4 & 1 & -- & -- & 1  & $1\!\times\!10^{-6}$ & $1\!\times\!10^{-6}$ \\
        \rowcolor{hybridrow} \multirow{-8}{*}{FLUX-4B} & + DM+Vel & $16\!\times\!4$ & 4 & 1 & 0.5 & 1 & 1 & $1\!\times\!10^{-6}$ & $1\!\times\!10^{-5}$ \\
        \midrule
        & CA-only       & $8\!\times\!4$ & 4 & -- & --  & -- & -- & $1\!\times\!10^{-6}$ & -- \\
        \rowcolor{trajrow} & + Traj      & $8\!\times\!4$ & 4 & -- & 0.5 & 4  & -- & $1\!\times\!10^{-6}$ & -- \\
        \rowcolor{trajrow} & + Vel       & $8\!\times\!4$ & 4 & -- & 0.5 & 1  & -- & $1\!\times\!10^{-6}$ & -- \\
        \rowcolor{trajrow} & + Cons      & $8\!\times\!4$ & 4 & -- & 0.5 & 1  & -- & $1\!\times\!10^{-6}$ & -- \\
        \rowcolor{dmrow} & + DM          & $8\!\times\!4$ & 4 & 1 & -- & -- & 5  & $5\!\times\!10^{-7}$ & $5\!\times\!10^{-7}$ \\
        \rowcolor{dmrow} & + DM+IDA      & $8\!\times\!4$ & 4 & 1 & -- & -- & 5  & $1\!\times\!10^{-6}$ & $1\!\times\!10^{-6}$ \\
        \rowcolor{dmrow} & + DM+TE       & $8\!\times\!4$ & 4 & 1 & -- & -- & 1  & $5\!\times\!10^{-7}$ & $5\!\times\!10^{-7}$ \\
        \rowcolor{hybridrow} \multirow{-8}{*}{FLUX-9B} & + DM+Vel & $8\!\times\!4$ & 4 & 1 & 0.5 & 1 & 1 & $1\!\times\!10^{-6}$ & $1\!\times\!10^{-5}$ \\
        \bottomrule
    \end{tabular}
    \caption{Hyperparameter settings. BS reports the per-GPU batch size multiplied by four GPUs. TTUR is the number of fake-score updates per student update.}
    \label{tab:reg_main_hparams}
\end{table*}

We optimize the student and, when used, the online fake-score model with AdamW, using $(\beta_1,\beta_2)=(0,0.999)$, weight decay $10^{-4}$.
Learning rates are constant without warm-up.
Training uses four GPUs with fully sharded data parallelism, without gradient accumulation.
Computational-cost measurements are performed on four NVIDIA H200 GPUs.

\FloatBarrier

\clearpage
\FloatBarrier
\subsection{Full quantitative results and training curves}
\label{app:reg_main_full}

\Cref{tab:sd_main_results,tab:flux_main_results} provide the full six-metric results corresponding to \Cref{tab:main_results}.
\begin{table*}[!htbp]
\centering
\small
\setlength{\tabcolsep}{3.6pt}
\renewcommand{\arraystretch}{1.12}
\resizebox{\textwidth}{!}{
\begin{tabular}{lcccccc@{\hspace{7pt}}cccccc}
\toprule
\multirow{2}{*}{Method}
& \multicolumn{6}{c}{SD3.5-M}
& \multicolumn{6}{c}{SD3.5-L} \\
\cmidrule(lr){2-7}\cmidrule(lr){8-13}
& Aes.$\uparrow$
& HPS$\uparrow$
& CLIP$\uparrow$
& Pick$\uparrow$
& IR$\uparrow$
& FID-T$\downarrow$
& Aes.$\uparrow$
& HPS$\uparrow$
& CLIP$\uparrow$
& Pick$\uparrow$
& IR$\uparrow$
& FID-T$\downarrow$ \\
\midrule
Teacher
& 5.319 & 0.2809 & 31.80 & 22.37 & 0.955 & --
& 5.500 & 0.2950 & 31.84 & 22.78 & 1.062 & -- \\
\midrule
\multicolumn{13}{l}{\textit{Stabilizers used during Classifier Score Distillation}} \\[-2pt]
\rowcolor{dmrow}
+ DM@1/5
& 5.466 & 0.3025 & 31.69 & 22.70 & 1.138 & 8.79
& 5.568 & 0.2885 & 31.70 & 22.66 & 1.016 & 13.95 \\
\rowcolor{dmrow}
+ DM+IDA@1/5
& 5.514 & 0.2984 & \textbf{31.87} & 22.68 & 1.118 & 11.98
& 5.562 & 0.2999 & 31.91 & 22.89 & 1.091 & 8.44 \\
\rowcolor{dmrow}
+ DM+TE@1
& 5.406 & 0.2889 & 31.40 & 22.37 & 0.953 & 7.87
& 5.514 & 0.2869 & 31.71 & 22.71 & 1.005 & 11.09 \\
\rowcolor{trajrow}
+ Traj
& 5.592 & 0.3102 & 31.77 & \textbf{22.75} & \textbf{1.221} & 11.18
& 5.642 & 0.3141 & 31.74 & 22.87 & \textbf{1.205} & 9.97 \\
\rowcolor{trajrow}
+ Vel
& 5.633 & 0.3099 & 31.68 & 22.67 & 1.200 & 12.96
& \textbf{5.685} & 0.3104 & 31.65 & 22.64 & 1.162 & 15.04 \\
\rowcolor{trajrow}
+ Cons
& \textbf{5.723} & \textbf{0.3174} & 31.79 & 22.57 & 1.216 & 19.19
& 5.677 & \textbf{0.3179} & \textbf{32.11} & 22.57 & 1.195 & 15.29 \\
\rowcolor{hybridrow}
+ DM+Vel@1
& 5.473 & 0.2999 & 31.57 & 22.68 & 1.094 & \textbf{7.09}
& 5.569 & 0.3068 & 31.76 & \textbf{23.03} & 1.171 & \textbf{7.69} \\
\bottomrule
\end{tabular}
}
\caption{
Full six-metric COCO10K results for the SD series.
@$x$ denotes a TTUR ratio of $x$; @1/5 denotes TTUR$=1$ for SD3.5-M and TTUR$=5$ for SD3.5-L.
\colorbox{trajrow}{Transition anchoring}, \colorbox{dmrow}{distribution matching}, and \colorbox{hybridrow}{hybrid} denote the method families.
}
\label{tab:sd_main_results}
\end{table*}

\begin{table*}[!htbp]
\centering
\small
\setlength{\tabcolsep}{3.6pt}
\renewcommand{\arraystretch}{1.12}
\resizebox{\textwidth}{!}{
\begin{tabular}{lcccccc@{\hspace{7pt}}cccccc}
\toprule
\multirow{2}{*}{Method}
& \multicolumn{6}{c}{FLUX.2-klein-base-4B}
& \multicolumn{6}{c}{FLUX.2-klein-base-9B} \\
\cmidrule(lr){2-7}\cmidrule(lr){8-13}
& Aes.$\uparrow$
& HPS$\uparrow$
& CLIP$\uparrow$
& Pick$\uparrow$
& IR$\uparrow$
& FID-T$\downarrow$
& Aes.$\uparrow$
& HPS$\uparrow$
& CLIP$\uparrow$
& Pick$\uparrow$
& IR$\uparrow$
& FID-T$\downarrow$ \\
\midrule
Teacher
& 5.428 & 0.2870 & \textbf{31.38} & \textbf{22.55} & 0.949 & --
& 5.258 & 0.2806 & \textbf{31.72} & 22.60 & 0.999 & -- \\
\midrule
\multicolumn{13}{l}{\textit{Stabilizers used during Classifier Score Distillation}} \\[-2pt]
\rowcolor{dmrow}
+ DM@5
& 5.591 & 0.2932 & 31.06 & 21.85 & 0.935 & 13.97
& 5.552 & 0.3006 & 30.60 & 22.11 & 0.983 & 23.37 \\
\rowcolor{dmrow}
+ DM+IDA@5
& 5.538 & 0.2963 & 31.09 & 22.22 & 0.948 & 10.76
& 5.545 & 0.3009 & 30.92 & 22.38 & 1.030 & 17.34 \\
\rowcolor{dmrow}
+ DM+TE@1
& 5.710 & 0.2954 & 31.02 & 21.95 & 0.947 & 16.74
& 5.588 & 0.2977 & 31.08 & 22.17 & 1.023 & 21.91 \\
\rowcolor{trajrow}
+ Traj
& 5.752 & \textbf{0.3101} & 30.90 & 22.30 & \textbf{1.093} & 20.37
& 5.706 & \textbf{0.3200} & 31.37 & \textbf{22.89} & 1.287 & 21.12 \\
\rowcolor{trajrow}
+ Vel
& \textbf{5.836} & 0.3085 & 30.67 & 22.29 & 1.089 & 22.65
& 5.718 & 0.3185 & 31.23 & 22.79 & \textbf{1.294} & 24.49 \\
\rowcolor{trajrow}
+ Cons
& 5.791 & 0.3084 & 30.79 & 22.33 & 1.080 & 21.18
& \textbf{5.799} & 0.3182 & 31.20 & 22.84 & 1.231 & 21.12 \\
\rowcolor{hybridrow}
+ DM+Vel@1
& 5.592 & 0.2964 & 31.28 & 22.30 & 1.019 & \textbf{9.76}
& 5.442 & 0.2944 & 31.19 & 22.39 & 1.025 & \textbf{13.15} \\
\bottomrule
\end{tabular}
}
\caption{
Full six-metric COCO10K results for the FLUX.2-klein-base series.
@$x$ denotes a TTUR ratio of $x$.
\colorbox{trajrow}{Transition anchoring}, \colorbox{dmrow}{distribution matching}, and \colorbox{hybridrow}{hybrid} denote the method families.
}
\label{tab:flux_main_results}
\end{table*}

\FloatBarrier

\begin{figure*}[!htbp]
    \centering
    \includegraphics[width=\textwidth]{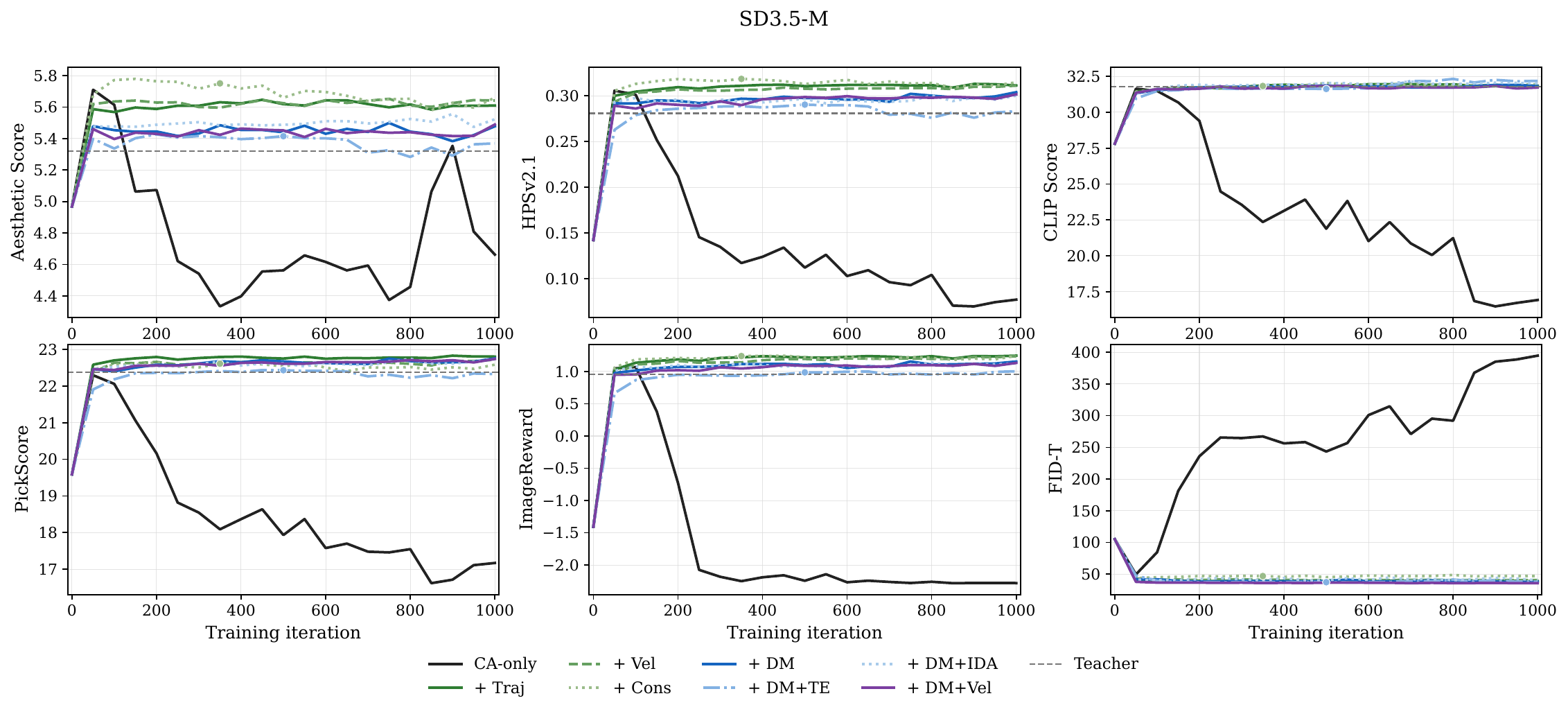}
    \caption{Full training curves for SD3.5-M.}
    \label{fig:reg_main_sd35m_full}
\end{figure*}

\begin{figure*}[!htbp]
    \centering
    \includegraphics[width=0.9\textwidth]{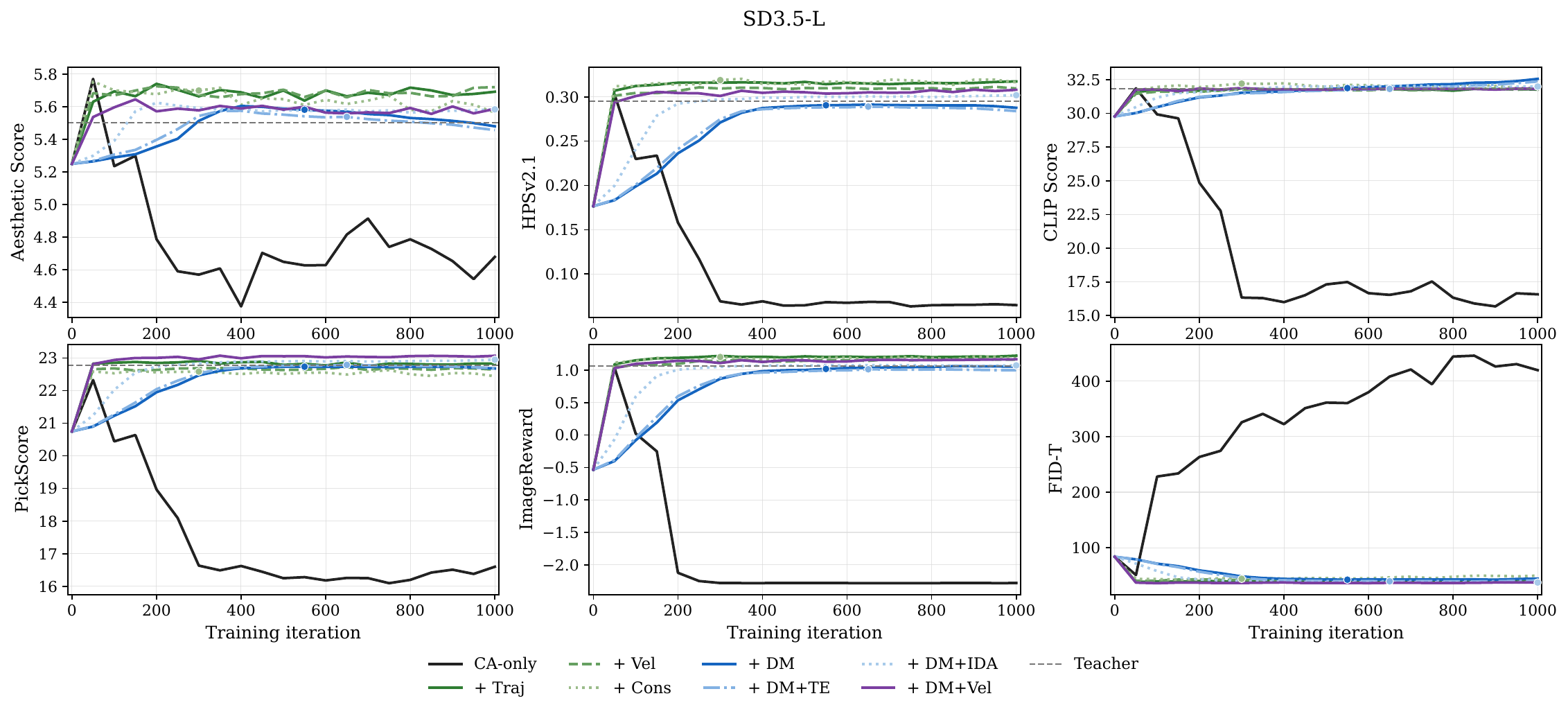}
    \caption{Full training curves for SD3.5-L.}
    \label{fig:reg_main_sd35l_full}
\end{figure*}

\begin{figure*}[!htbp]
    \centering
    \includegraphics[width=0.9\textwidth]{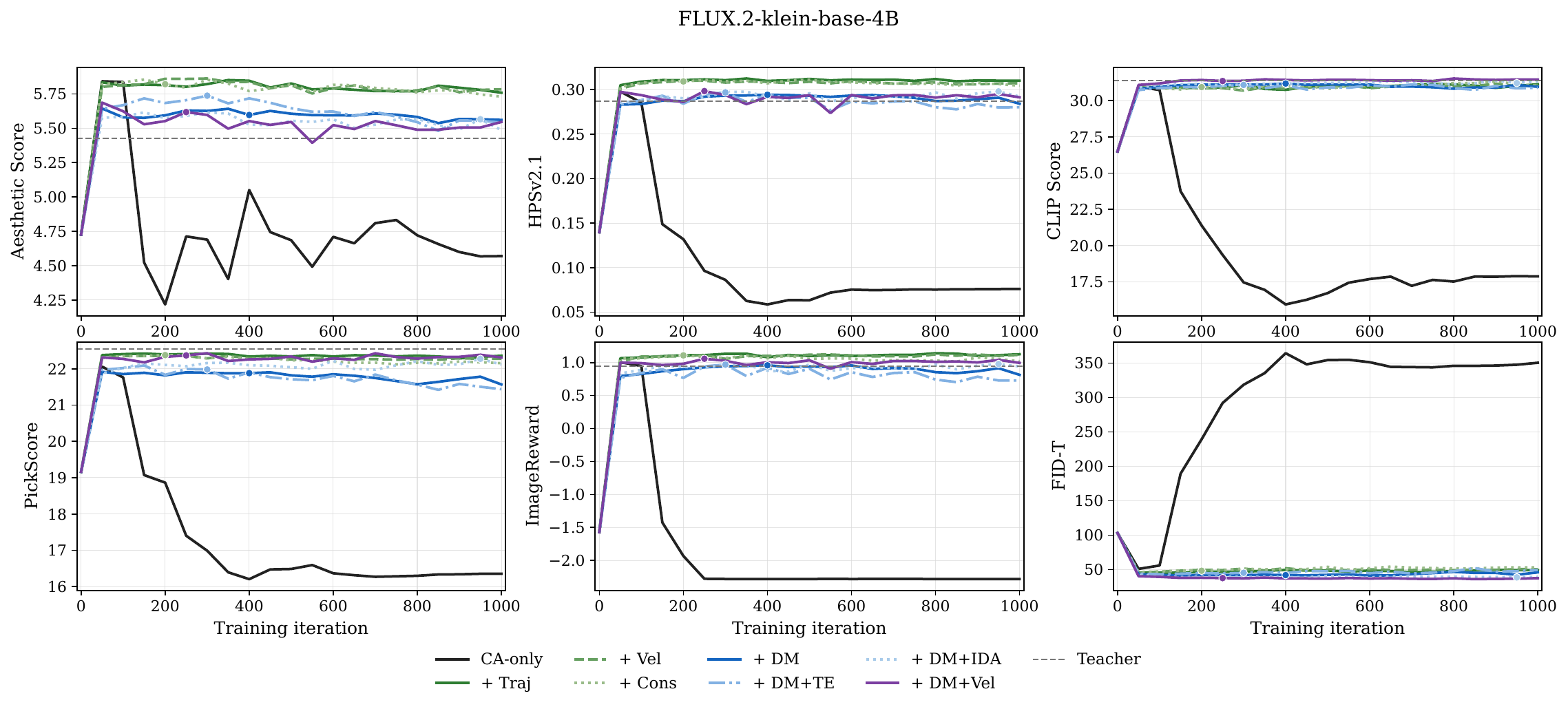}
    \caption{Full training curves for FLUX.2-klein-base-4B.}
    \label{fig:reg_main_flux4b_full}
\end{figure*}

\begin{figure*}[!htbp]
    \centering
    \includegraphics[width=0.9\textwidth]{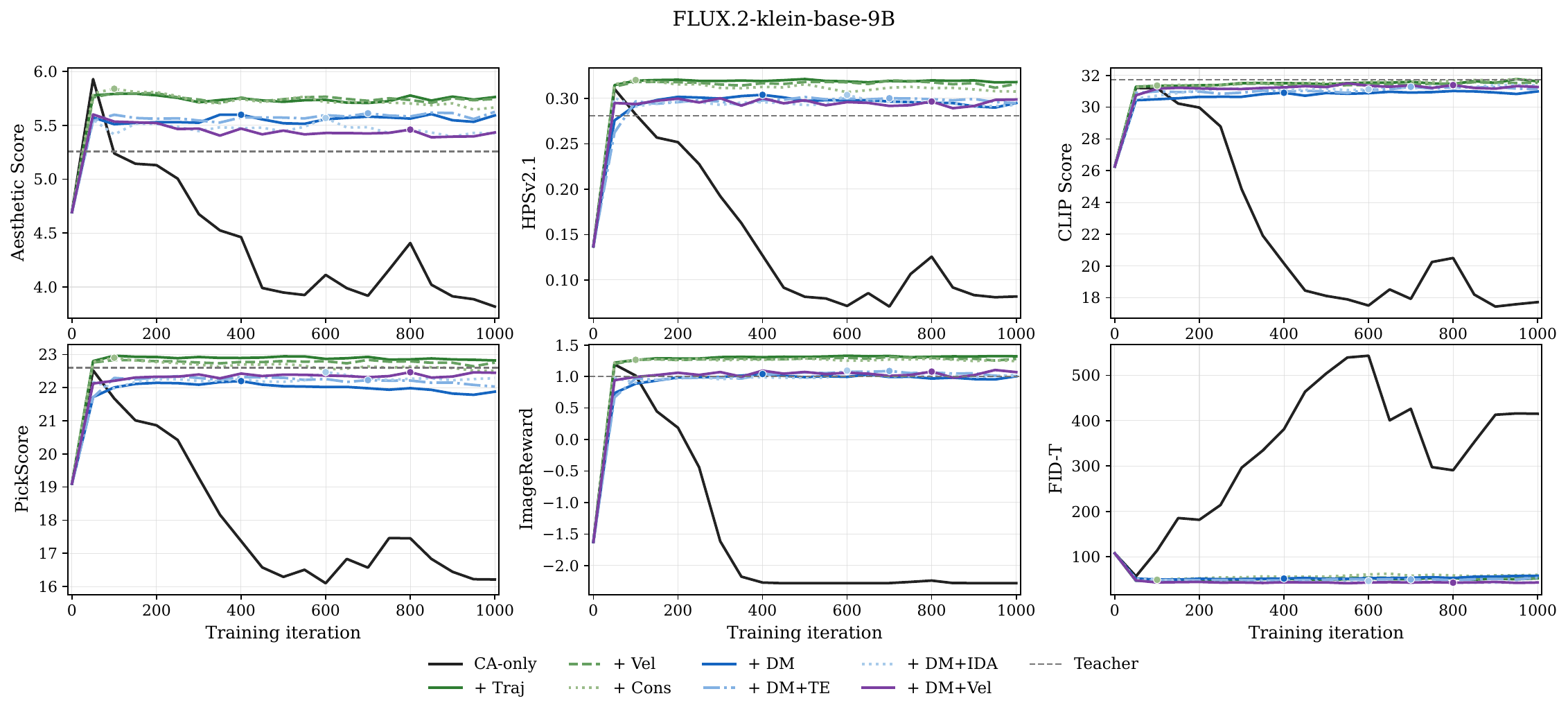}
    \caption{Full training curves for FLUX.2-klein-base-9B.}
    \label{fig:reg_main_flux9b_full}
\end{figure*}

We report the complete six-metric training curves for all four model scales in \Cref{fig:reg_main_sd35m_full,fig:reg_main_sd35l_full,fig:reg_main_flux4b_full,fig:reg_main_flux9b_full}.
All curves use the 1K evaluation protocol and raw measurements at 50-iteration intervals.
CA-only diagnostic curves are retained to expose collapse. Gray dashed lines show Teacher performance.

\FloatBarrier

\clearpage
\subsection{Learning-rate sensitivity of SD3.5-L CA+DM}
\label{app:sd35l_dm_lr}

\begin{figure*}[!htbp]
    \centering
    \includegraphics[width=\textwidth]{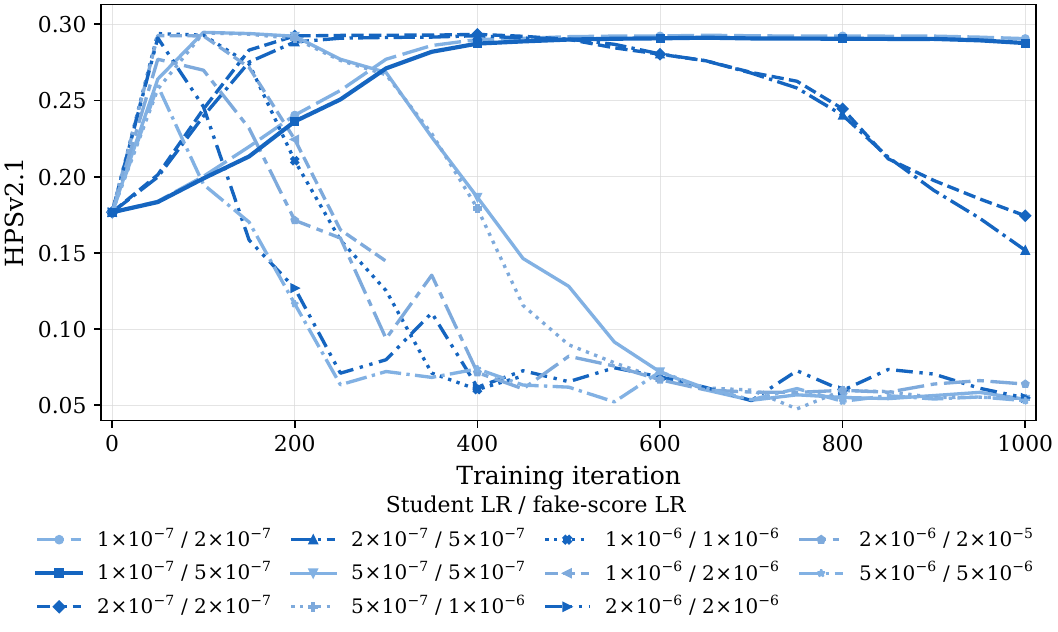}
    \caption{Learning-rate sweep for CA+DM at TTUR$=5$ on SD3.5-L, with one trace per learning-rate pair.}
    \label{fig:sd35l_dm_lr}
\end{figure*}

We sweep the student and fake-score learning rates on SD3.5-L to establish a comparable CA+DM baseline at TTUR$=5$. We select $10^{-7}$ for the student and $5\times10^{-7}$ for the fake-score model for their training stability and competitive performance (\Cref{fig:sd35l_dm_lr}).

\FloatBarrier

\subsection{Stabilizing DM with velocity anchoring}
\label{app:dm_vel_control}

\begin{figure*}[!htbp]
    \centering
    \includegraphics[width=\textwidth]{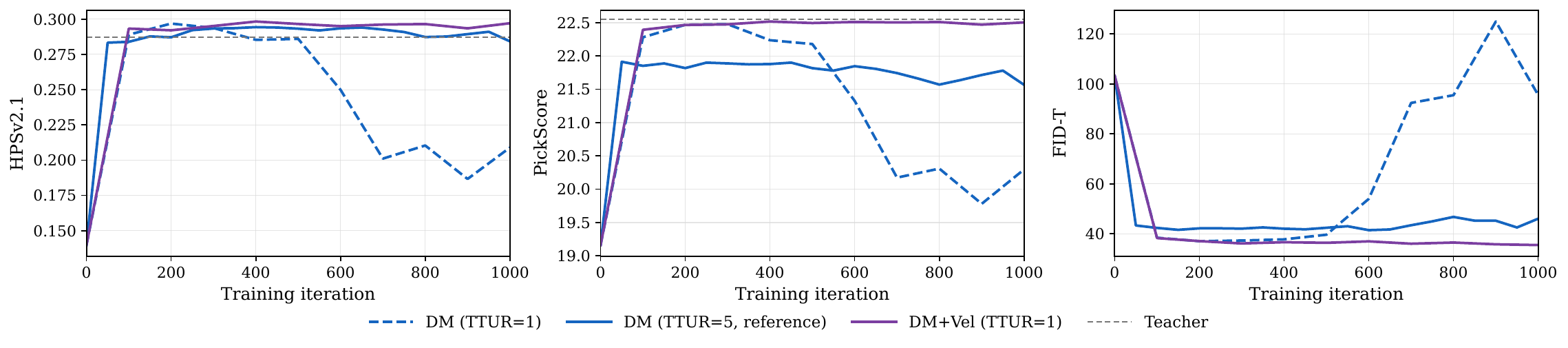}
    \caption{FLUX.2-klein-base-4B on COCO1K.
    Both TTUR$=1$ runs use student and fake-score learning rates of $10^{-6}$ and $10^{-5}$, respectively.
    To isolate the stabilizing effect of Vel, we compare DM and DM+Vel with $\alpha_{\mathrm{CFG}}=4$, $w_{\mathrm{DM}}=1$, and a global batch size of 64.}
    \label{fig:dm_vel_control}
\end{figure*}

At TTUR$=1$, we vary only the velocity loss weight (0 for DM, 0.5 for DM+Vel).
DM deteriorates after 500 student updates, while DM+Vel remains stable (\Cref{fig:dm_vel_control}).
At 1,000 updates, DM+Vel achieves slightly higher HPS than the tuned DM reference at TTUR$=5$ (0.2971 vs.\ 0.2842) with one fifth as many fake-score updates.

\FloatBarrier

\clearpage
\subsection{Transition anchoring ablations}
\label{app:trajectory_ablations}

\begin{figure*}[htbp]
    \centering
    \includegraphics[width=\textwidth]{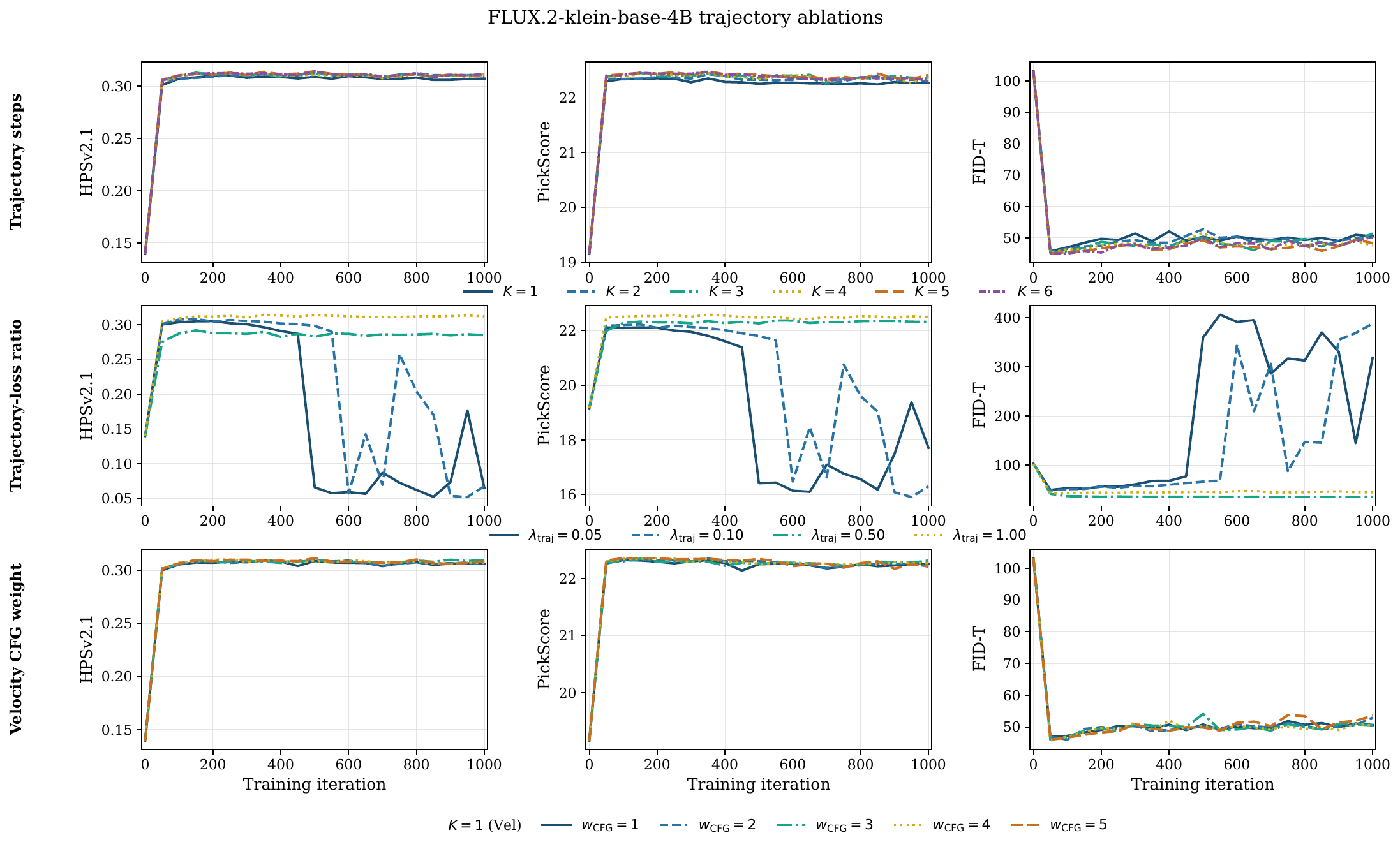}
    \caption{Transition anchoring ablations on FLUX.2-klein-base-4B. Rows vary the number of trajectory steps $K$, trajectory-loss ratio $\lambda_{\mathrm{traj}}$, and velocity CFG weight $w_{\mathrm{CFG}}$ at $K=1$ (Vel), respectively.}
    \label{fig:flux4b_trajectory_ablations}
\end{figure*}

\noindent\textbf{Trajectory ablations.}
We ablate the number of trajectory steps ($K\in\{1,\ldots,6\}$), trajectory-loss ratio ($r\in\{0.05,0.10,0.50,1.00\}$), and velocity CFG weight ($w\in\{1,\ldots,5\}$) for FLUX.2-klein-base-4B.
Figure~\ref{fig:flux4b_trajectory_ablations} reports the corresponding training curves.

\begin{figure*}[htbp]
    \centering
    \includegraphics[width=\textwidth]{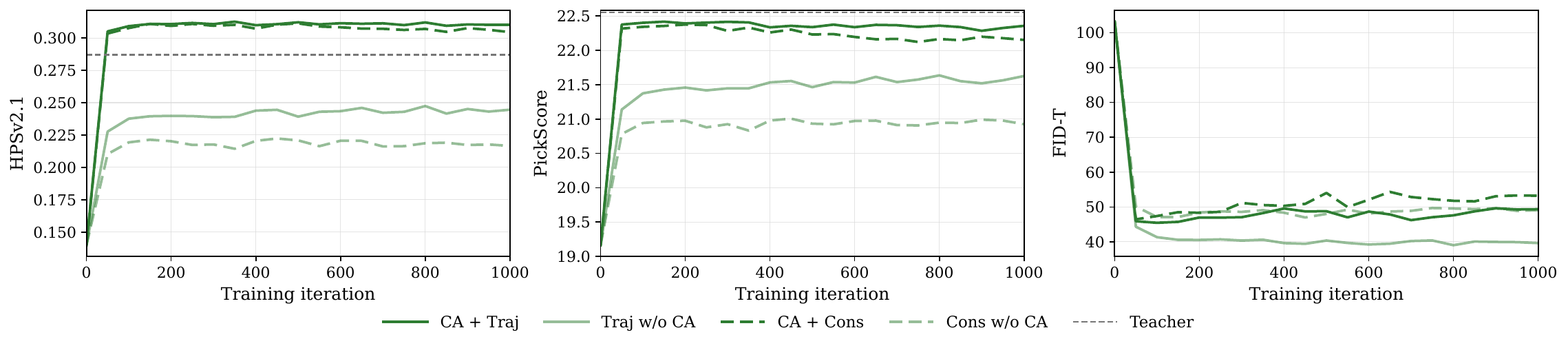}
    \caption{Traj and Cons with and without CA on FLUX.2-klein-base-4B, evaluated on COCO1K during training. Gray dashed lines indicate teacher performance.}
    \label{fig:flux4b_no_ca_ablation}
\end{figure*}

Trajectory-based objectives were originally developed for diffusion distillation~\citep{salimansprogressive,kim2024consistency}, motivating
the question of how effectively they distill text-to-image models without CA. We compare MSE-based Traj and Cons with and without CA in
\Cref{fig:flux4b_no_ca_ablation}. Although omitting CA yields lower FID-T, indicating closer agreement with the teacher distribution, it
produces substantially lower HPS and PickScore. These results highlight the contribution of CA to preference-oriented performance beyond
standalone transition anchoring.

\FloatBarrier

\clearpage
\subsection{Additional experiments}
\label{app:additional_experiments}

\begin{figure*}[htbp]
    \centering
    \includegraphics[width=\textwidth]{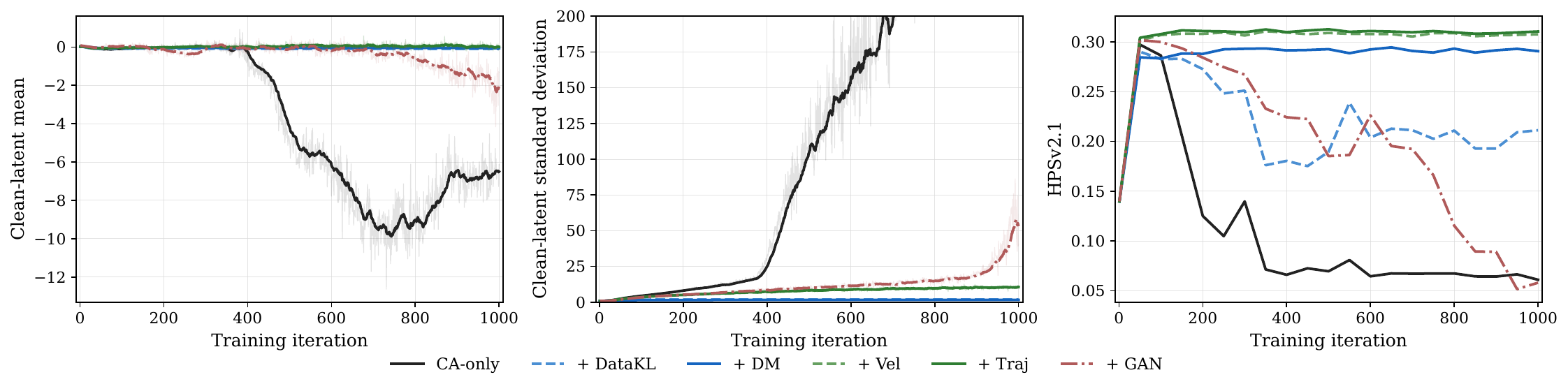}
    \caption{Comparison with GAN and DataKL, proposed in Decoupled DMD~\citep{liu2025decoupled}, on FLUX.2-klein-base-4B, reporting the clean-latent mean and standard deviation alongside HPSv2.1. The latent-statistic curves show an exponential moving average over 25 updates, with the unsmoothed measurements shown faintly underneath.}
    \label{fig:ddm_latent_stats_flux4b}
\end{figure*}

\noindent\textbf{Comparison with De-DMD baselines.}
Here we compare transition anchoring variants (Traj, Vel) with additional regularizers from decoupled DMD~\citep{liu2025decoupled} on FLUX.2-klein-base-4B.
The unstable CA-only, DataKL~\citep{liu2025decoupled}, and GAN curves are shown over the full training horizon.
\Cref{fig:ddm_latent_stats_flux4b} tracks their clean-latent mean and standard deviation alongside HPSv2.1.
CA-only and GAN progressively deteriorate under unstable training.
DataKL preserves the latent statistics, but its declining HPSv2.1 reveals a corresponding loss in image quality.

\FloatBarrier

\noindent\textbf{Within-prompt diversity.}
On FLUX.2-klein-base-4B, we generate eight images for each of 100 COCO10K prompts. We compute DINOv2 ViT-B/14 cosine distance and LPIPS for all 28 image pairs per prompt, then average over prompts. The distilled models in \Cref{tab:within_prompt_diversity} have lower diversity than the teacher on both measures.

\begin{table}[!htbp]
    \centering
    \small
    \begin{tabular}{lcc}
        \toprule
        Method & DINOv2 distance $\uparrow$ & LPIPS $\uparrow$ \\
        \midrule
        Teacher & 0.2779 & 0.6124 \\
        CA+DM & 0.2580 & 0.6094 \\
        CA+Traj & 0.2526 & 0.5964 \\
        CA+DM+Vel & 0.2662 & 0.5840 \\
        \bottomrule
    \end{tabular}
    \caption{Within-prompt diversity on FLUX.2-klein-base-4B.}
    \label{tab:within_prompt_diversity}
\end{table}

\noindent\textbf{Run-to-run variation and extended training.}
\Cref{tab:training_run_variation} reports the variation across three independent training runs per method. We also extend CA+Vel beyond the 4K-update comparison in \Cref{fig:flux4b_stability_4k}. Its HPSv2.1 at 12K updates is comparable to the 4K value (\Cref{tab:vel_extended_training}).

\begin{table}[!htbp]
    \centering
    \small
    \begin{tabular}{lccc}
        \toprule
        Method & HPSv2.1 $\uparrow$ & CLIPScore $\uparrow$ & PickScore $\uparrow$ \\
        \midrule
        CA+DM & $0.2923\pm0.0009$ & $31.08\pm0.04$ & $21.859\pm0.006$ \\
        CA+Vel & $0.3084\pm0.0006$ & $30.73\pm0.05$ & $22.286\pm0.017$ \\
        \bottomrule
    \end{tabular}
    \caption{Mean $\pm$ standard deviation over three independent training runs for CA+DM and CA+Vel on FLUX.2-klein-base-4B. We evaluate the selected checkpoints on COCO10K.}
    \label{tab:training_run_variation}
\end{table}

\begin{table}[!htbp]
    \centering
    \small
    \begin{tabular}{lccc}
        \toprule
        Student updates & HPSv2.1 $\uparrow$ & CLIPScore $\uparrow$ & PickScore $\uparrow$ \\
        \midrule
        4K  & 0.3069 & 30.83 & 22.148 \\
        8K  & 0.3055 & 30.69 & 22.201 \\
        10K & 0.3102 & 30.88 & 22.257 \\
        12K & 0.3099 & 30.57 & 22.288 \\
        \bottomrule
    \end{tabular}
    \caption{CA+Vel on FLUX.2-klein-base-4B through 12K student updates.}
    \label{tab:vel_extended_training}
\end{table}

\FloatBarrier
\noindent\textbf{Comparison with rCM.}
We compare CA+DM, CA+Traj, and CA+Cons with our reproduction of rCM~\citep{zheng2025large} in \Cref{tab:guided_traj_cons_rcm}. CA+Traj and CA+Cons achieve higher HPSv2.1 and PickScore than rCM, while CA+DM achieves the highest CLIPScore.

\begin{table}[!htbp]
    \centering
    \small
    \begin{tabular}{lccc}
        \toprule
        Method & HPSv2.1 $\uparrow$ & CLIPScore $\uparrow$ & PickScore $\uparrow$ \\
        \midrule
        CA+DM & 0.2932 & 31.06 & 21.85 \\
        CA+Traj & 0.3101 & 30.90 & 22.30 \\
        CA+Cons & 0.3084 & 30.79 & 22.33 \\
        rCM & 0.2883 & 31.01 & 21.98 \\
        \bottomrule
    \end{tabular}
    \caption{Comparison with rCM on FLUX.2-klein-base-4B.}
    \label{tab:guided_traj_cons_rcm}
\end{table}

\noindent\textbf{SD3.5-L baselines.}
We compare TDM-based CA+DM~\citep{luo2025learning} with a DMD2-style~\citep{yinimproved} variant, CA+Traj, CA+Cons, and the released SenseFlow checkpoint~\citep{ge2025senseflow} (\Cref{tab:sd35l_additional_baselines}).

\begin{table}[!htbp]
    \centering
    \small
    \begin{tabular}{lccc}
        \toprule
        Method & HPSv2.1 $\uparrow$ & CLIPScore $\uparrow$ & PickScore $\uparrow$ \\
        \midrule
        CA+DM (TDM) & 0.2885 & 31.70 & 22.66 \\
        CA+DM (DMD2-style) & 0.2906 & 31.61 & 22.86 \\
        CA+Traj & 0.3141 & 31.74 & 22.87 \\
        CA+Cons & 0.3179 & 32.11 & 22.57 \\
        SenseFlow (released) & 0.3041 & 32.34 & 22.82 \\
        \bottomrule
    \end{tabular}
    \caption{Additional SD3.5-L baselines evaluated on COCO10K.}
    \label{tab:sd35l_additional_baselines}
\end{table}

\FloatBarrier
\noindent\textbf{NFSD-inspired regularization.}
\Cref{tab:ca_nfsd_dm_traj_terms} compares the CA distillation signal with the terms used by NFSD~\citep{katzir2024nfsd}, DM, and Traj. NFSD uses the unconditional prediction at low noise and subtracts the prediction for a negative prompt $c_-$ at high noise. Traj matches the student transition $G_\theta$ to the detached $K$-step teacher ODE transition $\Phi_{\phi,K}$ over the same interval.

\begin{table}[!htbp]
    \centering
    \small
    \setlength{\tabcolsep}{4pt}
    \begin{tabular}{@{}cccc@{}}
        \toprule
        CA & NFSD & \cellcolor{dmrow}DM & \cellcolor{trajrow}TA (Traj) \\
        \midrule
        $\epsilon_\phi(c)-\epsilon_\phi(\varnothing)$ &
        $\epsilon_\phi(\varnothing)-\epsilon_\phi(c_-)$ &
        $\epsilon_\phi(c)-\epsilon_\psi(c)$ &
        $G_\theta^{t\to s}(\mathbf{x}_t)-\operatorname{sg}[\Phi_{\phi,K}^{t\to s}(\mathbf{x}_t)]$ \\
        \bottomrule
    \end{tabular}
    \caption{CA distillation signal and various stabilization terms.}
    \label{tab:ca_nfsd_dm_traj_terms}
\end{table}

\noindent NFSD's text-to-3D setting optimizes one prompt at a time and benefits from NeRF's strong structural bias. We test an NFSD-inspired regularizer alongside CA in shared few-step text-to-image training across prompts. The tested adaptation collapses at 300 updates, whereas CA+Traj remains stable through 1K (\Cref{tab:nfsd_training_diagnostic}).

\begin{table}[!htbp]
    \centering
    \small
    \begin{tabular}{lccl}
        \toprule
        Method & HPSv2.1 $\uparrow$ & CLIPScore $\uparrow$ & Stability \\
        \midrule
        CA+NFSD & 0.2664 & 27.54 & Collapsed at 300 updates \\
        CA+Traj & 0.3101 & 30.90 & Stable through 1K updates \\
        \bottomrule
    \end{tabular}
    \caption{Stability of CA with NFSD-inspired regularization or Traj.}
    \label{tab:nfsd_training_diagnostic}
\end{table}

\FloatBarrier

\clearpage
\subsection{Additional qualitative results}
\label{app:qualitative_results}

We provide qualitative comparisons for all four model scales, followed by perceptual-loss comparisons on FLUX.2-klein-base-4B.

\begin{figure*}[htbp]
    \centering
    \includegraphics[width=\textwidth,height=0.39\textheight,keepaspectratio]{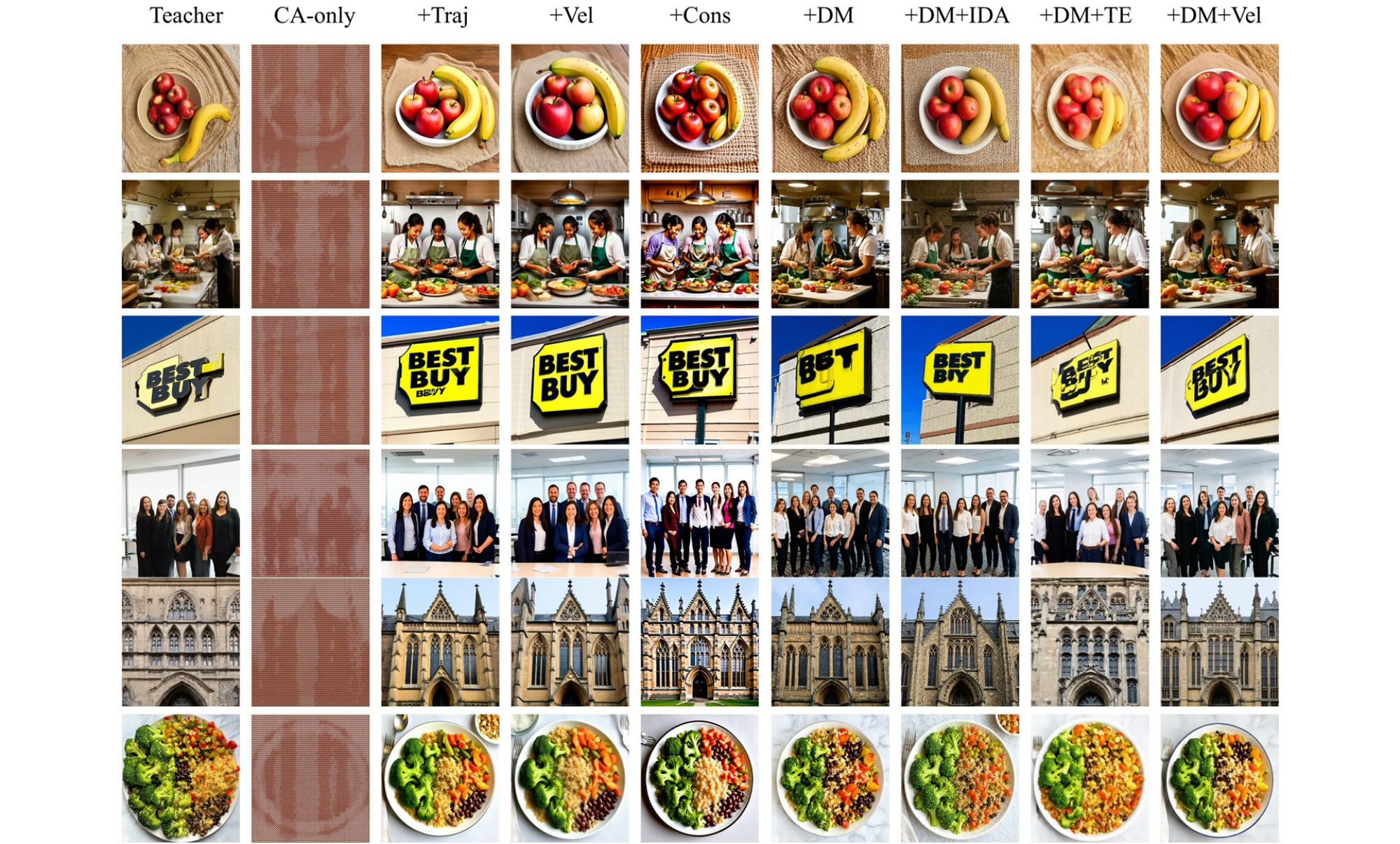}
    \caption{Qualitative comparison on SD3.5-M.}
    \label{fig:qualitative_sd35m}
\end{figure*}

\begin{figure*}[!htbp]
    \centering
    \includegraphics[width=\textwidth,height=0.39\textheight,keepaspectratio]{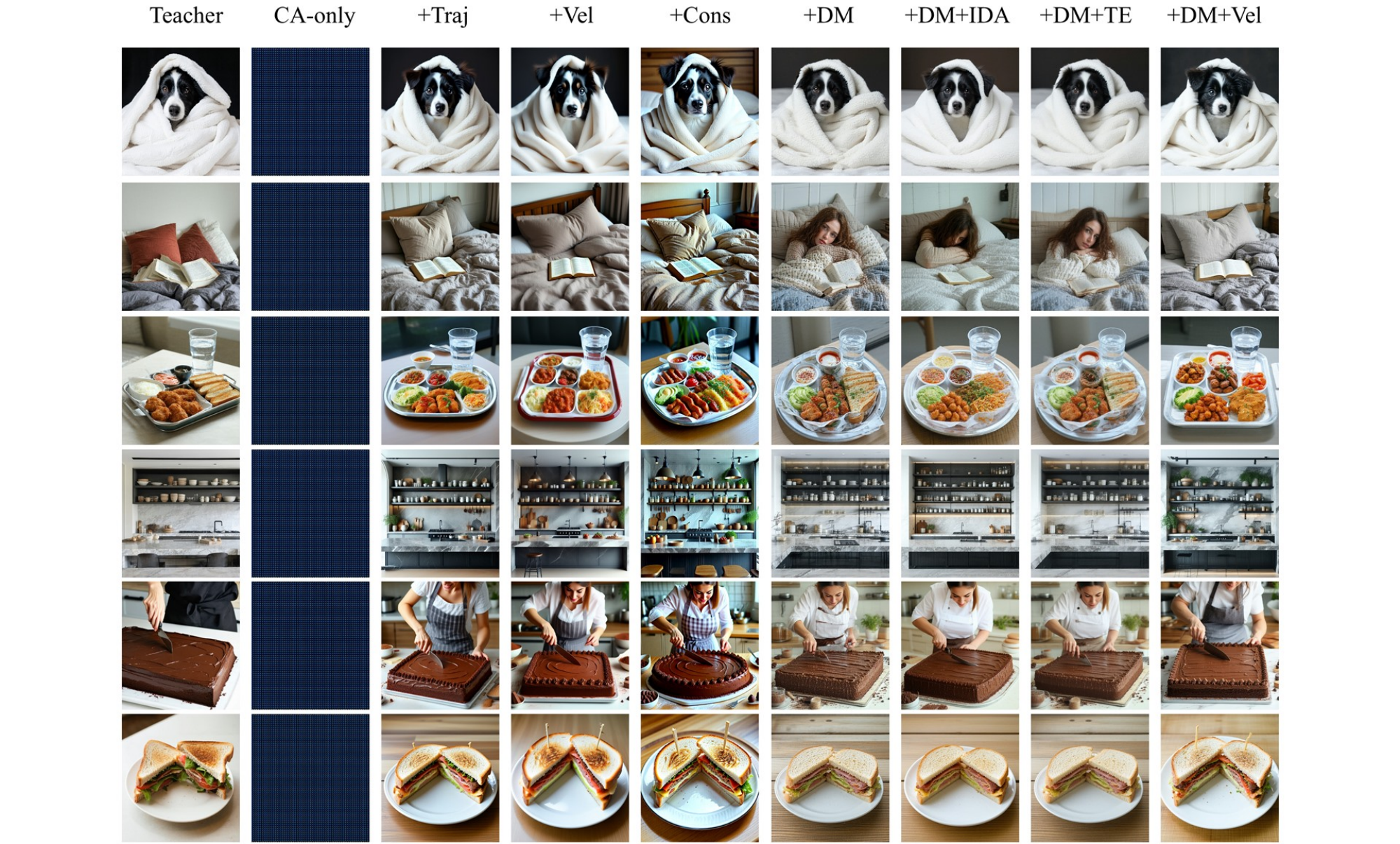}
    \caption{Qualitative comparison on SD3.5-L.}
    \label{fig:qualitative_sd35l}
\end{figure*}

\begin{figure*}[htbp]
    \centering
    \includegraphics[width=\textwidth]{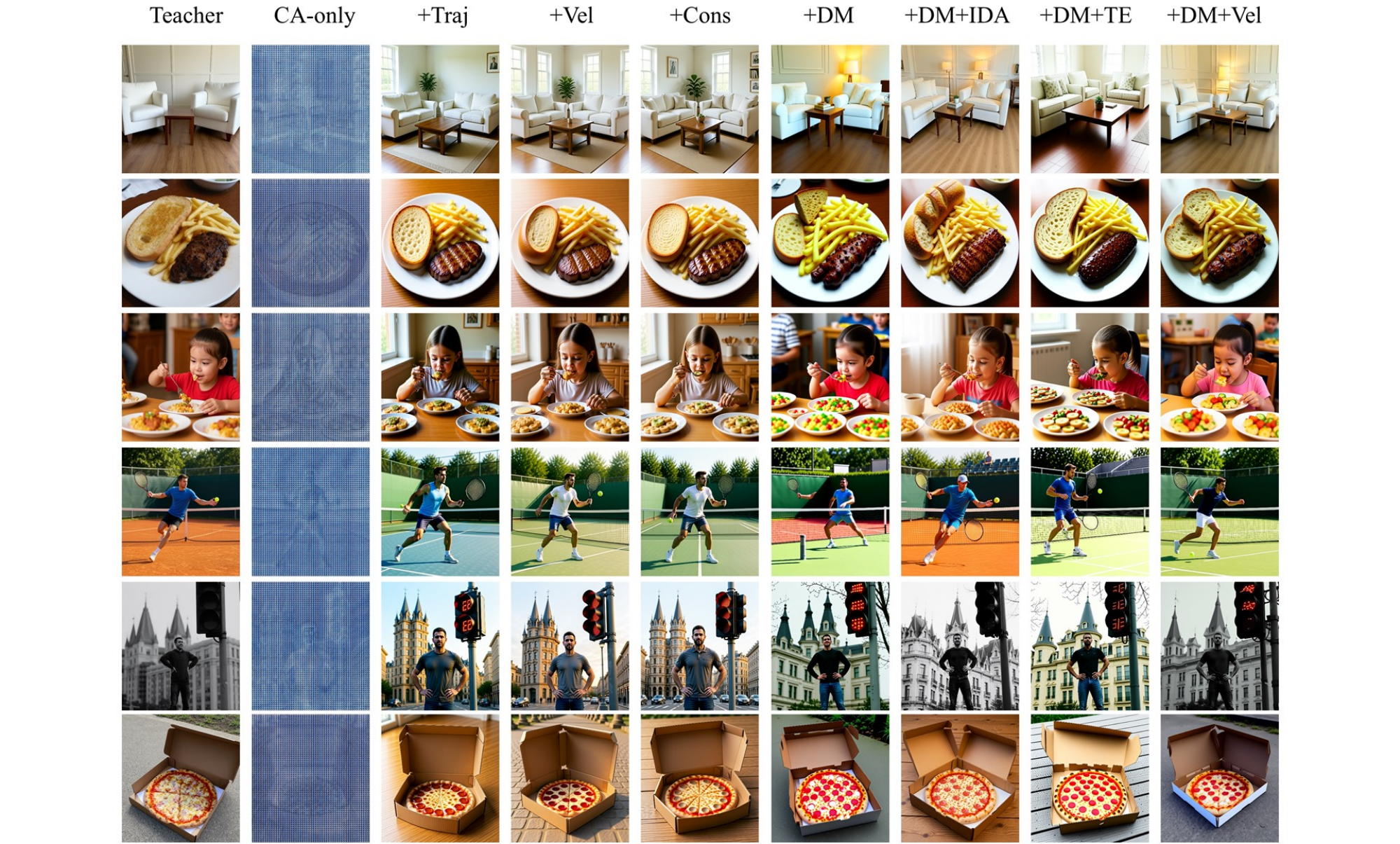}
    \caption{Qualitative comparison on FLUX.2-klein-base-4B.}
    \label{fig:qualitative_flux4b}
\end{figure*}

\begin{figure*}[htbp]
    \centering
    \includegraphics[width=\textwidth]{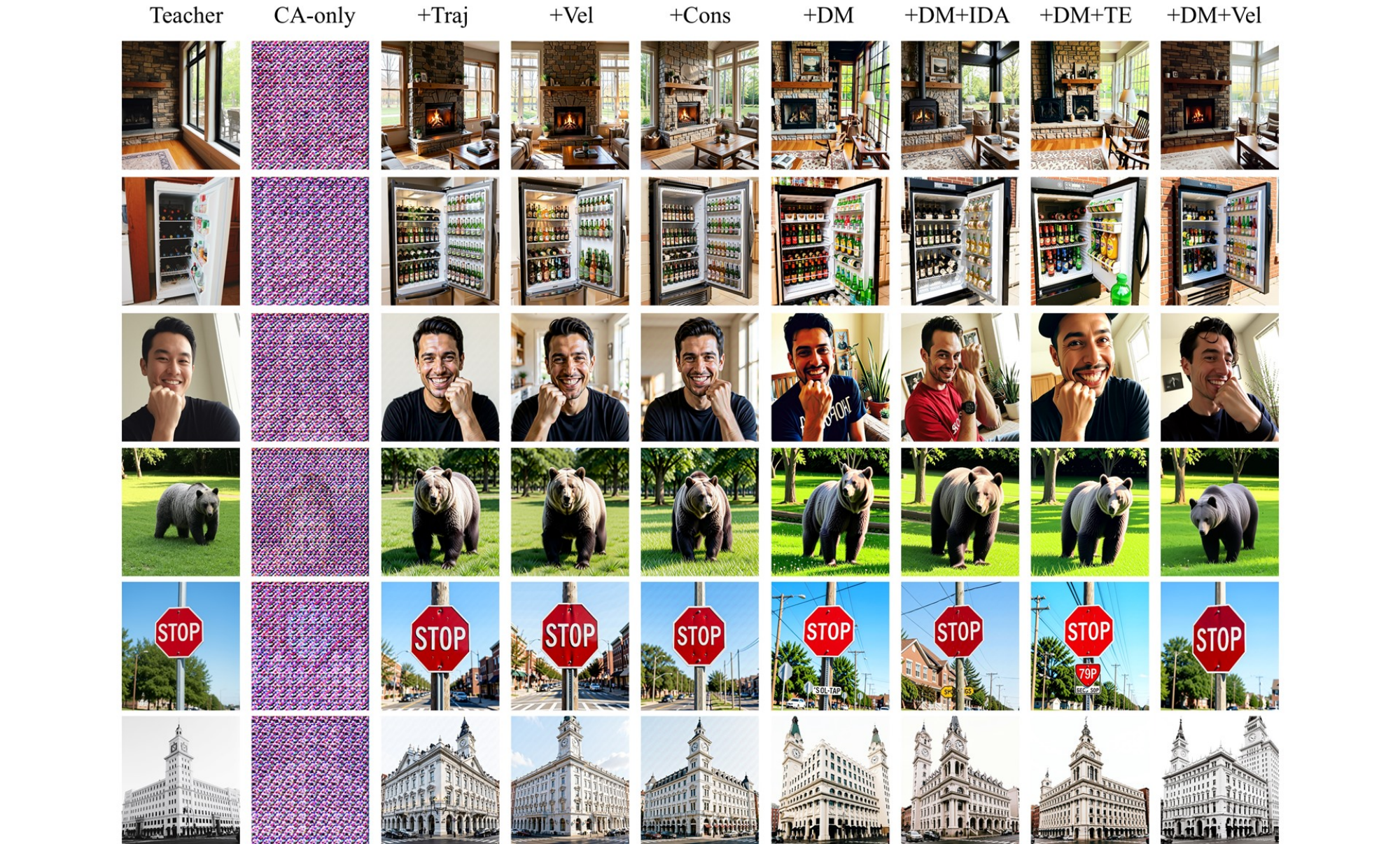}
    \caption{Qualitative comparison on FLUX.2-klein-base-9B.}
    \label{fig:qualitative_flux9b}
\end{figure*}

\clearpage
\begin{figure*}[p]
    \centering
    \includegraphics[width=\textwidth,height=0.91\textheight,keepaspectratio]{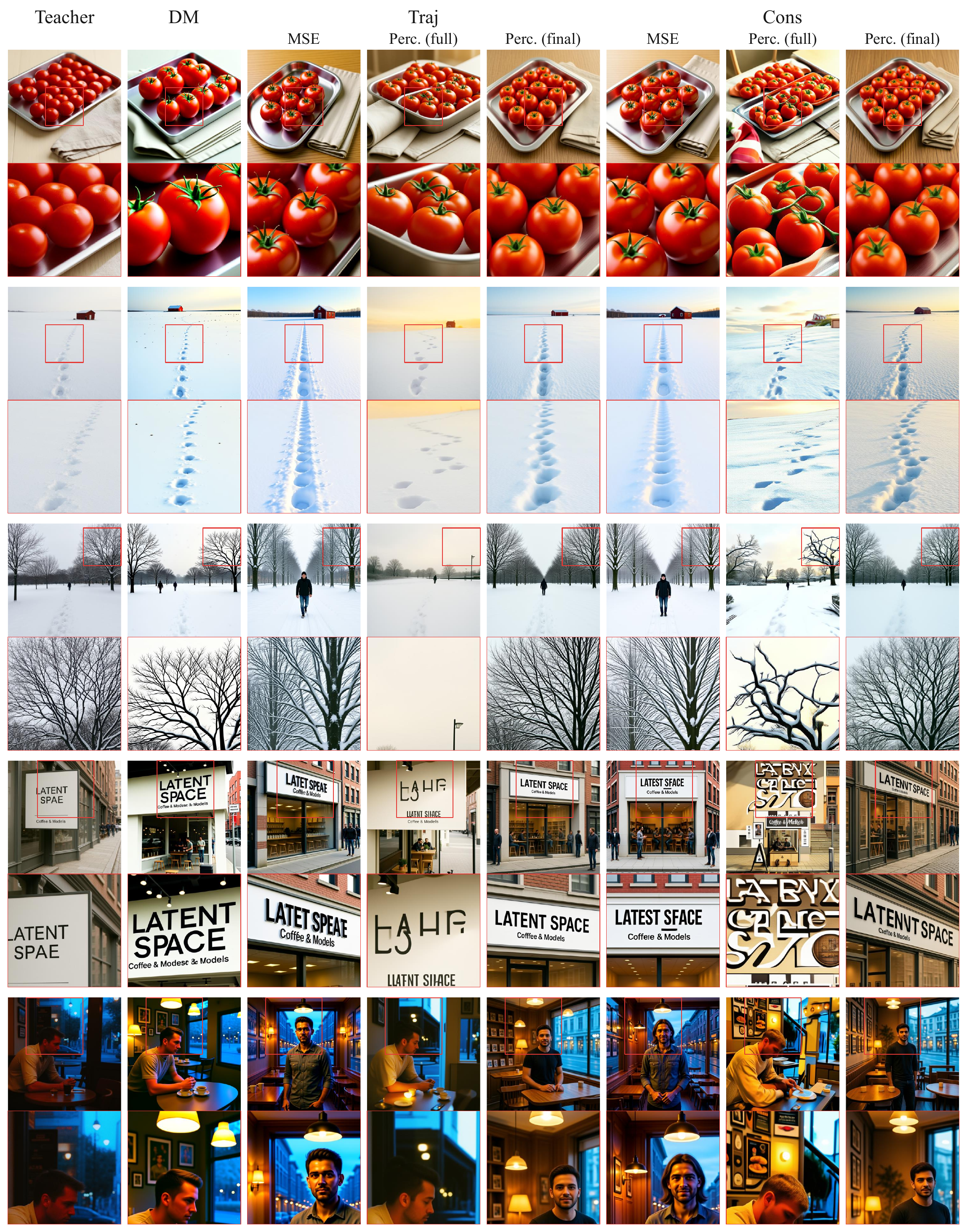}
    \caption{Qualitative comparison of MSE and perceptual losses for transition anchoring on FLUX.2-klein-base-4B, with teacher and DM references. Red boxes indicate the enlarged regions shown below each image.}
    \label{fig:qualitative_perceptual_1}
\end{figure*}

\clearpage
\begin{figure*}[p]
    \centering
    \includegraphics[width=\textwidth,height=0.91\textheight,keepaspectratio]{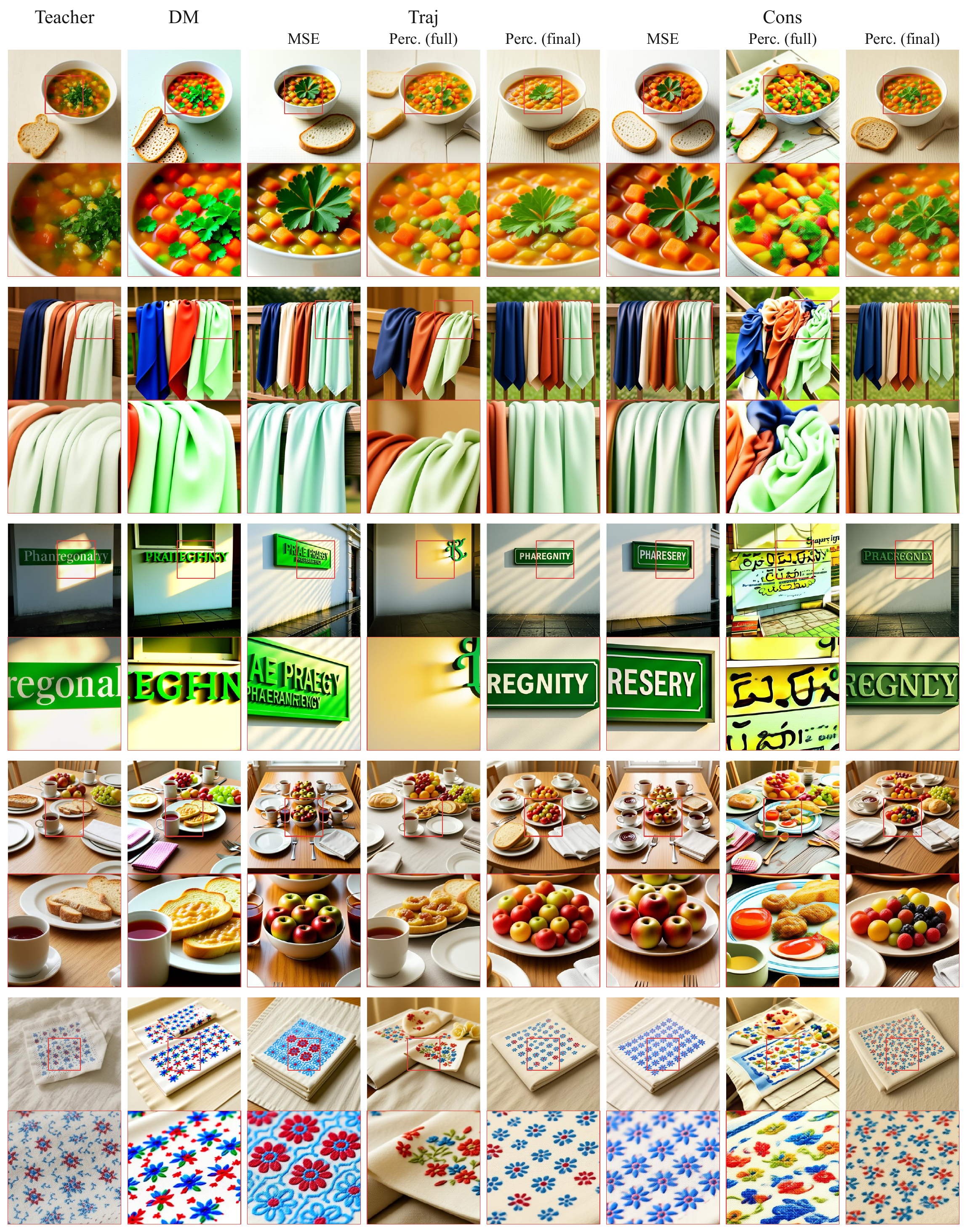}
    \caption{Additional qualitative comparisons of MSE and perceptual losses on FLUX.2-klein-base-4B, using the same layout as \Cref{fig:qualitative_perceptual_1}.}
    \label{fig:qualitative_perceptual_2}
\end{figure*}

\clearpage

\clearpage
\noindent\textbf{Prompts for qualitative sweep over 4 models.}

\noindent\textit{SD3.5-M.}
\begin{enumerate}[leftmargin=*,nosep]
    \item A bowl of apples and bananas sits on a woven cloth.
    \item They are all working in the kitchen together.
    \item There is a sign on a building that says best buy.
    \item A group of office workers posing for a picture together.
    \item The frontal facade of an old Gothic styled building.
    \item A plate full of food including broccoli, quinoa, black beans, and vegetables.
\end{enumerate}

\noindent\textit{SD3.5-L.}
\begin{enumerate}[leftmargin=*,nosep]
    \item A black and white dog wrapped in a white blanket.
    \item A messy bed with a pillow and a book.
    \item There is a tray full of food and a cup of water on the tray.
    \item A kitchen with shelves and gray marble countertops.
    \item A woman cutting up a large chocolate sheet cake.
    \item A sandwich is cut in half on a white plate.
\end{enumerate}

\noindent\textit{FLUX.2-klein-base-4B.}
\begin{enumerate}[leftmargin=*,nosep]
    \item Two white couches and a brown table sit in a room.
    \item A plate of food with bread, french fries, and meat on it.
    \item A young girl is eating her meal with other plates of food present.
    \item A tennis player bounds toward the end of the court after hitting the ball.
    \item A building with spires stands in the background near a traffic light showing a digital man with his hands on his hips.
    \item An open box with pizza on the ground.
\end{enumerate}

\noindent\textit{FLUX.2-klein-base-9B.}
\begin{enumerate}[leftmargin=*,nosep]
    \item A fire place sitting inside of a living room next to windows.
    \item A refrigerator door left open that has a lot of bottles on the door.
    \item A man is smiling with his fist aimed at his cheek.
    \item A gray bear in the park with grass and trees at the back.
    \item A stop sign is shown attached to a pole.
    \item A large white building with a big clock tower at one corner.
\end{enumerate}

\noindent\textbf{Prompts for the perceptual-loss comparisons.}

\noindent\textit{\Cref{fig:qualitative_perceptual_1}.}
\begin{enumerate}[leftmargin=*,nosep]
    \item Ripe red tomatoes arranged on a stainless-steel tray beside a folded beige cloth.
    \item A line of footprints crossing an open snowfield toward a distant red shed.
    \item A person walking through a snowy park under an overcast winter sky, with bare trees and footprints in the snow.
    \item A minimalist coffee shop storefront with a large sign reading exactly ``LATENT SPACE'', smaller text underneath reading ``Coffee \& Models'', realistic street photography.
    \item A person standing inside a caf\'e at dusk, warm indoor lighting mixed with cool blue light from the street outside.
\end{enumerate}

\noindent\textit{\Cref{fig:qualitative_perceptual_2}.}
\begin{enumerate}[leftmargin=*,nosep]
    \item A bowl of vegetable soup topped with parsley beside a slice of bread on a pale table.
    \item Silk scarves in navy, cream, rust, and pale green draped over a wooden rail.
    \item A green pharmacy sign casting light across a white wall and damp sidewalk.
    \item A breakfast table set with plates, cups, fruit, bread, jam, and folded napkins.
    \item An embroidered cloth with small blue and red motifs folded beside plain linen.
\end{enumerate}

\FloatBarrier

\end{document}